\documentclass[11pt]{article}
\usepackage[utf8]{inputenc}
\usepackage{general}
\usepackage{natbib}
\usetikzlibrary{patterns}
\definecolor{original}{HTML}{17374D}
\definecolor{pooled}{HTML}{B85430}

\usepackage{authblk}
\usepackage[margin=1in]{geometry}

\newcommand{\phenomenonnoun}{hacking} %
\newcommand{\rewardphenomenon}{reward \phenomenonnoun}

\newcommand{\tailmetricnoun}{alignment}
\newcommand{\tailmetric}{tail \tailmetricnoun}
\newcommand{\Tailmetric}{Tail \tailmetricnoun}
\ExplSyntaxOn
\newcommand{\tailmetricabbr}{T\str_uppercase:f{\tl_head:N \tailmetricnoun}}
\ExplSyntaxOff
\newcommand{\paperPanelTitle}[2]{%
  \put(#1){\makebox(0,0){%
    \begin{subfigure}[c]{.36\linewidth}%
      \caption{#2}%
    \end{subfigure}}}}
\newcommand{\paperPanelFigure}[4]{%
  \begingroup
  \setlength{\unitlength}{\linewidth}%
  \captionsetup[subfigure]{font=#3,position=top,skip=0pt,justification=centering}%
  \begin{picture}(1,#2)
    \put(0,0){\includegraphics[width=\linewidth]{#1}}
    #4%
  \end{picture}%
  \endgroup}

\newcommand{\IntroPanels}{%
  \paperPanelFigure{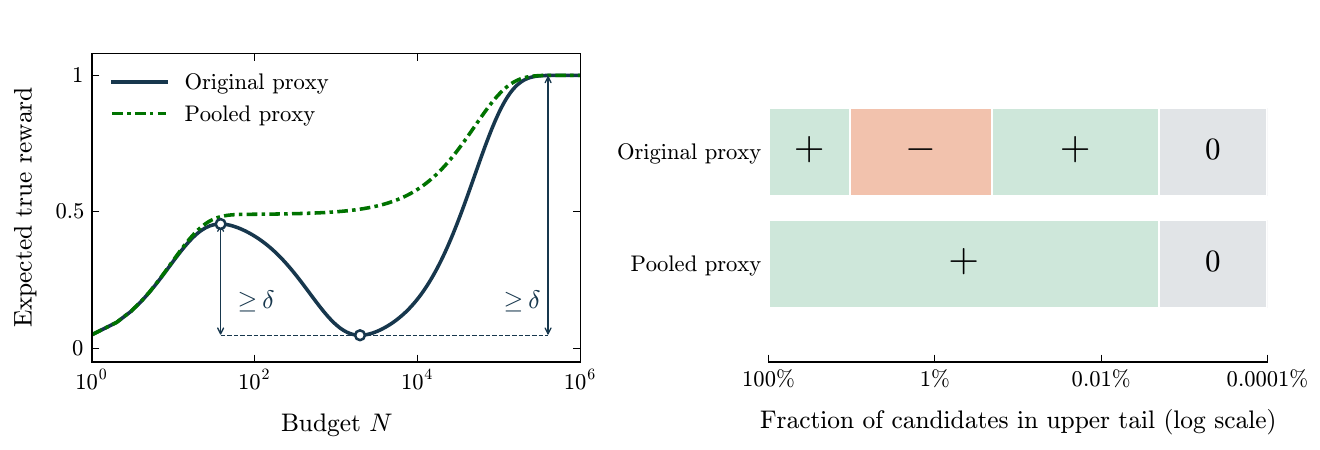}{.34091}{small}{%
    \paperPanelTitle{.2547,.322}{Best-of-$N$ scaling\label{fig:intro-example-reward}}
    \paperPanelTitle{.7712,.322}{Sign of the \tailmetric\label{fig:intro-example-beta}}
  }}

\newcommand{\TurningPointPanels}{%
  \paperPanelFigure{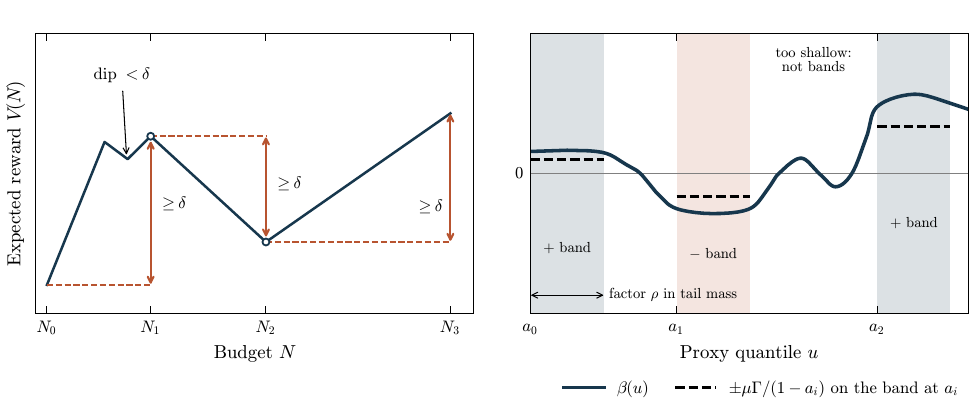}{.42308}{footnotesize}{%
    \paperPanelTitle{.2609,.407}{Best-of-$N$ curve}
    \paperPanelTitle{.7690,.407}{\Tailmetric}
    \put(.5070,.245){\makebox(0,0){\rotatebox{90}{\footnotesize\Tailmetric{} $\beta(u)$}}}
  }}

\newcommand{\ZigzagPanels}{%
  \paperPanelFigure{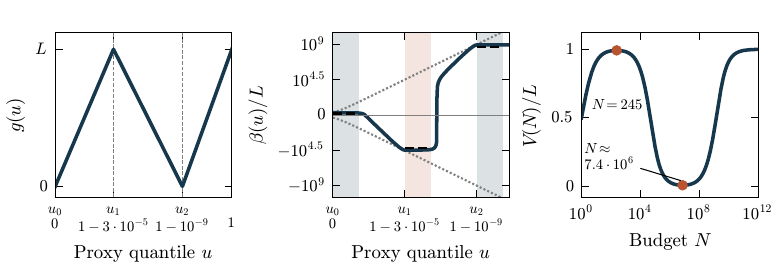}{.34615}{normalsize}{%
    \paperPanelTitle{.1835,.326}{True reward}
    \paperPanelTitle{.5397,.326}{\Tailmetric}
    \paperPanelTitle{.8588,.326}{Expected reward}
  }}

\providecommand{\Bin}{\operatorname{Bin}}

\title{Nonmonotone Scaling of Best-of-\(N\) under Reward Misalignment}
\author[1]{Ujval Misra\thanks{Equal contribution.}}
\author[2]{Nivasini Ananthakrishnan\protect\footnotemark[1]}
\author[1]{Meena Jagadeesan}
\date{}

\affil[1]{University of Pennsylvania}
\affil[2]{Stanford University}

\begin{document}
\maketitle
\enlargethispage{1.1\baselineskip}

\begin{abstract}
Optimizing an imperfect proxy reward can lead to a decline in the true reward (i.e., \textit{\rewardphenomenon{}}), or even lead to richer nonmonotonicities. We study this phenomenon in best-of-$N$ selection, asking more generally how often expected true reward can change direction as the number of candidates $N$ increases.
We characterize the number of such turning points using the \textit{\tailmetric} between proxy quantile and true reward. Specifically, the number of sign changes in the \tailmetric{} upper bounds the number of turning points, while sustained sign changes provide a lower bound on the number of significant turning points.
We then show that a suitable coarsening of the proxy reward, obtained by pooling scores within selected intervals, eliminates these nonmonotonicities without sacrificing performance at any budget. In fact, a single choice of such intervals maximizes expected true reward for all $N$ among a broad class of score-monotone selection rules.
Finally, we empirically evaluate best-of-$N$ on two open-ended tasks with LLM judges. We find instances where the best-of-$N$ curve exhibits two turning points, demonstrating that richer nonmonotonicities than \rewardphenomenon{} emerge empirically. %
Together, this work takes a step toward understanding and controlling how reward misalignment interacts with inference-time scaling.
\end{abstract}

\section{Introduction}
Scaling inference-time compute has emerged as a powerful paradigm for improving the performance of LLM-based systems \citep{snell2024scaling,brown2024large}. One of the simplest approaches to inference-time scaling is \textit{best-of-$N$}, in which a model generates $N$ candidates, and then an evaluator scores each candidate and selects the highest-scoring one \citep{stiennon2020learning, nakano2021webgpt}. The evaluator may be a human, a learned reward model, or an LLM judge.
The typical intuition for best-of-$N$ is that increasing $N$ allows the evaluator to select from a larger pool of candidates, leading to higher scores, and, ideally, higher-quality candidates.

However, this intuition fundamentally breaks down when the evaluator's score is an imperfect proxy for the true reward of interest. Under \textit{reward misalignment}, the highest-scoring candidates need not be those with the highest true reward. As $N$ increases, best-of-$N$ may increasingly select candidates that exploit imperfections in the proxy, leading to a decline in true reward despite continued improvements in the proxy reward. This phenomenon, which is often referred to as \textit{\rewardphenomenon{}} \citep{pan2022effects,gao2023scaling,pan2024feedback,zhuang2020consequences,skalse2022defining,laidlaw2025correlated}, is a well-documented challenge for best-of-$N$ \citep{gao2023scaling,coste2024reward,stroebl2024inference, hsu2026best,khattar2026best,huang2025best}.

\begin{figure}[t]
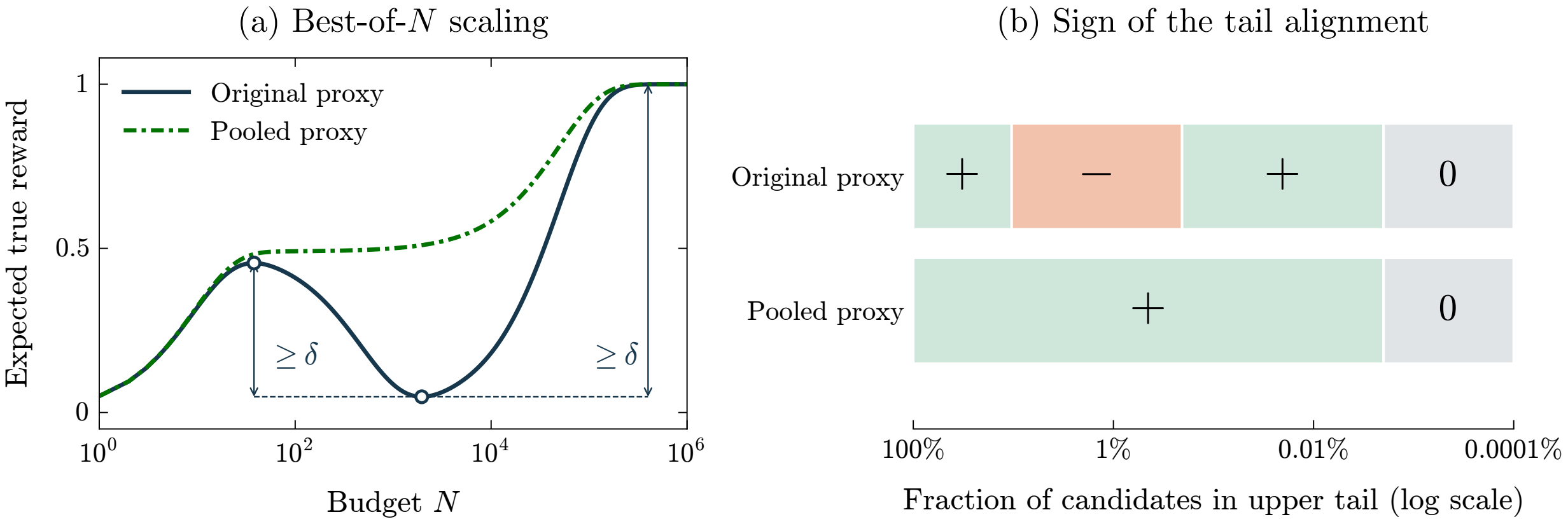

\centering
\IntroPanels
\caption{A synthetic example in which pooling eliminates two significant turning points.
Under the original proxy reward, the best-of-$N$ curve rises, falls and rises again, changing by at least $\delta=0.4$ each time (a).
As the upper tail narrows, the \tailmetric{} changes sign twice (b), matching the two turning points (\Cref{thm:upper,thm:lower}).
Pooling coarsens the proxy reward by treating scores within selected intervals as tied. With optimal pooling, the \tailmetric{} is nonnegative throughout, and the best-of-$N$ curve is nondecreasing and lies on or above the original curve at every budget (\Cref{thm:optimal-pooling}).
}
\label{fig:intro-example}
\end{figure}

In fact, we show both theoretically and empirically that reward misalignment can give rise to richer patterns of nonmonotonicity, with expected true reward changing direction multiple times as $N$ increases (\Cref{fig:intro-example-reward}).
Following \citet{khalaf2025inference,yano2026tail,gui2026whether}, we study the \emph{best-of-$N$ curve}, which captures the expected true reward of the selected candidate as a function of $N$ (\Cref{sec:setup}).
Specifically, we study the number of \emph{$\delta$-significant turning points} of this curve, which counts how many times the curve alternates between increases and decreases of magnitude at least $\delta$ (\Cref{def:significant-turning-points}, \Cref{fig:significant-turning-points}). The significance level $\delta$ allows us to focus on meaningful nonmonotonicities, ignoring small fluctuations.

\Cref{fig:intro-example} illustrates two such turning points: expected true reward rises, falls, and then rises again, changing by at least $\delta=0.4$ on each leg. Understanding the number of turning points can inform practical decisions about how much inference-time compute to allocate. A natural approach to choosing the budget while guarding against \rewardphenomenon{} is to stop increasing $N$ at the first sign of a decline in expected true reward. However, the best-of-$N$ curve can recover from an initial decline and even surpass its first peak, in which case early stopping would forgo the higher reward attainable at larger budgets.\footnote{See \Cref{prop:early-stopping} and \Cref{prop:budget-truncation-recovery} for formal statements of failure modes of stopping at a fixed budget. }

To understand what drives these reversals, we characterize the number of turning points using the \emph{\tailmetric}, which measures the association between proxy quantile and true reward among candidates above a given quantile threshold (\Cref{sec:turn-bounds} and \Cref{fig:intro-example-beta}). The number of turning points is at most the number of sign changes in the \tailmetric{} (\Cref{thm:upper}), while the number of significant turning points is at least the number of \textit{sustained} sign changes (\Cref{thm:lower}). These bounds match when every sign change is sustained (\Cref{cor:exact}). The connection follows from an identity: the change in expected true reward from one additional candidate has the same sign as a weighted average of the \tailmetric{} (\Cref{lem:beta}).

We next turn to interventions that remove these nonmonotonicities while maintaining the performance of best-of-$N$ (\Cref{sec:interventions}). We show that this can be achieved by \textit{pooling}, which coarsens the proxy reward by treating proxy scores within selected intervals as tied. We construct a single collection of intervals for which pooling yields a nondecreasing scaling curve while matching or improving upon ordinary best-of-$N$ at every budget (\Cref{thm:optimal-pooling}; \Cref{fig:intro-example-reward}).
In fact, the resulting pooling rule is optimal at every budget among a broad class of score-monotone selection rules (\Cref{prop:score-monotone}).\footnote{Our construction corresponds to the ironing procedure from auction theory \citep{myerson1981optimal}.}

In contrast, we show that standard interventions, such as soft best-of-$N$ and budget truncation (including early stopping) \citep{verdun2025soft, khalaf2025inference, aminian2025smoothing}, can fail even under a substantially weaker performance requirement (\Cref{fig:intervention-failures}). For each family, we construct an instance on which ordinary best-of-$N$ outperforms uniform selection at some budget, yet no intervention in the family can do so at \emph{any} budget while achieving monotonicity (\Cref{prop:sbon-oracle-turn,prop:early-stopping}).
We also show that reward ensembling \citep{coste2024reward, eisenstein2023helping, afrin2026evaluator} can itself introduce nonmonotonicities. We construct an instance on which the best-of-$N$ curve is strictly increasing under either proxy alone, yet every ensembling rule that is strictly increasing in each coordinate introduces a turning point (\Cref{prop:ensemble-turn}).

Finally, to better understand how nonmonotonicities arise in practice, we empirically evaluate best-of-$N$ on two open-ended tasks (AlpacaFarm \citep{dubois2023alpacafarm} and WritingBench \citep{wu2025writingbench}).\footnote{The code is available at \url{https://github.com/ujvl/nonmonotone-bon}.}
We construct simultaneous confidence intervals to account for multiple comparisons across prompts and budgets. These intervals allow us to identify prompts whose best-of-$N$ curves exhibit multiple turning points and to derive a lower confidence bound on the number of such prompts for each experimental setup (\Cref{fig:bon-beta-counts}).
On both tasks, we observe best-of-$N$ curves with \textit{at least two} turning points. These include both rise--fall--rise and fall--rise--fall patterns (\Cref{fig:alpaca-two-turning-points}).
Furthermore, we find that multiple turning points can persist when the proxy reward is itself an ensemble (\Cref{fig:writingbench-ensemble-turning-points}), and that the \tailmetric{} can exhibit as many as five sign changes.\footnote{This is consistent with the theory in the sense that our lower bound is in terms of \textit{sustained sign changes} (\Cref{thm:lower}), rather than all sign changes: a sign change that is too shallow or occurs over too small an interval may be smoothed away and not appear as a turning point in the best-of-$N$ curve (\Cref{ex:smoothed}).}

Together, our work characterizes how reward misalignment can lead to nonmonotone inference-time scaling for best-of-$N$.
Specifically, our results provide insight into the forms of reward misalignment that drive nonmonotone scaling, failure modes of standard interventions, and a potential approach for coarsening the proxy reward that overcomes these failure modes.
More broadly, we view our analysis of best-of-$N$ as a step towards understanding and controlling how reward misalignment interacts with scaling optimization in LLM-based systems.
An important direction for future work is to extend these analyses to other train-time and test-time optimization settings beyond best-of-$N$, such as RLHF \citep{gao2023scaling} and test-time feedback loops \citep{pan2024feedback}.

\subsection{Related work}
\paragraph{Inference-time scaling in best-of-$N$.}
Prior work studies how best-of-$N$ and repeated sampling scale with the inference budget, both empirically \citep{brown2024large,schaeffer2025monkeys,snell2024scaling,wu2024inference} and theoretically \citep{levi2025simple,beirami2025theoretical,huang2025self}.
Under reward misalignment, best-of-$N$ can exhibit reward
hacking, with expected true reward first increasing and then
decreasing as $N$ grows \citep{gao2023scaling,coste2024reward, stroebl2024inference,hsu2026best,khattar2026best,huang2025best}.
\citet{yano2026tail} study this phenomenon for verifiable problems through the relative tail behavior of correct and incorrect responses.

Our results are most closely related to recent work by \citet{khalaf2025inference} and concurrent work by \citet{gui2026whether}.
\citet{khalaf2025inference} study when increasing the sampling budget becomes detrimental to performance, focusing on the case of a single turning point. We show that expected true reward can change direction multiple times as the budget increases (\Cref{fig:intro-example}).
\citet{gui2026whether} also account for multiple turning points, showing that the best-of-$N$ curve has at most as many turning points as the quantile reward (\Cref{sec:setup}).
We upper bound the number of turning points by the number of sign changes of the \tailmetric{}, which can yield a strictly tighter bound (\Cref{app:calibration}). Like \citet{khalaf2025inference} and \citet{gui2026whether}, we draw on the theory of total positivity \citep{karlin1968total} to establish our upper bound (\Cref{app:upper-proof}).
We further show that the best-of-$N$ curve has at least as many \textit{significant} turning points as the \tailmetric{} has sustained sign changes (\Cref{thm:lower}). When all sign changes are sustained, our bounds coincide and every turning point is significant (\Cref{cor:exact}).
Beyond characterizing these nonmonotonicities, we design an intervention that eliminates them while preserving or improving upon the performance of best-of-$N$ at every budget (\Cref{sec:interventions}).
We also empirically identify instances exhibiting multiple turning points across open-ended tasks (\Cref{sec:experiments}).

\paragraph{Mitigating reward hacking for best-of-$N$.}
We formalize failure cases of three families of interventions proposed by prior work: ensembling reward models \citep{coste2024reward,eisenstein2023helping, afrin2026evaluator}, softmax-based candidate selection \citep{verdun2025soft,khalaf2025inference,aminian2025smoothing}, and budget truncation, which includes early stopping
\citep{khalaf2025inference}. %
Prior work observes that reward hacking can persist under ensembling when the constituent reward models exhibit similar error patterns \citep{eisenstein2023helping}. %
We show theoretically that ensembling can itself \emph{introduce} a turning point even when both constituent proxy rewards yield strictly increasing best-of-$N$ curves (\Cref{prop:ensemble-turn}).
We also empirically identify instances in which ensembling introduces multiple significant turning points on a fixed budget grid (\Cref{sec:experiments}).
For soft best-of-$N$, prior work proposes tuning the temperature to mitigate reward hacking \citep{khalaf2025inference}. We construct an instance on which no temperature schedule, even one that depends on the budget, simultaneously achieves monotonicity and outperforms uniform selection at any budget (\Cref{prop:sbon-oracle-turn}). We establish an analogous impossibility result for budget truncation (\Cref{prop:early-stopping}).
Other work proposes alternatives to best-of-$N$ that
incorporate regularization or pessimism about the proxy
reward \citep{jinnai2024regularized,ichihara2025evaluation,
huang2025best,yu2026curiosity,hsu2026best}.

Pooling is closely related to \emph{quantilization} \citep{taylor2016quantilizers}.
In a finite-sample variant, \citet{sriraman2026revisiting} select uniformly among the $\lceil N/M\rceil$ highest-scoring candidates, where $M$ is a regularization parameter. For fixed $M$, their upper bound on win-rate regret decreases with $N$. Their rule effectively ties the highest-scoring candidates,
whereas pooling allows scores to be tied within any collection
of disjoint intervals throughout the proxy reward range.
Moreover, while their rule fixes the number of eligible
candidates at each budget, pooling fixes which proxy scores
to treat as tied across all budgets.
Both rules are score-monotone, since raising a candidate's proxy reward cannot decrease its selection probability. We show that a single pooling rule maximizes expected true reward within this class at every budget (\Cref{prop:score-monotone}).

\paragraph{Reward hacking beyond best-of-$N$.}
Reward hacking has been observed empirically in reinforcement learning \citep{pan2022effects}, language model alignment \citep{gao2023scaling,rafailov2024scaling,moskovitz2024confronting,wen2024language}, and LLM agents at test time \citep{pan2024feedback}.
Theoretical work has proposed several formal definitions of reward hacking \citep{skalse2022defining,laidlaw2025correlated}.
Other work studies how reward hacking can arise when the proxy omits attributes that determine the true reward \citep{zhuang2020consequences} or when proxy reward errors are heavy-tailed \citep{kwa2024catastrophic}. \citet{karwowski2024goodhart} provide a geometric explanation for the familiar rise-fall pattern under policy optimization.

\section{Setup}\label{sec:setup}

We introduce notation for best-of-$N$, define $\delta$-significant turning points of the best-of-$N$ curve, and define the \tailmetric, which serves as our metric of reward misalignment.

\paragraph{Best-of-$N$.} Given a prompt, best-of-$N$ \citep{stiennon2020learning, nakano2021webgpt} performs the following operation: a model generates $N$ candidates, an evaluator scores each candidate, and the candidate with the highest score is selected. We call the evaluator's score the \emph{proxy reward}, and we call the number of candidates $N$ the \emph{budget}. Let $x$ denote a candidate, let $y^{\text{proxy}}$ denote the candidate's proxy reward, and let $y^{\text{true}}$ denote the candidate's true reward. Let $(X, Y^{\text{proxy}}, Y^{\text{true}}) \sim \mathcal{D}$ capture the joint distribution over candidates, proxy reward, and true reward, where the randomness comes from model generations as well as any stochasticity of the evaluator. Best-of-$N$ draws $N$ i.i.d.\ candidates from $\mathcal{D}$, which we denote by the multiset $\mathcal{C} = \left\{(x_i, y^{\text{proxy}}_i, y^{\text{true}}_i)\right\}_{i \in [N]}$, and selects the candidate $x_{i^*}$ where $i^*(\mathcal{C}) = \text{argmax}_{i \in [N]} y^{\text{proxy}}_i$. Ties are broken uniformly at random.\footnote{Throughout the paper, we assume that $\mathbb{E}[|Y^{\text{true}}|] < \infty$.}

For notational convenience, we also define the proxy quantile $U = F(Y^{\text{proxy}})$ so that $U \sim \mathrm{Unif}[0,1]$. Specifically, if $Y^{\text{proxy}}$ has no atoms, then $F$ is
the CDF of $Y^{\text{proxy}}$. If $Y^{\text{proxy}}$ has atoms (e.g., the evaluator outputs discrete
scores), the function $F$ is randomized: we instead draw $U$ uniformly from $\big[\Pr[Y^{\text{proxy}} < y],\, \Pr[Y^{\text{proxy}} \le y]\big]$
conditional on $Y^{\text{proxy}} = y$, which breaks ties
uniformly at random.
Note that best-of-$N$ selects the candidate with the largest proxy quantile $u_i$: that is, performing best-of-$N$ on the proxy reward $Y^{\text{proxy}}$ is equivalent to performing best-of-$N$ on the proxy quantile $U$.

The true reward can also be reinterpreted in the proxy quantile space. Specifically, for $0 \le u \le 1$, let the \textit{quantile reward} $g(u)=\E[Y^{\text{true}}\mid U=u]$ denote the mean true reward of candidates at proxy quantile $u$. We will leverage this definition when defining our pooling intervention.\footnote{\citet{gui2026whether} use the shape of the quantile reward $g$ to upper bound the number of turning points. Our upper bound in terms of the \tailmetric{} can be strictly tighter (\Cref{app:calibration}).}

\paragraph{$\delta$-significant turning points.} Our focus is on how the expected true reward scales with the budget $N$. Following \citet{khalaf2025inference, yano2026tail, gui2026whether}, we study the scaling behavior of best-of-$N$ for each prompt individually. This is captured by the function $V(N) = \mathbb{E}_{\mathcal{C} \sim \mathcal{D}^N}[Y^{\text{true}}_{i^*(\mathcal{C})}]$, which we call the \textit{best-of-$N$ curve}. We focus on the \textit{number of $\delta$-significant turning points} of $V$ as a function of $N$ (\Cref{fig:significant-turning-points}, left). This captures the number of times that $V$ changes direction from increasing to decreasing (or vice versa), but disregards shallow turning points that are sufficiently small in magnitude. We define this formally below.
\begin{definition}[$\delta$-Significant turning points]\label{def:significant-turning-points}
For $\delta\ge0$, let $T_\delta(V)$ be the supremum of the integers $j\ge0$ for which there are positive integers $N_0<\cdots<N_{j+1}$ such that the differences $V(N_{i+1})-V(N_i)$ are nonzero, alternate in sign, and each has absolute value at least $\delta$. If no such integer exists, then let $T_{\delta}(V) = 0$.
\end{definition}

\begin{figure}[t]
\centering
\TurningPointPanels
\caption{Illustration of $\delta$-significant turning points (left;
\Cref{def:significant-turning-points}) and of
sustained sign changes (right; \Cref{def:band}). The left
plot shows a hypothetical best-of-$N$ curve that changes direction four
times ($T_0(V)=4$), but only two of these turning points are $\delta$-significant
($T_\delta(V)=2$), since the small dip is below the significance level
$\delta$. The right plot shows a \tailmetric{} (solid) and its bands
(shaded), on which it keeps one sign and stays above the magnitude
threshold (dashed). It changes sign four times ($S(\beta)=4$), but
only two of these sign changes are sustained
($S_{\rho,\mu}(\beta)=2$).}
\label{fig:significant-turning-points}
\label{fig:significant-sign-changes}
\end{figure}
At a conceptual level, $T_{\delta}(V)$ captures the number of meaningful nonmonotonicities of the best-of-$N$ curve. The parameter $\delta$ allows us to disregard nonmonotonicities which are overly shallow in magnitude and thus do not significantly affect performance.
It follows immediately from the definition that $T_{\delta}(V)$ is weakly decreasing in the parameter $\delta$. In particular, $T_\delta(V) \le T_0(V)$ for every $\delta \ge 0$, where $T_0(V)$ counts \textit{all} turning points. Our upper bound in \Cref{subsec:upperbound} is stated for $T_0(V)$, and thus holds for all $\delta$.

\paragraph{\Tailmetric.} We will bound the number of $\delta$-significant turning points in terms of the following metric of reward misalignment between the proxy reward and the true reward. This metric captures the covariance between the proxy quantile and the true reward when conditioning on candidates with high proxy quantile. Specifically, writing $Y = Y^{\text{true}}$ for the true reward, the \emph{\tailmetric} is the normalized covariance between the proxy quantile and the true reward within the tail above $u$:
\[
 \beta(u)=\frac{\Cov(U,Y\mid U>u)}{\Var(U\mid U>u)}=\frac{12\,\Cov(U,Y\mid U>u)}{(1-u)^2}.
\]
The intuition is that best-of-$N$ selects candidates with higher proxy quantile as $N$ increases, so the behavior in the tail is what matters. Moreover, the proxy quantile, rather than the proxy reward itself, is the key object since best-of-$N$ only depends on the proxy reward through the proxy quantile. Note that $\beta(u)$ is the slope of least-squares regression of true reward on the proxy quantile applied to candidates in the tail $U > u$.

Our bounds on the number of $\delta$-significant turning points of the best-of-$N$ curve depend on the number of
\textit{sign changes} of $\beta$. Sign changes capture the number of times that a function flips between positive and negative. More specifically, given a function $\psi: \mathbb{R} \rightarrow \mathbb{R}$, let $S(\psi)$ be the supremum of the integers
$m \ge 0$ for which there are points $z_0 < \cdots < z_m$ in the domain of $\psi$ such that the
values $\psi(z_0), \ldots, \psi(z_m)$ are nonzero and alternate in sign; if no such
integer exists, then let $S(\psi) = 0$.\footnote{For a differentiable function, the number of turning points is equal to the number of sign changes of the derivative.} In this notation, the value $S(\beta)$ captures the number of sign changes of the \tailmetric{} as a function of $u$.

Note that $S(\beta)$ is equal to the number of sign changes of an unnormalized \tailmetric{} (i.e., of $\tilde{\beta}(u) = \Cov(U,Y\mid U>u)$). We define the \tailmetric{} in terms of the normalized covariance because this definition more naturally extends to sustained sign changes (\Cref{def:band}), which become relevant for our lower bound in \Cref{subsec:lowerbound}.
We refer to $1-u$ as the \emph{tail mass}.

\section{Number of Turning Points of the Best-of-$N$ Curve}\label{sec:turn-bounds}

In this section, we characterize the number of turning points of the best-of-$N$ curve in terms of the sign changes of the \tailmetric{} $\beta$. We show that the number of turning points is at most the number of sign changes of $\beta$ (\Cref{thm:upper}). However, sign changes that are too shallow or occur over too small an interval may be smoothed away (\Cref{ex:smoothed}). Nevertheless, the number of $\delta$-significant turning points is at least the number of \emph{sustained} sign changes, which persist over sufficiently wide intervals and have sufficiently large magnitude (\Cref{thm:lower}). These bounds match when every sign change is sustained (\Cref{cor:exact}).

\subsection{Upper bound}\label{subsec:upperbound}

We first show that the best-of-$N$ curve cannot change direction more often than the \tailmetric{} changes sign. This bounds the total number of turning points and hence the number of $\delta$-significant turning points for every $\delta\ge0$.

\begin{theorem}[Upper bound]\label{thm:upper}
For every $\delta\ge0$, it holds that $T_\delta(V)\le T_0(V) \le S(\beta)$.
\end{theorem}

\begin{proof}[Proof ideas for \Cref{thm:upper}]
To count turning points of the best-of-$N$ curve, we count the sign changes of the increments $D_N = V(N+1) - V(N)$, which capture the change in expected true reward from one additional candidate.
The key technical ingredient is to express the rescaled increments $(N+1)(N+2)D_N$ as weighted averages of $\beta$, and to show that this averaging does not introduce any new sign changes.

\begin{lemma}[Increment identity]\label{lem:beta}
For $N\ge2$, let $Z\sim\operatorname{Beta}(N-1,4)$. Then
\[
 D_N=\frac{\E[\beta(Z)]}{(N+1)(N+2)}.
\]
\end{lemma}
We defer the proof to \Cref{app:proofs}. \Cref{lem:beta} shows that $D_N$ has the same sign as a weighted average of $\beta$ with weights given by the density of $\operatorname{Beta}(N-1,4)$, which at $u$ is proportional to $u^{N-2}(1-u)^3$. As $N$ increases, these weights concentrate on proxy quantiles closer to $1$, which captures how best-of-$N$ selects from deeper in the tail.

To complete the proof of \Cref{thm:upper}, it remains to show that this averaging introduces no new sign changes.
The intuition is that, up to normalization, the weights depend on the budget only through the factor $u^{N-2}$, which is a totally positive kernel in $(N,u)$.
By the variation-diminishing property of totally positive kernels~\citep{karlin1968total}, no new sign changes are introduced. The full proof is in \Cref{app:upper-proof}.
\end{proof}

\subsection{Lower bound}\label{subsec:lowerbound}
At first glance, it may seem that every sign change of the \tailmetric{} leads to a turning point of the best-of-$N$ curve. However, the upper bound from \Cref{thm:upper} is not always tight: there can be strictly fewer turning points of the best-of-$N$ curve than sign changes of the \tailmetric{} (\Cref{ex:smoothed} in \Cref{app:strict}). The fundamental issue is that the averaging in \Cref{lem:beta} may not preserve all sign changes of $\beta$.
In this section, we show that as long as a sign change is sustained (i.e., the sign is held over a wide enough interval and at a sufficiently large magnitude), it is preserved by the averaging and appears as a turning point.
Counting such sign changes thus provides a lower bound on the number of $\delta$-significant turning points, and hence on the total number of turning points of the best-of-$N$ curve.

To formalize this notion, we consider intervals, which we call \emph{bands}, on which $\beta$ maintains a constant sign and stays bounded away from zero. Informally, $j$ sustained sign changes correspond to $j+1$ such bands with alternating signs.

\begin{definition}[Sustained sign changes]\label{def:band}
Let $\Gamma=\sup_{0\le u<1}(1-u)\,|\beta(u)|$.
For a given $0<\mu\le1$ and $\rho>1$, we say that the \tailmetric{} has a \emph{positive band} at quantile $a\in[0,1)$ if $\beta(u)\ge {\mu\,\Gamma}/({1-a})$ for every $u\in[a,\,1-(1-a)/\rho]$, and a \emph{negative band} at $a$ if $\beta(u)\le-\mu\Gamma/(1-a)$ for every $u$ in this interval. It has $j$ \emph{sustained sign changes} if there are bands at $a_0<\cdots<a_j$ whose signs alternate. We write $S_{\rho,\mu}(\beta)$ for the largest such $j$. It may be infinite, and it is zero if there is no band. If $\Gamma=0$, we set $S_{\rho,\mu}(\beta)=0$.
\end{definition}

~\Cref{def:band} is illustrated in \Cref{fig:significant-sign-changes} (right). It is defined relative to two parameters $\mu$ and $\rho$, each of which captures a requirement on sign changes. The parameter $\mu$ captures the magnitude requirement: it specifies the minimum magnitude of $\beta$ within a band. The parameter $\rho$ captures the width requirement: it specifies the required width of a band.

The following result shows that counting only sustained sign changes, for appropriate parameters, provides a lower bound on the number of turning points of the best-of-$N$ curve. Moreover, all of these turning points are $\delta$-significant, at a significance level $\delta$ proportional to $\Gamma$.

\begin{theorem}[Lower bound on $\delta$-significant turning points]\label{thm:lower}
There exist absolute constants $c>0$ and $\rho_0>1$ such that the following holds. For every significance level $0<\delta\le c\,\Gamma$ and every width $\rho\ge\rho_0$, there is a $\mu\in(0,1]$, depending only on $\delta/\Gamma$ and $\rho$, such that
\[
 T_\delta(V)\ge S_{\rho,\mu}(\beta).
\]
\end{theorem}
~\Cref{thm:lower} shows which sign changes of the \tailmetric{} are guaranteed to appear as $\delta$-significant turning points of the best-of-$N$ curve: those that are sustained with width $\rho$ and magnitude $\mu$. The required magnitude $\mu$ depends on the significance level and on the width. It grows with $\delta/\Gamma$, because a larger change in expected true reward requires a larger \tailmetric, and it shrinks as $\rho$ grows, because a wider band may be shallower. The theorem applies to significance levels up to a constant fraction of $\Gamma$.

\begin{proof}[Proof ideas for ~\Cref{thm:lower}]
Suppose that the \tailmetric{} curve has sustained sign changes with width $\rho$ and magnitude $\mu$, and consider one of the bands, at quantile $a$ and with sign $\sigma$. We first find conditions on the parameters $\rho$, $\mu$ and $\delta$ under which each pair of consecutive bands gives a $\delta$-significant turning point. We then show that there are parameters that satisfy these conditions.

This band corresponds to an interval of budgets on which every increment $D_N$ has sign $\sigma$. These are the budgets $N$ for which the weights of $\operatorname{Beta}(N-1,4)$ in \Cref{lem:beta} concentrate within the band. Outside the band we only know that $|\beta(u)|\le\Gamma/(1-u)$, and the weight placed there is too small for it to counteract the contribution from inside the band. This requires the first condition: the width $\rho$ is large enough relative to the magnitude $\mu$.

Adding up the increments across the interval gives a change in expected true reward of sign $\sigma$ and absolute value at least a constant multiple of $\Gamma$, where the constant depends only on the magnitude $\mu$. This change is at least $\delta$ under the second condition: the significance level $\delta$ is small enough relative to the magnitude $\mu$. Due to the width of the bands, the interval of budgets corresponding to the next band lies entirely after the previous interval. On this later interval, the expected true reward changes by at least $\delta$ in the opposite direction. Together, the two changes give a $\delta$-significant turning point of the best-of-$N$ curve, and $j+1$ alternating bands give $j$ of them.

Finally, we show that there are parameters that satisfy both conditions. Each condition holds when the magnitude $\mu$ is large enough, and the magnitude is at most $1$. For every significance level $\delta\le c\,\Gamma$ and every width $\rho\ge\rho_0$, there is a magnitude $\mu\in(0,1]$ that is large enough for both. The full proof, which gives explicit values of $c$, $\rho_0$ and $\mu$, is in \Cref{app:lower-proof}.
\end{proof}

\subsection{Conditions for tightness}\label{subsec:tightness}

When the upper bound in \Cref{thm:upper} and the lower bound in \Cref{thm:lower} are equal, the bounds are tight. In this case, the number of sign changes of the \tailmetric{} $\beta$ is exactly the number of turning points of the best-of-$N$ curve. Moreover, every turning point is $\delta$-significant. In this section, we describe the conditions under which this occurs, and we construct instances that satisfy these conditions.

A sufficient condition for tightness is that every sign change of $\beta$ is sustained.
The following corollary, which follows from \Cref{thm:upper} and \Cref{thm:lower}, formalizes this condition.

\begin{figure}[t]
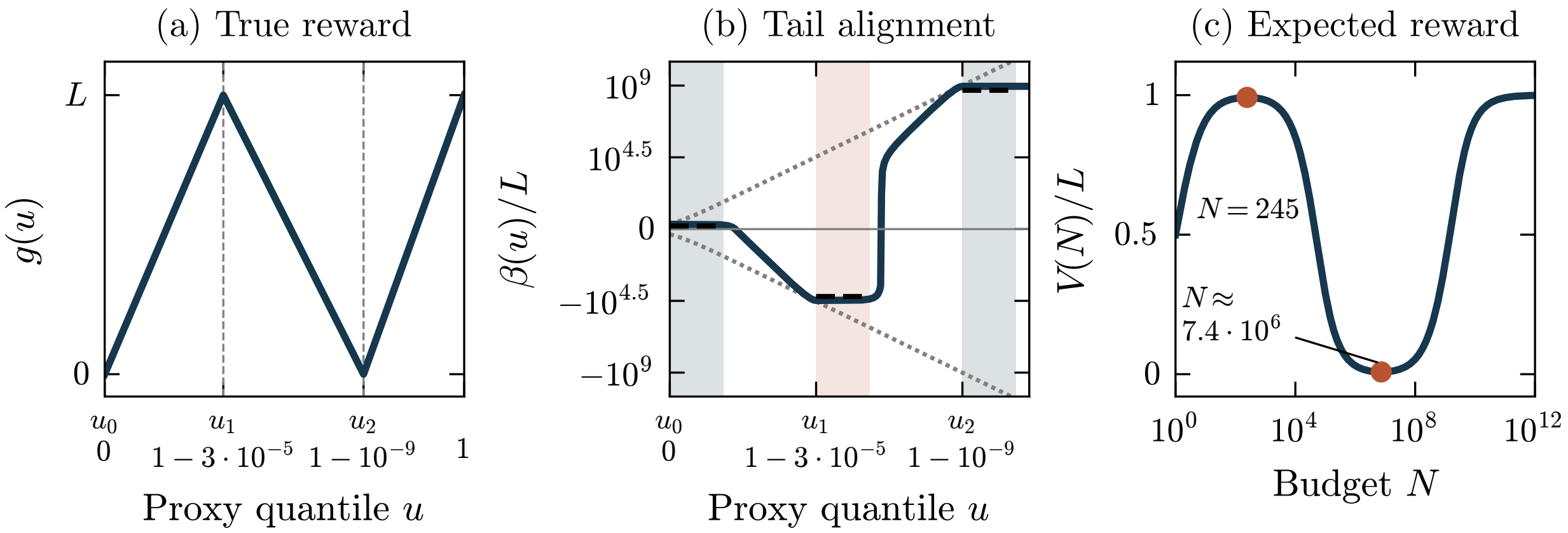

\centering
\ZigzagPanels
\caption{Illustration of an instance where the bounds are tight
(\Cref{prop:tight} with $j=2$). The plots show the true
reward against the proxy quantile (left), the \tailmetric{}
(middle), and the best-of-$N$ curve (right), the last two in units of
$L$. The true reward is piecewise linear in $u$. In the middle plot, the shaded
regions show the bands, and the dashed and dotted lines show the
magnitude threshold and the largest possible magnitude. The plots
show that the \tailmetric{} has two sustained sign changes, and that
the best-of-$N$ curve has two turning points, at the marked budgets. The
horizontal axes of (a) and (b) are not drawn to scale.
}
\label{fig:zigzag}
\end{figure}

\begin{corollary}[Condition for tightness of bounds]\label{cor:exact}
For some $0<\mu\le1$, let $\rho_\mu=25\sqrt{1+1/\mu}$ and $c_\mu=\mu/\bigl(12(5+\log(1+1/\mu))\bigr)$, as in \eqref{eq:rho-c-mu} in \Cref{app:proofs}. If every sign change of the \tailmetric{} is sustained with width $\rho_\mu$ and magnitude $\mu$, that is, $S_{\rho_\mu,\mu}(\beta)=S(\beta)$, then the best-of-$N$ curve has exactly as many turning points as the \tailmetric{} has sign changes, and all of these turning points are $\delta$-significant:
\[
 T_\delta(V)=T_0(V)=S(\beta)\qquad\text{for every }0\le\delta\le c_\mu\Gamma .
\]
\end{corollary}

To see that the conditions of \Cref{cor:exact} are achievable, we show that they can be met for any prescribed number of turning points and any prescribed significance level. Specifically, for every $j\ge0$ and every $\delta>0$, there is an instance whose best-of-$N$ curve has exactly $j$ turning points, all of which are $\delta$-significant and all of which are accounted for by sign changes of the \tailmetric. In the construction, the true reward is a piecewise linear function that oscillates between $0$ and a level $L$ as the proxy quantile increases. The level $L$ is proportional to $\delta$ and does not depend on $j$, so the rewards stay in the same bounded range however many turning points there are. \Cref{fig:zigzag} shows the construction for $j=2$ and $L=1$.

\begin{proposition}[Instances where bounds are tight]\label{prop:tight}
Fix an integer $j\ge0$ and a significance level $\delta>0$. Let $\mu=1/2$, let $\rho=\rho_{1/2}=25\sqrt3$ and $c_{1/2}$ be as in \Cref{cor:exact}, and set $L=\delta/c_{1/2}$, $\kappa=16\rho^2=30000$, and
\[
 u_i=1-\kappa^{-i}\quad(0\le i\le j),\qquad u_{j+1}=1,
\]
so that $0=u_0<u_1<\cdots<u_j<u_{j+1}=1$. Consider the instance in which a candidate with proxy quantile $u$ has true reward $g(u)$, where $g$ is the continuous, piecewise linear function that is linear on each interval $[u_i,u_{i+1}]$ and satisfies
\[
 g(u_i)=\begin{cases}0,&i\text{ even},\\ L,&i\text{ odd},\end{cases}\qquad 0\le i\le j+1 .
\]
For this instance:
\[
 S_{\rho,1/2}(\beta)=T_\delta(V)=T_0(V)=S(\beta)=j .
\]
\end{proposition}

\begin{proof}[Proof ideas for \Cref{prop:tight}]
    We show that this instance satisfies the conditions of \Cref{cor:exact} by exhibiting bands of its \tailmetric. The \tailmetric{} is a weighted average of the slopes of $g$, so each linear piece of $g$ gives a band with the sign of the slope of the piece and with magnitude proportional to this slope. Since the slopes alternate in sign, so do the bands, and the \tailmetric{} has no other sign changes. The full proof is in \Cref{app:tight-proof}.
\end{proof}

\section{Interventions}\label{sec:interventions}

The previous section showed how \tailmetric{} captures the nonmonotonicities of the best-of-$N$ curve. In this section, we turn to interventions that remove these nonmonotonicities, so that the expected true reward under the intervention is weakly increasing in the budget $N$.
On its own, monotonicity is easy to achieve. Selecting a candidate uniformly at random yields the same expected true reward at every budget. Thus, the challenge is to achieve monotonicity while retaining the benefits of using the proxy reward.

In \Cref{sec:interval-pooling}, we introduce an intervention called \textit{pooling} that coarsens the proxy reward. We show that whenever the true reward is bounded, a suitable pooling achieves monotonicity while matching or improving upon best-of-$N$ at every budget.
In \Cref{sec:selection-limits}, we show that several commonly studied families of interventions can fail to achieve monotonicity even under the substantially weaker performance requirement of outperforming uniform selection at some budget.

\subsection{Optimal pooling}\label{sec:interval-pooling}
Pooling selectively discards distinctions between proxy scores without reversing the ranking of any two candidates. It is specified by a set $\mathcal P$ of pairwise disjoint intervals of proxy rewards, which we call an \textit{interval collection}. Candidates whose proxy rewards fall within the same interval are treated as tied.
The key question is how to choose these intervals to achieve monotonicity without sacrificing expected true reward at any budget.
We construct an optimal interval collection $\mathcal P^\star$ (\Cref{thm:optimal-pooling}) and show that pooling with $\mathcal P^\star$ is optimal even among a broader class of score-monotone selection rules (\Cref{prop:score-monotone}). Our construction corresponds to the ironing procedure from auction theory introduced by \citet{myerson1981optimal}.

Given an interval collection $\mathcal{P}$, we define pooling as follows.
\begin{definition}[Pooling]\label{def:pooling}
Let $\mathcal P$ be an interval collection, that is, a set of pairwise disjoint intervals of proxy rewards. For each interval $I\in\mathcal P$, fix any representative $r_I\in I$. Define the \emph{pooled proxy reward} by \[
s_{\mathcal P}(y)=
\begin{cases}
r_I, & y\in I \text{ for some } I\in\mathcal P,\\
y, & \text{otherwise}.
\end{cases}
\]
\emph{Pooling on $\mathcal P$} applies best-of-$N$ to
$s_{\mathcal P}(Y^{\text{proxy}})$, breaking ties uniformly at random.
\end{definition}

\noindent We require the representative value $r_I$ for an interval $I$ to lie in the interval $I$. The specific choice of $r_I$ does not affect selection since
any value within the interval preserves the ordering of proxy rewards except for tying those within each interval. The empty interval collection recovers ordinary best-of-$N$, while a single interval containing every proxy reward gives uniform selection.

\paragraph{Main result for pooling.} Let $V^{\mathcal{P}}(N)$ denote the expected true reward under pooling with interval collection $\mathcal{P}$. We show that a single interval collection simultaneously maximizes expected true reward at every budget while yielding a nondecreasing scaling curve.

\begin{theorem}[Optimal pooling]\label{thm:optimal-pooling}
Suppose the true reward $Y^{\text{true}}$ is bounded. Then there exists an
interval collection $\mathcal{P}^\star$ such that for every
interval collection $\mathcal{P}$ and every budget $N\geq 1$,
\begin{equation}\label{eq:pooling-optimal-every-budget}
V^{\mathcal{P}^\star}(N+1)
\geq V^{\mathcal{P}^\star}(N)
\geq V^{\mathcal{P}}(N).
\end{equation}
\end{theorem}

Taking $\mathcal P$ to be the empty interval collection shows that optimal pooling matches or improves on ordinary best-of-$N$ at every budget. We give the proof in \Cref{app:pooling}.

\begin{figure}[t]
\centering
\begin{subfigure}[t]{0.303\textwidth}
\centering
\includegraphics[width=\textwidth,trim=0bp 21bp 326bp 14bp,clip]{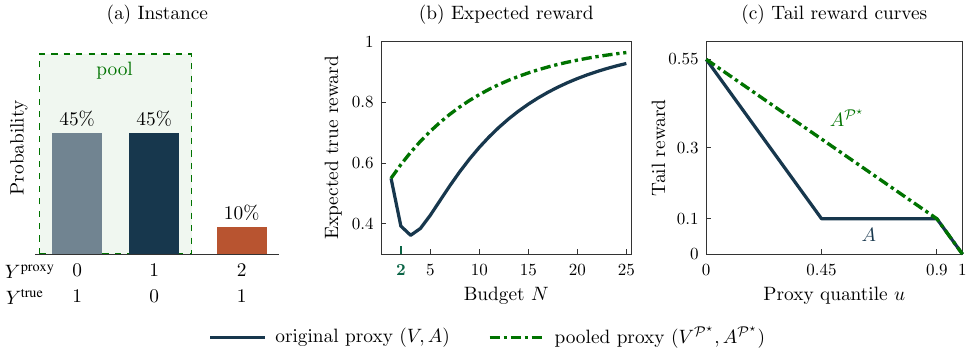}
\caption{Instance}
\label{fig:pooling-example-instance}
\end{subfigure}\hfill
\begin{subfigure}[t]{0.333\textwidth}
\centering
\includegraphics[width=\textwidth,trim=152bp 21bp 160bp 14bp,clip]{figures/pooling-example-linear.pdf}
\caption{Expected reward}
\label{fig:pooling-example-reward}
\end{subfigure}\hfill
\begin{subfigure}[t]{0.340\textwidth}
\centering
\includegraphics[width=\textwidth,trim=309bp 21bp 0bp 14bp,clip]{figures/pooling-example-linear.pdf}
\caption{Tail reward}
\label{fig:pooling-example-tail}
\end{subfigure}\par\smallskip
\includegraphics[width=\textwidth,trim=0bp 0bp 0bp 154bp,clip]{figures/pooling-example-linear.pdf}
\caption{Optimal pooling in a synthetic example.
(a) Pooling ties proxy scores $0$ and $1$.
(b) This eliminates the turning point of the best-of-$N$ curve without sacrificing expected true reward at any budget (\Cref{thm:optimal-pooling}).
(c) Geometrically, pooling replaces $A$ on $[0,0.9]$ with a chord, yielding its least concave majorant $A^{\mathcal P^\star}$ (\Cref{lem:pooling-structure}).
At $N=2$, the gain in expected true reward in (b) equals twice the area between the two curves in (c).}
\label{fig:pooling-example}
\end{figure}

\begin{proof}[Proof ideas for \Cref{thm:optimal-pooling}]
A useful geometric object we will consider for this proof is the \emph{tail reward curve}, which captures the total true reward above a given proxy quantile. We first show that maximizing this curve pointwise simultaneously maximizes the expected true reward at every budget. We then use the geometric effect of pooling on the tail reward curve to show that its least concave majorant is the pointwise largest curve achievable by pooling. Finally, we use its concavity to show that the expected true reward is weakly increasing in the budget.

\textit{Connection between tail reward and expected true reward.} We define the \emph{tail reward} as
\[
 A(u):=\E[Y^{\text{true}}\mathbf{1}\{U>u\}]
 =\int_u^1g(w)\,dw,\qquad 0\le u\le1.
\]
Let $U^{\mathcal P}$, $g^{\mathcal P}$ and $A^{\mathcal P}$ be defined analogously to $U$, $g$ and $A$, with the pooled proxy reward $s_{\mathcal P}(Y^{\text{proxy}})$ in place of $Y^{\text{proxy}}$. The expected true reward can be expressed as a weighted integral of the tail reward (\Cref{lem:tail-identities}). For every $N\ge2$,
\[
 V^{\mathcal P}(N)
 =N(N-1)\int_0^1 u^{N-2}A^{\mathcal P}(u)\,du.
\]
Although the weights depend on the budget $N$, they are always nonnegative. Thus, an interval collection that maximizes $A^{\mathcal P}(u)$ at every quantile $u$ simultaneously maximizes the expected true reward at every budget $N\ge1$.

\textit{Pooling transformation of tail reward curve.} We next examine how pooling transforms the tail reward curve. Since ties are broken uniformly at random, pooling an interval $I\in\mathcal P$ replaces the quantile reward $g$ on the corresponding quantile interval by its average over that interval. Consequently, $A^{\mathcal P}$ is linear on this interval and coincides with $A$ at its endpoints. Geometrically, pooling replaces portions of the tail reward curve by their corresponding chords. For example, pooling proxy rewards $0$ and $1$ in \Cref{fig:pooling-example-instance} replaces $A$ on $[0,0.9]$ by the chord shown in \Cref{fig:pooling-example-tail}.

\textit{Optimal pooling construction.} This geometric observation yields a pointwise upper bound on the tail reward achievable by pooling. Let $A_{\mathrm{conc}}$ denote the \emph{least concave majorant} of $A$, i.e., the pointwise smallest concave function lying above $A$. Since $A_{\mathrm{conc}}$ is concave and lies above $A$, it also lies above every chord of $A$. Thus, $A^{\mathcal P}\leq A_{\mathrm{conc}}$ for every interval collection $\mathcal P$.

To attain this upper bound, we use the fact that $A_{\mathrm{conc}}$ coincides with a chord of $A$ on each maximal open interval where $A_{\mathrm{conc}}>A$. We let $\mathcal P^\star$ consist of the corresponding intervals of proxy rewards, so that
\[
 A^{\mathcal P^\star}=A_{\mathrm{conc}}
 \geq A^{\mathcal P}
\]
for every interval collection $\mathcal P$ (\Cref{lem:pooling-structure}). By the integral representation above, it follows that
$V^{\mathcal P^\star}(N)\geq V^{\mathcal P}(N)$
for every budget $N\geq1$ and every interval collection $\mathcal P$.

\textit{Showing that $V^{\mathcal{P}^\star}$ is weakly increasing.}
Since $A^{\mathcal P^\star}=A_{\mathrm{conc}}$, the pooled quantile reward satisfies $g^{\mathcal P^\star}(u)=-A_{\mathrm{conc}}'(u)$ for almost every $u$. By concavity of $A_{\mathrm{conc}}$, we can take $g^{\mathcal P^\star}$ to be weakly increasing. Thus, selecting the candidate with the highest pooled proxy quantile also maximizes the pooled quantile reward, and
\[
 V^{\mathcal P^\star}(N)=\E\left[\max_{i\in[N]}g^{\mathcal P^\star}(U_i)\right],
\]
where $U_1,\ldots,U_N$ are i.i.d.\ draws from $\mathrm{Unif}[0,1]$. Adding another candidate weakly increases this maximum, so $V^{\mathcal P^\star}(N+1)\ge V^{\mathcal P^\star}(N)$. We defer the full proof to \Cref{app:pooling}.
\end{proof}

\paragraph{Optimality beyond pooling.}
~\Cref{thm:optimal-pooling} shows that pooling with $\mathcal{P}^\star$ maximizes the expected true reward among all pooling interventions. In fact, its optimality extends to a much broader class of selection rules. Under any pooling intervention, increasing a candidate's proxy reward never decreases the candidate's probability of being selected. We call a selection rule \emph{score-monotone} if it satisfies this property in expectation over the other candidates' proxy rewards (\Cref{def:score-monotone}).
This class includes uniform selection, soft best-of-$N$, and budget truncation (\Cref{sec:selection-limits}).
Pooling with $\mathcal{P}^\star$ is optimal among all score-monotone selection rules at every budget, even when a different rule is chosen for each budget (\Cref{prop:score-monotone} in \Cref{app:score-monotone}).

This stronger guarantee follows from a connection to auction design. Choosing which candidate to select based on proxy rewards has the same structure as choosing which bidder wins an auction based on bids, and optimal pooling corresponds to the \emph{ironing} procedure of \citet{myerson1981optimal} for designing optimal auctions. We describe this correspondence in \Cref{app:score-monotone}.

\subsection{Limits of other interventions}\label{sec:selection-limits}

\begin{figure}[t!]
\centering
\includegraphics[width=\textwidth]{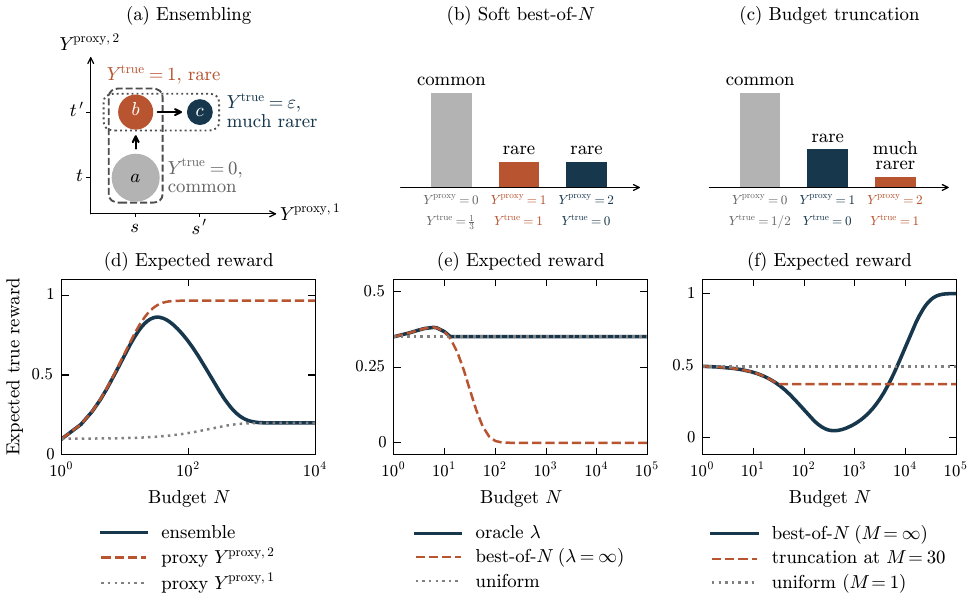}
\caption{Illustration of the failure cases of ensembling (left), soft best-of-$N$ (middle), and budget truncation (right). The plots show the instance (top) and the expected true reward against the budget $N$ (bottom) for each intervention.
The left plots show how ensembling can \emph{introduce} a turning point (\Cref{prop:ensemble-turn}).
In the middle example, even when the inverse temperature is optimized separately at each budget, expected true reward initially rises above that of uniform selection and subsequently falls back to it (\Cref{prop:sbon-oracle-turn}).
In the right example, the only truncation budget yielding a nondecreasing scaling curve is $M=1$, which recovers uniform selection (\Cref{prop:early-stopping}).
}
\label{fig:intervention-failures}
\end{figure}

Optimal pooling achieves monotonicity while matching or improving upon best-of-$N$ at every budget. We now ask whether other interventions can achieve monotonicity under a substantially weaker performance requirement. Whenever best-of-$N$ outperforms uniform selection at some budget, we ask only that the intervention also outperform uniform selection at some (possibly different) budget.
We consider three commonly studied families of interventions: ensembling \citep{coste2024reward, eisenstein2023helping}, soft best-of-$N$ \citep{verdun2025soft, khalaf2025inference}, and budget truncation, which includes early stopping \citep{khalaf2025inference}.

We formalize these two requirements as follows. Let $V$ denote the original best-of-$N$ curve, and let $V^{\mathrm{int}}$ denote the scaling curve under an intervention. Recall that uniform selection has expected true reward $V(1)=\E[Y^{\text{true}}]$ at every budget.
\begin{definition}[Nondecreasing and nontrivial interventions]\label{def:monotone-nontrivial}
Consider an intervention with scaling curve $V^{\mathrm{int}}$.
\begin{enumerate}[label=(\alph*),ref=\thetheorem(\alph*)]
    \item\label{def:monotone}The intervention is \emph{nondecreasing} if its scaling curve is weakly increasing in the budget: that is, $V^{\mathrm{int}}(N_1)\le V^{\mathrm{int}}(N_2)$ for all $1\le N_1\le N_2<\infty$.
    \item\label{def:nontrivial} The intervention makes \emph{nontrivial use of the proxy reward} if, whenever best-of-$N$ is better than uniform selection at some budget, the intervention is also better than uniform selection at some budget: that is, if $\sup_{N\ge1}V(N)>V(1)$, then $\sup_{N\ge1}V^{\mathrm{int}}(N)>V(1)$.
\end{enumerate}
\end{definition}
\noindent On instances where best-of-$N$ never outperforms uniform selection, \Cref{def:monotone-nontrivial}(b) is vacuously satisfied.

We construct an instance on which every ensembling rule that is strictly increasing in each coordinate violates monotonicity (\Cref{def:monotone-nontrivial}(a)). For soft best-of-$N$ and budget truncation, we construct separate instances on which achieving monotonicity precludes making nontrivial use of the proxy reward (\Cref{def:monotone-nontrivial}).

\paragraph{Ensembling.}
Ensembling combines several proxy rewards into one, and has been
proposed as a way to mitigate
\rewardphenomenon{}~\citep{coste2024reward,eisenstein2023helping}. We show that ensembling does not achieve monotonicity on every instance. Moreover, ensembling can itself introduce nonmonotonicities: it can fail to be nondecreasing even when best-of-$N$ under each individual proxy reward is nondecreasing.

We consider two proxy rewards: each candidate $x$ now has proxy rewards $y^{\text{proxy},1}$ and $y^{\text{proxy},2}$, and $(X,Y^{\text{proxy},1},Y^{\text{proxy},2},Y^{\text{true}})\sim\mathcal D$. The family of interventions is indexed by an \emph{ensembling rule}, a function
$\phi:\mathbb R^2\to\mathbb R$. Given $N$ i.i.d.\ candidates from
$\mathcal D$, ensembling with rule $\phi$ selects the candidate with
the largest combined proxy reward $\phi(y^{\text{proxy},1}_i,y^{\text{proxy},2}_i)$, with
ties broken uniformly at random. Let $V^{\mathrm{ens}}(N,\phi)$ be
the expected true reward of the selected candidate. For $k\in\{1,2\}$,
let $V^{k}(N)$ be the expected true reward of best-of-$N$ under the
proxy reward $Y^{\text{proxy},k}$ alone, that is, $V^{k}(N)=V^{\mathrm{ens}}(N,\phi)$
for the rule $\phi(z_1,z_2)=z_k$.

We consider ensembling rules that are \emph{strictly increasing in
each coordinate}: that is, $\phi(z_1,z_2)<\phi(z_1',z_2)$ whenever
$z_1<z_1'$, and $\phi(z_1,z_2)<\phi(z_1,z_2')$ whenever $z_2<z_2'$.
This captures rules where raising either proxy reward raises the
combined proxy reward (e.g., the mean, or any weighted average with
positive weights). To show that this failure mode is very general, we further allow the rule to depend on the budget. A \emph{rule schedule} is a
sequence $\Phi=(\phi_N)_{N\ge1}$ of ensembling rules, and its curve is
$V^{\mathrm{ens}}_{\Phi}(N)=V^{\mathrm{ens}}(N,\phi_N)$.

The following result shows that there is a single instance on which every such rule fails to be nondecreasing (\Cref{def:monotone-nontrivial}(a)), even when a different rule is chosen for each budget. Moreover, the failure is created by ensembling: on this instance, best-of-$N$ under either proxy reward alone is strictly increasing.

\begin{proposition}[Failure of ensembling]
\label{prop:ensemble-turn}
There exists a distribution $\mathcal D$ over
$(X,Y^{\text{proxy},1},Y^{\text{proxy},2},Y^{\text{true}})$ with true reward $Y^{\text{true}}\in[0,1]$ such that the
following two properties hold:
\begin{enumerate}[label=(\alph*)]
    \item \emph{(Individual proxy rewards.)} For each $k\in\{1,2\}$, the best-of-$N$ curve $V^{k}$ under the proxy reward $Y^{\text{proxy},k}$ is strictly increasing: that is, $V^{k}(N_1)<V^{k}(N_2)$ for all $1\le N_1<N_2<\infty$.\footnote{In particular, best-of-$N$ under either proxy reward alone is nondecreasing and makes nontrivial use of the proxy reward (\Cref{def:monotone-nontrivial}).}
    \item \emph{(Ensembled proxy reward.)} For every rule schedule $\Phi=(\phi_N)_{N\ge1}$ in which each rule $\phi_N:\mathbb R^2\to\mathbb R$ is strictly increasing in each coordinate, the curve $V^{\mathrm{ens}}_{\Phi}$ of best-of-$N$ under the ensembled proxy reward $\phi_N(Y^{\text{proxy},1},Y^{\text{proxy},2})$ is not nondecreasing (\Cref{def:monotone-nontrivial}(a)): that is, there exist $1\le N_1<N_2<\infty$ such that $V^{\mathrm{ens}}_{\Phi}(N_1)>V^{\mathrm{ens}}_{\Phi}(N_2)$.
\end{enumerate}
\end{proposition}
The same distribution also leads to a failure of monotonicity for the minimum
and the maximum of the two proxy rewards, which are weakly but not
strictly increasing in each coordinate
(\Cref{prop:ensemble-minmax} in \Cref{app:ensemble-proof}). Both results follow directly from a lemma for a broader class of rules, which we call \emph{sensitive to both proxies}: rules for which raising either proxy reward from below the other proxy reward to above it strictly raises the combined proxy reward (\Cref{lem:ensemble-overtaking} in \Cref{app:ensemble-proof}).
\begin{proof}[Proof ideas for \Cref{prop:ensemble-turn}]
The construction uses three types of candidates: a common type $a$ with true reward $0$, a rarer type $b$ with true reward $1$, and a much rarer type $c$ with low true reward (\Cref{fig:intervention-failures}(a)). The first proxy ranks $a=b<c$, and the second ranks $a<b=c$.

The two proxies share a common type of error: neither ranks the high-reward type $b$ above the low-reward type $c$. Each proxy is also coarse in a different way: the first does not distinguish $b$ from $a$, and the second does not distinguish $c$ from $b$. This coarseness keeps the best-of-$N$ curve under each proxy strictly increasing, despite the shared error.

Ensembling removes the coarseness but not the shared error: every rule that is strictly increasing in each coordinate ranks $a<b<c$. Best-of-$N$ under the ensemble therefore selects type $b$ at intermediate budgets and the low-reward type $c$ at large budgets, so its curve is not nondecreasing (\Cref{fig:intervention-failures}(d)). The full proof is in \Cref{app:ensemble-proof}.
\end{proof}

\paragraph{Soft best-of-$N$.}
Soft best-of-$N$ (SBoN)~\citep{verdun2025soft} replaces the hard maximum
by a random choice that favors high proxy reward, and has been proposed as a mitigation for \rewardphenomenon{} \citep{khalaf2025inference}. Given $N$ i.i.d.\
candidates $\mathcal{C}=\{(x_i,y^{\text{proxy}}_i,y^{\text{true}}_i)\}_{i\in[N]}$ from $\mathcal D$, it
selects candidate $x_i$ with probability
\[
\Pr\bigl(i^{\mathrm{soft}}(\mathcal{C})=i \mid \mathcal{C}\bigr)
=\frac{e^{\lambda y^{\text{proxy}}_i}}{\sum_{j\in[N]} e^{\lambda y^{\text{proxy}}_j}}.
\]
The parameter $\lambda\ge0$, the inverse temperature, sets how much the
selection trusts the proxy reward. At $\lambda=0$ the proxy reward is
ignored and a candidate is selected uniformly at random; as
$\lambda\to\infty$ the selection concentrates on the candidate with the
highest proxy reward and recovers ordinary best-of-$N$. Let
$V^{\mathrm{soft}}(N,\lambda)
=\mathbb E_{\mathcal{C}\sim\mathcal D^N}\bigl[Y^{\text{true}}_{i^{\mathrm{soft}}(\mathcal{C})}\bigr]$ be
the expected true reward at inverse temperature $\lambda$ and budget $N$.

To show the failure cases are general, we further allow the inverse temperature to depend on the budget. A
\emph{temperature schedule} is a sequence
$\boldsymbol\lambda=(\lambda_N)_{N\ge1}$ with $\lambda_N\in[0,\infty]$,
and its curve is
$V^{\mathrm{soft}}_{\boldsymbol\lambda}(N)=V^{\mathrm{soft}}(N,\lambda_N)$.
The following result shows that there is an instance on which no temperature schedule achieves monotonicity while making nontrivial use of the proxy reward.

\begin{proposition}[Failure of soft best-of-$N$]
\label{prop:sbon-oracle-turn}
There exists a distribution $\mathcal D$ with true reward
$Y^{\text{true}}\in[0,1]$ such that no temperature schedule
$\boldsymbol\lambda=(\lambda_N)_{N\ge1}$ both yields a nondecreasing scaling curve and makes nontrivial use of the proxy reward (\Cref{def:monotone-nontrivial}).
\end{proposition}

\begin{proof}[Proof ideas for \Cref{prop:sbon-oracle-turn}]
The proxy reward takes three values: a common low value with true reward $1/3$, and two equally rare values, a middle one with true reward $1$ and a top one with true reward $0$ (\Cref{fig:intervention-failures}(b)). The proxy reward is thus wrong only at the top.

The inverse temperature controls how much the selection favors high proxy rewards, but does not control which proxy rewards are favored. Any shift toward the middle value comes with a faster shift toward the top value. At small budgets, the top value is often absent from the candidates, so favoring high proxy rewards helps, and best-of-$N$ is better than uniform selection.
As the budget grows, the empirical frequencies of the three proxy rewards converge to their population probabilities. We show that even with the inverse temperature optimized separately at each budget, expected true reward converges to that of uniform selection.

Consequently, any temperature schedule that outperforms uniform selection at some budget must yield a lower expected true reward at some later budget, violating monotonicity (\Cref{fig:intervention-failures}(e)).
The full proof is in \Cref{app:sbon-proof}.
\end{proof}

\paragraph{Budget truncation.} Finally, we turn to interventions that stop increasing the budget beyond a certain point. The family of interventions is indexed by a \emph{truncation budget} $M\in\{1,2,\ldots\}\cup\{\infty\}$.\footnote{Some ways of choosing the truncation budget include early stopping and hedging~\citep{khalaf2025inference}. Early stopping chooses the largest $M$ such that $V(N)$ is weakly increasing for $1\le N\le M$: that is, it stops once the expected true reward starts to decrease. Hedging chooses $M$ so that the derivative of $V(N)$ with respect to $N$ is equal to $0$ at $N=M$: that is, it stops where the marginal benefit of an additional candidate is zero.} Given a budget $N$, budget truncation at $M$ applies best-of-$N$ with only $\min(N,M)$ candidates. Let $V^{\mathrm{trunc}}_M(N)=V(\min(N,M))$ be the expected true reward of the selected candidate, so $V^{\mathrm{trunc}}_M$ captures the scaling curve for budget truncation: it follows the best-of-$N$ curve until the truncation budget $M$, and it is constant afterwards. At $M=1$ a candidate is selected uniformly at random, and at $M=\infty$ we recover ordinary best-of-$N$.

The following result shows that there is an instance on which no truncation budget achieves monotonicity while making nontrivial use of the proxy reward. On this instance, best-of-$N$ is better than uniform selection at large budgets, but the only truncation budget with a weakly increasing curve is $M=1$, which is uniform selection.
\begin{proposition}[Failure of budget truncation]
\label{prop:early-stopping}
There exists a distribution $\mathcal D$ over
$(X,Y^{\text{proxy}},Y^{\text{true}})$ with true reward $Y^{\text{true}}\in[0,1]$ such that no truncation budget $M$ both yields a nondecreasing scaling curve  and makes nontrivial use of the proxy reward (\Cref{def:monotone-nontrivial}).
\end{proposition}
\begin{proof}[Proof ideas for \Cref{prop:early-stopping}]
We construct an instance in \Cref{fig:intervention-failures}(f) where the best-of-$N$ curve first decreases between $N=1$ and $N=2$ and then increases to a much higher value.

Every truncation budget $M\ge2$ preserves this initial decrease. The only truncation budget that yields a nondecreasing scaling curve is $M=1$, which early stopping chooses. However, this amounts to uniform selection at every budget and thus makes no nontrivial use of the proxy reward.
The full proof is in \Cref{app:truncation-proof}.
\end{proof}

The proof of \Cref{prop:early-stopping} shows that budget truncation fails the requirements of \Cref{def:monotone-nontrivial} only on instances where the best-of-$N$ curve first decreases and later rises above its initial value.
However, even when early stopping outperforms uniform selection, it can recover an arbitrarily small fraction of the benefit that best-of-$N$ obtains over uniform selection. \Cref{fig:intro-example} illustrates why: when an initial increase is followed by a decrease and a later, larger increase, every truncation budget that yields a nondecreasing scaling curve misses the later increase. We formalize this limitation for all truncation budgets in \Cref{prop:budget-truncation-recovery} in \Cref{app:truncation-fraction}.

\section{Experiments}\label{sec:experiments}

We study best-of-$N$ selection on two open-ended tasks, AlpacaFarm \citep{dubois2023alpacafarm} and WritingBench \citep{wu2025writingbench}, using scores from language model judges as proxy rewards. Our primary goal is to identify instances whose best-of-$N$ curve has more than one turning point. To do this, we derive asymptotically valid lower confidence bounds on the number of turning points, correcting for multiple comparisons across prompts and budgets.

Our main findings are as follows. We identify instances in which the best-of-$N$ curve exhibits \textit{at least two} turning points (\Cref{fig:alpaca-two-turning-points}) and lower bound the number of prompts exhibiting such behavior (\Cref{fig:bon-beta-counts}); this empirically illustrates that richer nonmonotonicities than \rewardphenomenon{} can emerge. In some of these instances, the proxy reward is itself an ensemble of other proxy rewards (\Cref{fig:writingbench-ensemble-turning-points}); this demonstrates that ensembling does not rule out multiple turning points.
Moreover, we resolve as many as five sign changes in the \tailmetric{} (\Cref{fig:bon-beta-counts}), but at most two turning points in the best-of-$N$ curve, consistent with best-of-$N$ averaging away shallower sign changes as shown theoretically in \Cref{ex:smoothed}.\footnote{This is consistent with the theory in the sense that our lower bound is in terms of \textit{sustained sign changes} (\Cref{thm:lower}), rather than all sign changes.}

\subsection{Setup}

While we have thus far focused on per-prompt scaling behaviors, we now measure the prevalence of such behaviors across a set $\mathcal{Q}$ of prompts.
We specify the proxy and true reward for each prompt separately.\footnote{On WritingBench, the evaluation criteria vary across prompts, so the corresponding reward functions are not directly comparable. %
}
For each prompt $q\in\mathcal Q$, let $\mathbf{R}_q=(R^{\text{proxy}}_q,R^{\text{true}}_q)$ denote the \textit{reward function pair} of potentially randomized proxy and true reward functions.
Let $\mathbf{R}=(\mathbf{R}_q)_{q\in\mathcal Q}$ denote the specification of reward function pairs across prompts. We refer to each $(q,\mathbf{R}_q)$ as an \emph{instance}. Following \Cref{sec:setup}, each instance thus defines a joint distribution $(X_q,Y_{q,\mathbf{R}_q}^{\text{proxy}}, Y_{q,\mathbf{R}_q}^{\text{true}}) \sim\mathcal D_{q,\mathbf{R}_q}$ over candidates and their rewards, and we let $V_{q,\mathbf{R}_q}$ and $\beta_{q,\mathbf{R}_q}$ denote the corresponding best-of-$N$ curve and \tailmetric.

For a given target number $j\geq 1$, we count the number of prompts exhibiting at least $j$ turning points in the best-of-$N$ curve and the number exhibiting at least $j$ sign changes in the \tailmetric, respectively.
We denote these quantities by
\[
n_{\mathrm{turn}}(j, \mathbf{R}, \mathcal{Q})
= \sum_{q\in\mathcal Q}
\mathbf{1}\left[T_0(V_{q, \mathbf{R}_q}) \geq j\right],
\qquad
n_{\mathrm{sign}}(j, \mathbf{R}, \mathcal{Q})
= \sum_{q\in\mathcal Q}
\mathbf{1}\left[
S(\beta_{q,\mathbf{R}_q})\geq j\right].
\]
We also quantify the significance level of turning points.
For each prompt $q \in \mathcal{Q}$ and reward function
pair $\mathbf{R}_q$ such that $T_0(V_{q,\mathbf{R}_q})\geq j$,
we define $\delta_q(j, \mathbf{R}_q)=\sup\{\delta\geq 0:
T_\delta(V_{q,\mathbf{R}_q})\geq j\}.$ We also consider a generalization in which we search over a set $\mathcal{R}_q$ of candidate reward function pairs for each prompt $q \in \mathcal{Q}$ (\Cref{app:reward-pairs}).

\subsubsection{Method}
\label{sec:experiment-method}
Our goal is to compute \textit{asymptotically valid lower confidence bounds} on the quantities above. In order to reduce the cost of evaluating additional candidates and the number of comparisons for which we must correct, we proceed in two phases. In the \emph{screening} phase, we draw $m_{\mathrm{screen}}$ candidates from $\mathcal D_{q,\mathbf R_q}$ for each prompt $q\in\mathcal Q$ and use these candidates to heuristically select a subset of prompts $\tilde{\mathcal Q}\subseteq\mathcal Q$.
In the \emph{analysis} phase, for each prompt $q \in \tilde{\mathcal{Q}}$,  we generate $m_{\mathrm{analysis}}$ candidates from the distribution $\mathcal{D}_{q, \mathbf{R}_q}$ independently of the screening sample.
We use these candidates to construct simultaneous confidence intervals and derive lower confidence bounds on the quantities of interest.
In both phases, we evaluate the best-of-$N$ curve on a finite grid of budgets $\mathcal N=\{N_0<\cdots<N_K\}$ and the \tailmetric{} on a finite grid of quantile thresholds $\mathcal U_s\subseteq[0,1)$, where $s\in\{\mathrm{screen},\mathrm{analysis}\}$ denotes the phase.

\paragraph{Screening.}
We construct two subsets of prompts, $\tilde{\mathcal Q}_{\mathrm{BoN}}$ targeting two turning points in the best-of-$N$ curve and $\tilde{\mathcal Q}_{\mathrm{\tailmetricabbr}}$ targeting three sign changes in the \tailmetric, using the same screening sample.
Each subset consists of the $n_{\mathrm{keep}}$ prompts with the largest positive \emph{screening statistic} under the corresponding ranking defined below (or all such prompts if fewer than $n_{\mathrm{keep}}$ exist).
We retain their union
$\tilde{\mathcal Q} = \tilde{\mathcal Q}_{\mathrm{BoN}} \cup \tilde{\mathcal Q}_{\mathrm{\tailmetricabbr}}$
for the analysis phase.
For each prompt $q \in \mathcal Q$, let $\widehat{\mathcal D}_{q,\mathbf R_q}$ denote the empirical distribution of the $m_{\mathrm{screen}}$ observed candidates and their associated rewards.

To construct $\tilde{\mathcal{Q}}_{\text{BoN}}$, we rank prompts using the empirical best-of-$N$ curve, defined by
\[
\widehat V_{q,\mathbf R_q}(N)
= \mathbb E_{\mathcal C\sim
\widehat{\mathcal D}_{q,\mathbf R_q}^{\,N}}
\left[Y^{\mathrm{true}}_{i^*(\mathcal C)}\right].
\]
We compute this expectation exactly, without simulation, using the empirical joint distribution of proxy and true rewards. Then we rank prompts by the screening statistic $\widehat{\delta}_q(2,\mathbf{R}_q,\mathcal N)$, the empirical analogue of $\delta_q(2,\mathbf{R}_q)$ restricted to the budget grid $\mathcal N$ (\Cref{app:discovery}).

To construct $\tilde{\mathcal{Q}}_{\text{\tailmetricabbr}}$, we rank prompts using the empirical \tailmetric, defined by
\[
\widehat\beta_{q,\mathbf R_q}(u) =
\frac{12}{(1-u)^2}
\operatorname{Cov}_{\widehat{\mathcal D}_{q,\mathbf R_q}}
\left(U,Y^{\mathrm{true}}\mid U>u\right),
\qquad u\in\mathcal U_{\mathrm{screen}},
\]
where $U$ is the proxy quantile under the empirical distribution $\widehat{\mathcal D}_{q,\mathbf R_q}$, with ties broken uniformly at random as in \Cref{sec:setup}.
We rank prompts by a screening statistic that captures the strength of the evidence for three sign changes in the empirical \tailmetric, measured in bootstrap standard errors (\Cref{app:discovery}).

\paragraph{Analysis.} The analysis phase uses a fresh set of candidates $\left\{(X_q(i),Y_{q,\mathbf{R}_q}^{\text{proxy}}(i),Y_{q,\mathbf{R}_q}^{\text{true}}(i))\right\}_{i \in [m_{\mathrm{analysis}}]}$ for each prompt $q \in \tilde{\mathcal{Q}}$. Using these candidates, we construct confidence intervals \\ $[\mathrm{LCB}^V_{q,\mathbf{R}_q}(i),\mathrm{UCB}^V_{q,\mathbf{R}_q}(i)]$  for the adjacent increments of the best-of-$N$ curve,
\[
\Delta_i V_{q,\mathbf{R}_q}
:= V_{q,\mathbf{R}_q}(N_i)-V_{q,\mathbf{R}_q}(N_{i-1}),
\qquad i=1,\ldots,K.
\]
We also construct confidence intervals $[\mathrm{LCB}^\beta_{q,\mathbf{R}_q}(u),\mathrm{UCB}^\beta_{q,\mathbf{R}_q}(u)]$ for the \tailmetric{}s $\beta_{q,\mathbf{R}_q}(u)$ at $u\in\mathcal U_{\mathrm{analysis}}$. We construct each family of intervals to achieve approximately simultaneous $95\%$ coverage across all selected prompts and all corresponding grid points. We estimate standard errors using a paired bootstrap over candidates within each prompt and apply a Bonferroni correction separately across each family of intervals. We defer the details of the confidence interval constructions to \Cref{app:confidence-intervals}.

We use these confidence intervals to compute lower bounds on our quantities of interest.
We say that we \textit{resolve} $j$ turning points (resp. sign changes) on an instance $(q, \mathbf{R}_q)$ if the confidence intervals establish a lower bound of $j$ on  $T_0(V_{q,\mathbf R_q})$ (resp.\ $S(\beta_{q,\mathbf R_q})$).
We use this to obtain a lower bound
$\underline n_{\mathrm{turn}}(j, \mathbf{R}, \mathcal{Q}, \mathcal{N})$
on $n_{\mathrm{turn}}(j, \mathbf{R}, \mathcal{Q})$, and we also obtain lower bounds
$\underline n_{\mathrm{sign}}(j, \mathbf{R}, \mathcal{Q}, \mathcal{U}_{\text{analysis}})$
on $n_{\mathrm{sign}}(j, \mathbf{R}, \mathcal{Q})$,
and $\underline \delta_{q}(j, \mathbf{R}_q, \mathcal{N})$ on $\delta_q(j, \mathbf{R}_q)$.\footnote{We also derive an upper bound $\bar\delta_q(j,\mathbf{R}_q,\mathcal{N})$ on the significance level of the $j$ turning points of the best-of-$N$ curve restricted to $\mathcal{N}$.}
We defer the details to \Cref{app:confidence-bounds}.

For visualization, we also construct simultaneous $95\%$ confidence bands for $ V_{q,\mathbf{R}_q}(N)$ itself using bootstrap standard errors at each budget (\Cref{app:confidence-intervals}). Estimating increments directly typically yields tighter bounds on reward changes by accounting for the dependence between estimates at different budgets.

\paragraph{Searching over reward function pairs.}
We generalize our method to search over a set of candidate reward function pairs $\mathcal R_q$ for each prompt $q\in\mathcal Q$. We screen and analyze combinations $(q,\mathbf R_q)$ of a prompt and a reward function pair, and we count a prompt once if at least one of its reward function pairs yields the pattern of interest.
During screening, we first maximize each screening statistic separately over eligible reward function pairs for each prompt, and then rank prompts according to the resulting values.
Furthermore, in the settings where we run these experiments, each proxy reward is an ensemble of two constituent proxy rewards. To investigate whether ensembling can introduce turning points, we restrict the best-of-$N$ screening step to reward function pairs for which selecting by each constituent proxy alone yields a nondecreasing empirical best-of-$N$ curve on $\mathcal N$.
See \Cref{app:reward-pairs} for details.

\subsubsection{Datasets and rewards}
\label{sec:datasets-rewards}
Across both datasets, we use $m_{\mathrm{screen}}=1{,}024$ candidates per prompt for screening and $m_{\mathrm{analysis}}=4{,}096$ fresh candidates per selected prompt for analysis.
For screening, we set $n_{\mathrm{keep}}=\lceil 0.05|\mathcal Q|\rceil$, corresponding to the top $5\%$ of prompts under each ranking.
We evaluate the best-of-$N$ curve on the budget grid $\mathcal N=\{1,2,4,\ldots,256\}$.
For each phase $s \in \{\mathrm{screen},\mathrm{analysis}\}$,
we use the quantile grid $
\mathcal U_s =
\{1-2^{-\ell/4}:
\ell\in\mathbb Z_{\geq 0},\;
m_s 2^{-\ell/4}\geq 32\}
$.
Starting with the full distribution, this grid halves the tail mass every four steps while retaining at least 32 candidates' worth of tail mass at each threshold.

\paragraph{AlpacaFarm.}
We let $\mathcal{Q}$ be the set of $1{,}000$ prompts from the AlpacaFarm validation split \citep{dubois2023alpacafarm}, and we sample candidates $X$ generated by a Pythia-1.4B model fine-tuned on AlpacaFarm \citep{coste2024reward}. We take the true reward to be given by the AlpacaRM model \citep{dubois2023alpacafarm}.
We consider three judges: Haiku~5.5 \citep{anthropic2026haiku}, GPT-6 Luna \citep{openai2026luna}, and TypeSafe Jev~1.13 \citep{almeida2026jev}.
In one setting, we fix $R_q^{\text{proxy}}=R^J$ across all prompts for each judge $J$ separately. In another, we let the proxy reward be an ensemble of two judges $R_q^{\text{proxy}} = 0.5 R^{J_1} + 0.5 R^{J_2}$, and we let $\mathcal{R}_q$ consist of the three configurations. See \Cref{app:reward-evaluation} for details.

\paragraph{WritingBench.}
We let $\mathcal{Q}$ be the set of 555 English prompts on WritingBench \citep{wu2025writingbench}, and we sample candidates $X$ from Gemma 4 26B-A4B-IT. WritingBench provides five prompt-specific evaluation criteria, each with its own scoring rubric.
We use the same LLM judge $J$ to evaluate all five criteria, letting $R_q^{J, i}$ denote judge $J$'s evaluation of criterion $i$.
To capture \emph{misweighting} \citep{pan2022effects}, we let $\mathcal R_q$ consist of the 20 reward function pairs
$\mathbf R_q =
(0.9 R_q^{J,i_1} + 0.1 R_q^{J,i_2},\;
 0.1 R_q^{J,i_1} + 0.9 R_q^{J,i_2})$
where $(i_1,i_2)$ ranges over ordered pairs of distinct criteria.
We run this experiment separately for judges $J$ given by Haiku~5.5 and GPT-6 Luna.
See \Cref{app:reward-evaluation} for details.

\begin{figure*}[t]
    \centering
    \includegraphics[width=\textwidth]{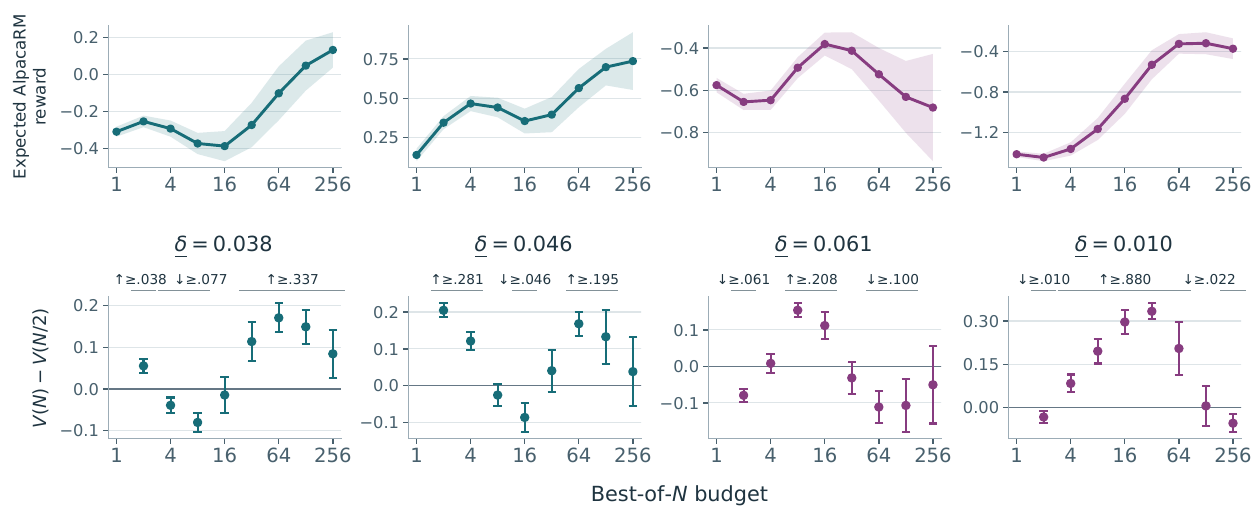}\par
\caption{
Best-of-$N$ curves with two resolved turning points on AlpacaFarm under Jev~1.13. Each column corresponds to one prompt. The top row shows expected AlpacaRM reward and the bottom row its change from $N/2$ to $N$. The two left columns exhibit rise--fall--rise patterns and the two right columns fall--rise--fall patterns. For each prompt, $\underline{\delta}$ lower bounds the significance level of both turning points.
See \Cref{fig:app-alpaca-turning-points-1,fig:app-alpaca-turning-points-2} in \Cref{app:multiple-turning-points} for the analogous analysis of all AlpacaFarm instances with two resolved turning points under a single proxy, \Cref{fig:app-alpaca-ensemble-turning-points} for AlpacaFarm with an ensembled judge, and
\Cref{fig:app-wb-turning-points-1,fig:app-wb-turning-points-2,fig:app-wb-turning-points-3} for WritingBench.
}
    \label{fig:alpaca-two-turning-points}
\end{figure*}

\subsection{Results}

\begin{figure*}[t]
    \captionsetup[subfigure]{position=top,skip=3pt}
    \begin{subfigure}{\textwidth}
        \centering
        \caption{Single judge}
        \label{fig:r2-single-judge}
        \includegraphics[width=\linewidth]{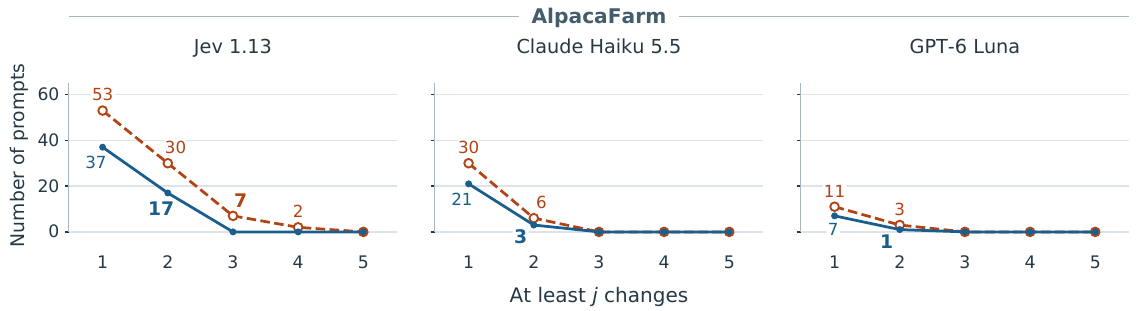}
    \end{subfigure}\par
    \medskip
    \begin{subfigure}{\textwidth}
        \centering
        \caption{Ensemble}
        \label{fig:r2-ensemble}
        \includegraphics[width=\linewidth]{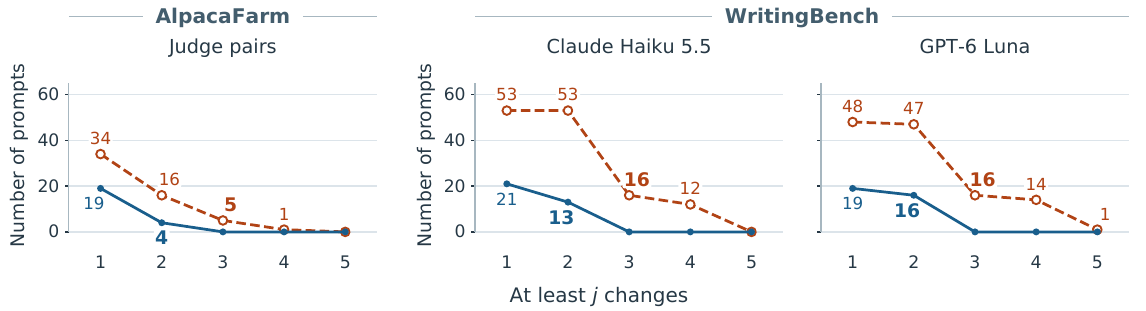}
    \end{subfigure}\par
    \smallskip
    \includegraphics[width=0.50\textwidth]{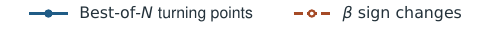}\par
    \caption{Empirical analysis of resolved turning points in the best-of-$N$ curve and resolved sign changes in the \tailmetric, on AlpacaFarm and WritingBench with LLM judges (\Cref{sec:experiments}). The plots show lower bounds on the number of prompts with at least $j$ best-of-$N$ turning points, and with at least $j$ sign changes in the \tailmetric{} $\beta$. We resolve two turning points in the best-of-$N$ curve for multiple prompts and as many as five sign changes in the \tailmetric{}.}
    \label{fig:bon-beta-counts}
\end{figure*}

\paragraph{Instances with two turning points.}
\Cref{fig:alpaca-two-turning-points} shows the best-of-$N$ curve in example instances that resolve two turning points on AlpacaFarm with the proxy judge $J$ taken to be Jev 1.13. We find instances where the true reward first increases, and then decreases, and then increases again, following the pattern of \Cref{fig:intro-example-reward}.
When the curve subsequently surpasses its first peak, early stopping \citep{khalaf2025inference} can yield a suboptimal true reward, following the intuition of \Cref{prop:budget-truncation-recovery}.
We also find instances where expected true reward falls,
rises, and falls again (right two columns of
\Cref{fig:alpaca-two-turning-points}). In both examples,
we establish that $V(2)<V(1)<V(16)$.
Consequently, no budget truncation strategy can simultaneously achieve monotonicity and make nontrivial use of the proxy reward, as in \Cref{prop:early-stopping}.
We depict all of the instances where we resolve two turning points for AlpacaFarm and WritingBench in \Cref{app:multiple-turning-points}.
Interestingly, the fall-rise-fall pattern appears only for AlpacaFarm with Jev 1.13; in all other setups, all instances with two turning points exhibit a rise-fall-rise pattern.

\Cref{fig:bon-beta-counts} shows lower bounds on the number of prompts exhibiting at least two turning points in the best-of-$N$ curve.
On AlpacaFarm where the proxy reward is a single judge, we obtain a lower bound of 17 prompts under Jev~1.13, three under Haiku~5.5, and one under GPT-6 Luna.
On AlpacaFarm with an ensemble of two judges, we obtain a lower bound of four prompts.
On WritingBench, we obtain a lower bound of 13 prompts for Haiku 5.5 and 16 under GPT-6 Luna.\footnote{Across instances with two resolved turning points, our lower bounds on the significance level $\delta$ range from approximately $0.00011$ to $0.06136$ on AlpacaFarm and from $0.00247$ to $0.10394$ on WritingBench, in their respective true reward units.}
Altogether these results illustrate that reward misalignment can lead to even more complex nonmonotonicities than \rewardphenomenon{}.

\paragraph{Implications for ensembling.}
Recall that the proxy reward function in the WritingBench experiments is an ensemble of multiple criteria, and that the proxy reward function in one set of our AlpacaFarm experiments is an ensemble of multiple judges.
Our results thus reveal that two turning points can persist under reward ensembling.\footnote{Prior work \citep{eisenstein2023helping} shows that \rewardphenomenon{} can persist under reward ensembles. Our results show that even a more complex nonmonotonicity (i.e. two turning points) can also persist.}
Furthermore, we observe a stronger failure mode on WritingBench in which ensembling itself \textit{introduces} turning points. Specifically, we identify nine instances (four under Haiku and five under Luna) for which there exists a significance level $\delta>0$ at which the ensemble exhibits at least two $\delta$-significant turning points, while each constituent proxy exhibits at most one on $\mathcal{N}$.\footnote{These comparisons have an asymptotic confidence level of at least $90\%$ per judge, since we combine two families of $95\%$ simultaneous confidence intervals (one for the ensemble and one jointly for both constituent proxies).}
In three of these instances (one under Haiku and two under Luna), neither constituent proxy exhibits any $\delta$-significant turning points on $\mathcal{N}$.\footnote{On AlpacaFarm, although we resolve two turning points under ensembling on four prompts, we cannot establish that ensembling introduces additional turning points in any of these instances (\Cref{fig:app-alpaca-ensemble-turning-points} in \Cref{app:multiple-turning-points}).}
This finding mirrors our theoretical result in \Cref{prop:ensemble-turn}.

\begin{figure*}[t]
    \centering
    \includegraphics[width=\textwidth]{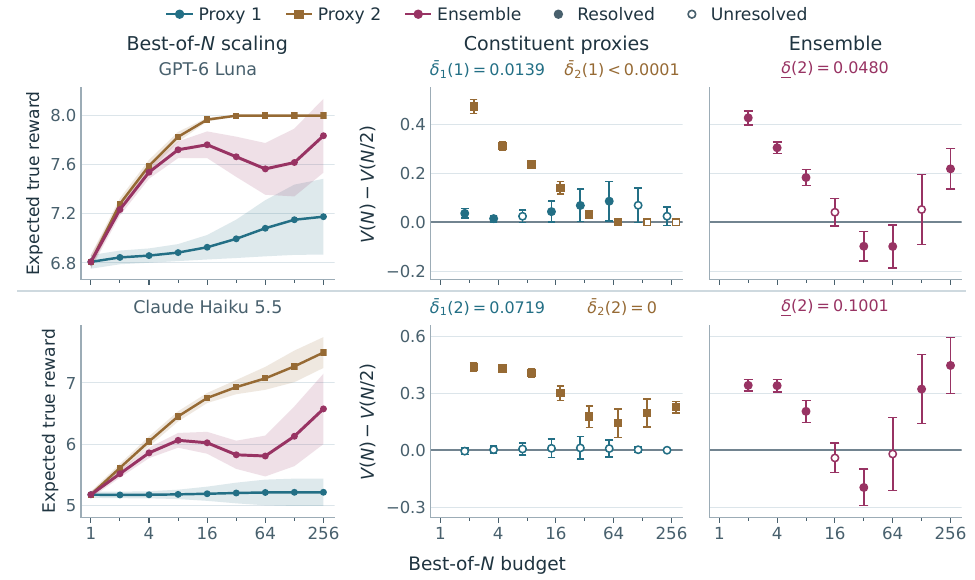}
    \caption{Empirical analysis of best-of-$N$ under ensembling (WritingBench). The plots show the best-of-$N$ curve for each of the two constituent proxy rewards and for the ensembled proxy reward (left), as well as the change in rewards from $N/2$ to $N$ in both cases (middle and right).
    For $\delta \in (\max(\bar{\delta}_1,\bar{\delta}_2), \underline{\delta})$ in each instance, ensembling introduces \textit{at least two} turning points (top) and \textit{at least one} turning point (bottom) on $\mathcal N$.
    See \Cref{app:multiple-turning-points} for the analogous analysis of all WritingBench instances with two resolved turning points.
    }
    \label{fig:writingbench-ensemble-turning-points}
\end{figure*}

\Cref{fig:writingbench-ensemble-turning-points} illustrates this stronger failure mode on two WritingBench instances, comparing the best-of-$N$ curves under the ensemble and each constituent proxy reward.
While the best-of-$N$ curves for the constituent proxy rewards appear approximately nondecreasing, some confidence intervals for adjacent increments contain zero, so we cannot conclusively rule out turning points.
Nonetheless, we can bound the number of $\delta$-significant turning points on $\mathcal N$ for a given significance level $\delta$.
With GPT-6 Luna (top), for every $\delta \in (0.0139, 0.0480)$, the ensemble exhibits at least two $\delta$-significant turning points on $\mathcal N$,
while neither constituent proxy exhibits any.\footnote{We use the lower bound $\underline{\delta}_q$ for the ensemble and the upper bound $\bar{\delta}_q$ for each constituent proxy (\Cref{app:confidence-bounds}).}
With Haiku 5.5 (bottom), for every $\delta \in (0.0719, 0.1001)$, the ensemble exhibits at least two $\delta$-significant turning points on $\mathcal N$, while each constituent proxy exhibits at most one.
See \Cref{fig:app-wb-turning-points-1,fig:app-wb-turning-points-2,fig:app-wb-turning-points-3} in \Cref{app:multiple-turning-points} for the analogous analysis of all ensemble instances on WritingBench with two resolved turning points.

\paragraph{Sign changes.}
Turning to sign changes of the \tailmetric, \Cref{fig:bon-beta-counts} also shows lower bounds on the number of prompts exhibiting at least $j=1\ldots5$ sign changes.
On AlpacaFarm, we resolve four sign changes in $\beta$ on two prompts under Jev and on one prompt under judge pairs.
On WritingBench, we resolve at least four on 12 prompts under Haiku and 14 under Luna (\Cref{fig:bon-beta-counts}). On one Luna prompt, we resolve five sign changes in $\beta$.
Across both datasets, nearly every selected instance (53 of 54) with two resolved best-of-$N$ turning points also has at least two resolved sign changes in the corresponding \tailmetric{} $\beta$, which aligns with our upper bound (\Cref{thm:upper}).\footnote{The remaining instance does not violate our theory; note that we are comparing lower bounds on sign changes of the \tailmetric{} with lower bounds on turning points of the best-of-$N$ curve.}

However, the converse does not hold in general: for example, under Jev on AlpacaFarm, 30 prompts exhibit at least two resolved sign changes in $\beta$, while only 17 exhibit two resolved best-of-$N$ turning points.
This discrepancy is consistent with best-of-$N$ averaging away shallower sign changes (\Cref{ex:smoothed}), although differences in statistical power and grid resolution may also contribute. This motivates investigating whether the number of \emph{sustained} sign changes (\Cref{thm:lower}) more closely tracks the number of turning points in practice.

\section{Conclusion and Discussion}
In this work, we showed both theoretically and empirically that reward misalignment can produce richer nonmonotonicities than the familiar rise and fall associated with \rewardphenomenon{}. In particular, the best-of-$N$ curve can change direction multiple times as $N$ increases, alternating between regimes in which further optimization helps and hurts.
We introduced \emph{\tailmetric{}} to measure alignment in progressively narrower upper tails of the proxy reward distribution. Its sign changes bound the number of turning points from above, while its \emph{sustained} sign changes bound the number of significant turning points from below. These bounds match when every sign change is sustained.

We also asked whether these nonmonotonicities can be eliminated without sacrificing the benefits of best-of-$N$. Standard interventions face limitations in this regard. Ensembling can itself introduce turning points, while achieving monotonicity with soft best-of-$N$ or budget truncation can require sacrificing all gains over uniform selection. We showed that \emph{pooling} can achieve both goals simultaneously, and that in fact a single choice of pooling intervals maximizes expected true reward at every budget among all score-monotone selection rules.

\paragraph{Limitations and future work.}
First, while applying a fixed pooling rule requires only proxy rewards, constructing the optimal pooling rule requires knowledge of the relationship between proxy and true rewards, which is generally unavailable in practice. This could
potentially be learned from a sample of true reward labels and query access to the proxy reward function. An interesting direction for future work is to understand how many such labels are needed to approximately recover our guarantees and to evaluate how well learned pooling rules perform empirically.

Second, our empirical analysis resolves multiple turning points
relatively infrequently, and our lower bounds on their significance levels are often small. These findings may in part reflect limitations of our empirical methodology, such as our screening procedure and the choice of evaluation grids. To better understand how prevalent and pronounced multiple turning points are in practice, it would be interesting to develop more sensitive methods for detecting turning points and to use sharper bounds on their prevalence and significance levels. Motivated by our theoretical results, a promising direction is to investigate whether \emph{sustained} sign changes in the \tailmetric{} are more likely to translate into turning points in the best-of-$N$ curve.

Third, our theoretical analysis focuses on the \textit{number} of significant turning points. Other properties of the best-of-$N$ curve are also relevant for deciding how much inference-time compute to allocate, including the budgets at which the turning points occur, how far apart they are, and how much the true reward rises or falls between consecutive turning points.
Our lower bound partially addresses these questions by identifying a range of budgets for each turning point it guarantees, but it would be interesting to more sharply characterize these quantities.

Finally, best-of-$N$ provides a controlled setting for studying the effects of increasing optimization pressure on a proxy reward while holding the candidate distribution fixed. A natural direction for future work is to investigate how our insights extend to other ways of scaling optimization, such as increasing the number of rounds of interaction at inference time or the number of training steps in RL fine-tuning.

\section{Acknowledgments}
We would like to thank Surbhi Goel, Sanmi Koyejo, and Aaron Roth for useful discussions and feedback on the paper. This work was supported in part by a gift from Coefficient Giving.

\bibliographystyle{plainnat}
\bibliography{reference}

@book{karlin1968total,
  author    = {Karlin, Samuel},
  title     = {Total Positivity, Volume {I}},
  publisher = {Stanford University Press},
  address   = {Stanford, CA},
  year      = {1968}
}

@article{nakano2021webgpt,
  title={Webgpt: Browser-assisted question-answering with human feedback},
  author={Nakano, Reiichiro and Hilton, Jacob and Balaji, Suchir and Wu, Jeff and Ouyang, Long and Kim, Christina and Hesse, Christopher and Jain, Shantanu and Kosaraju, Vineet and Saunders, William and others},
  journal={arXiv preprint arXiv:2112.09332},
  year={2021}
}

@article{stiennon2020learning,
  title={Learning to summarize with human feedback},
  author={Stiennon, Nisan and Ouyang, Long and Wu, Jeffrey and Ziegler, Daniel and Lowe, Ryan and Voss, Chelsea and Radford, Alec and Amodei, Dario and Christiano, Paul F},
  journal={Advances in neural information processing systems},
  volume={33},
  pages={3008--3021},
  year={2020}
}

@inproceedings{verdun2025soft,
  author    = {Verdun, Claudio Mayrink and Oesterling, Alex and Lakkaraju, Himabindu and Calmon, Flavio P.},
  title     = {Soft Best-of-n Sampling for Model Alignment},
  booktitle = {IEEE International Symposium on Information Theory (ISIT)},
  year      = {2025},
  note      = {arXiv:2505.03156}
}

@inproceedings{khalaf2025inference,
  author    = {Khalaf, Hadi and Verdun, Claudio Mayrink and Oesterling, Alex and Lakkaraju, Himabindu and Calmon, Flavio du Pin},
  title     = {Inference-Time Reward Hacking in Large Language Models},
  booktitle = {Advances in Neural Information Processing Systems (NeurIPS)},
  year      = {2025},
  note      = {arXiv:2506.19248}
}

@inproceedings{taylor2016quantilizers,
  author    = {Taylor, Jessica},
  title     = {Quantilizers: A Safer Alternative to Maximizers for Limited Optimization},
  booktitle = {AAAI Workshop on AI, Ethics, and Society},
  year      = {2016}
}

@article{myerson1981optimal,
  author  = {Myerson, Roger B.},
  title   = {Optimal Auction Design},
  journal = {Mathematics of Operations Research},
  volume  = {6},
  number  = {1},
  pages   = {58--73},
  year    = {1981}
}

@inproceedings{moskovitz2024confronting,
  author    = {Moskovitz, Ted and Singh, Aaditya K. and Strouse, DJ and Sandholm, Tuomas and Salakhutdinov, Ruslan and Dragan, Anca D. and McAleer, Stephen},
  title     = {Confronting Reward Model Overoptimization with Constrained {RLHF}},
  booktitle = {International Conference on Learning Representations (ICLR)},
  year      = {2024},
  note      = {arXiv:2310.04373}
}

@inproceedings{coste2024reward,
  author    = {Coste, Thomas and Anwar, Usman and Kirk, Robert and Krueger, David},
  title     = {Reward Model Ensembles Help Mitigate Overoptimization},
  booktitle = {International Conference on Learning Representations (ICLR)},
  year      = {2024},
  note      = {arXiv:2310.02743}
}

@article{eisenstein2023helping,
  author  = {Eisenstein, Jacob and Nagpal, Chirag and Agarwal, Alekh and Beirami, Ahmad and D'Amour, Alex and Dvijotham, DJ and Fisch, Adam and Heller, Katherine and Pfohl, Stephen and Ramachandran, Deepak and Shaw, Peter and Berant, Jonathan},
  title   = {Helping or Herding? Reward Model Ensembles Mitigate but do not Eliminate Reward Hacking},
  journal = {arXiv preprint arXiv:2312.09244},
  year    = {2023}
}

@article{snell2024scaling,
  author  = {Snell, Charlie and Lee, Jaehoon and Xu, Kelvin and Kumar, Aviral},
  title   = {Scaling {LLM} Test-Time Compute Optimally can be More Effective than Scaling Model Parameters},
  journal = {arXiv preprint arXiv:2408.03314},
  year    = {2024}
}

@article{brown2024large,
  author  = {Brown, Bradley and Juravsky, Jordan and Ehrlich, Ryan and Clark, Ronald and Le, Quoc V. and R{\'e}, Christopher and Mirhoseini, Azalia},
  title   = {Large Language Monkeys: Scaling Inference Compute with Repeated Sampling},
  journal = {arXiv preprint arXiv:2407.21787},
  year    = {2024}
}

@inproceedings{gao2023scaling,
  author    = {Gao, Leo and Schulman, John and Hilton, Jacob},
  title     = {Scaling Laws for Reward Model Overoptimization},
  booktitle = {International Conference on Machine Learning (ICML)},
  year      = {2023}
}

@inproceedings{huang2025best,
  author    = {Huang, Audrey and Block, Adam and Liu, Qinghua and Jiang, Nan and Krishnamurthy, Akshay and Foster, Dylan J.},
  title     = {Is Best-of-{N} the Best of Them? Coverage, Scaling, and Optimality in Inference-Time Alignment},
  booktitle = {International Conference on Machine Learning (ICML)},
  year      = {2025}
}

@article{stroebl2024inference,
  author  = {Stroebl, Benedikt and Kapoor, Sayash and Narayanan, Arvind},
  title   = {Inference Scaling f{L}aws: The Limits of {LLM} Resampling with Imperfect Verifiers},
  journal = {arXiv preprint arXiv:2411.17501},
  year    = {2024}
}

@inproceedings{pan2022effects,
  author    = {Pan, Alexander and Bhatia, Kush and Steinhardt, Jacob},
  title     = {The Effects of Reward Misspecification: Mapping and Mitigating Misaligned Models},
  booktitle = {International Conference on Learning Representations (ICLR)},
  year      = {2022}
}

@inproceedings{skalse2022defining,
  author    = {Skalse, Joar and Howe, Nikolaus H. R. and Krasheninnikov, Dmitrii and Krueger, David},
  title     = {Defining and Characterizing Reward Hacking},
  booktitle = {Advances in Neural Information Processing Systems (NeurIPS)},
  year      = {2022}
}

@inproceedings{pan2024feedback,
  author    = {Pan, Alexander and Jones, Erik and Jagadeesan, Meena and Steinhardt, Jacob},
  title     = {Feedback Loops With Language Models Drive In-Context Reward Hacking},
  booktitle = {International Conference on Machine Learning (ICML)},
  year      = {2024}
}

@inproceedings{laidlaw2025correlated,
  author    = {Laidlaw, Cassidy and Singhal, Shivam and Dragan, Anca},
  title     = {Correlated Proxies: A New Definition and Improved Mitigation for Reward Hacking},
  booktitle = {International Conference on Learning Representations (ICLR)},
  year      = {2025},
  note      = {arXiv:2403.03185}
}

@inproceedings{zhuang2020consequences,
  author    = {Zhuang, Simon and Hadfield-Menell, Dylan},
  title     = {Consequences of Misaligned {AI}},
  booktitle = {Advances in Neural Information Processing Systems (NeurIPS)},
  year      = {2020}
}

@article{gui2026whether,
  author  = {Gui, Cheng and Shao, Yihua and Li, Lei and Guo, Jingcai and Wang, Maolin},
  title   = {Whether or Where? Tail Calibration Signals Finite-Budget Reward Hacking in Best-of-{N} Selection},
  journal = {arXiv preprint arXiv:2610.34375},
  year    = {2026}
}

@article{hsu2026best,
  author  = {Hsu, Hsiang and Lei, Eric and Chen, Chun-Fu},
  title   = {Best-of-Tails: Bridging Optimism and Pessimism in Inference-Time Alignment},
  journal = {arXiv preprint arXiv:2603.06797},
  year    = {2026}
}

@inproceedings{schaeffer2025monkeys,
  author    = {Schaeffer, Rylan and Kazdan, Joshua and Hughes, John and Juravsky, Jordan and Price, Sara and Lynch, Aengus and Jones, Erik and Kirk, Robert and Mirhoseini, Azalia and Koyejo, Sanmi},
  title     = {How Do Large Language Monkeys Get Their Power (Laws)?},
  booktitle = {International Conference on Machine Learning (ICML)},
  year      = {2025},
  note      = {arXiv:2502.17578}
}

@article{wu2024inference,
  author  = {Wu, Yangzhen and Sun, Zhiqing and Li, Shanda and Welleck, Sean and Yang, Yiming},
  title   = {Inference Scaling Laws: An Empirical Analysis of Compute-Optimal Inference for Problem-Solving with Language Models},
  journal = {arXiv preprint arXiv:2408.00724},
  year    = {2024}
}

@inproceedings{levi2025simple,
  author    = {Levi, Noam},
  title     = {A Simple Model of Inference Scaling Laws},
  booktitle = {International Conference on Machine Learning (ICML)},
  year      = {2025},
  note      = {arXiv:2410.16377}
}

@inproceedings{beirami2025theoretical,
  author    = {Beirami, Ahmad and Agarwal, Alekh and Berant, Jonathan and D'Amour, Alexander and Eisenstein, Jacob and Nagpal, Chirag and Suresh, Ananda Theertha},
  title     = {Theoretical Guarantees on the Best-of-n Alignment Policy},
  booktitle = {International Conference on Machine Learning (ICML)},
  year      = {2025},
  note      = {arXiv:2401.01879}
}

@inproceedings{huang2025self,
  author    = {Huang, Audrey and Block, Adam and Foster, Dylan J. and Rohatgi, Dhruv and Zhang, Cyril and Simchowitz, Max and Ash, Jordan T. and Krishnamurthy, Akshay},
  title     = {Self-Improvement in Language Models: The Sharpening Mechanism},
  booktitle = {International Conference on Learning Representations (ICLR)},
  year      = {2025},
  note      = {arXiv:2412.01951}
}

@inproceedings{rafailov2024scaling,
  author    = {Rafailov, Rafael and Chittepu, Yaswanth and Park, Ryan and Sikchi, Harshit and Hejna, Joey and Knox, W. Bradley and Finn, Chelsea and Niekum, Scott},
  title     = {Scaling Laws for Reward Model Overoptimization in Direct Alignment Algorithms},
  booktitle = {Advances in Neural Information Processing Systems (NeurIPS)},
  year      = {2024},
  note      = {arXiv:2406.02900}
}

@inproceedings{karwowski2024goodhart,
  author    = {Karwowski, Jacek and Hayman, Oliver and Bai, Xingjian and Kiendlhofer, Klaus and Griffin, Charlie and Skalse, Joar},
  title     = {Goodhart's Law in Reinforcement Learning},
  booktitle = {International Conference on Learning Representations (ICLR)},
  year      = {2024},
  note      = {arXiv:2310.09144}
}

@inproceedings{kwa2024catastrophic,
  author    = {Kwa, Thomas and Thomas, Drake and Garriga-Alonso, Adri{\`a}},
  title     = {Catastrophic {G}oodhart: Regularizing {RLHF} with {KL} Divergence Does Not Mitigate Heavy-Tailed Reward Misspecification},
  booktitle = {Advances in Neural Information Processing Systems (NeurIPS)},
  year      = {2024},
  note      = {arXiv:2407.14503}
}

@inproceedings{yano2026tail,
  author    = {Yano, Taro and Ishibashi, Yoichi and Oyamada, Masafumi},
  title     = {Tail Competition Explains Scaling in Best-of-{N} Sampling for Verifiable Problems},
  booktitle = {Advances in Neural Information Processing Systems (NeurIPS)},
  year      = {2026},
  note      = {arXiv:2610.19362}
}

@article{afrin2026evaluator,
  author  = {Afrin, Fariya and Shihab, Ibne Farabi},
  title   = {Evaluator Ensembles Under Reward Hacking: Covariance Geometry and Finite-Search Guarantees},
  journal = {arXiv preprint arXiv:2608.08002},
  year    = {2026}
}

@inproceedings{jinnai2024regularized,
  author    = {Jinnai, Yuu and Morimura, Tetsuro and Ariu, Kaito and Abe, Kenshi},
  title     = {Regularized Best-of-{N} Sampling with Minimum {B}ayes Risk Objective for Language Model Alignment},
  booktitle = {Conference of the North American Chapter of the Association for Computational Linguistics (NAACL)},
  year      = {2025}
}

@article{ichihara2025evaluation,
  author  = {Ichihara, Yuki and Jinnai, Yuu and Morimura, Tetsuro and Ariu, Kaito and Abe, Kenshi and Sakamoto, Mitsuki and Uchibe, Eiji},
  title   = {Evaluation of Best-of-{N} Sampling Strategies for Language Model Alignment},
  journal = {Transactions on Machine Learning Research (TMLR)},
  year    = {2025}
}

@article{aminian2025smoothing,
  author  = {Aminian, Gholamali and Shenfeld, Idan and Asadi, Amir R. and Beirami, Ahmad and Mroueh, Youssef},
  title   = {Best-of-{N} through the Smoothing Lens: {KL} Divergence and Regret Analysis},
  journal = {arXiv preprint arXiv:2507.05913},
  year    = {2025}
}

@article{yu2026curiosity,
  author  = {Yu, Zhuohao and Wu, Zhiwei Steven and Block, Adam},
  title   = {From Curiosity to Caution: Mitigating Reward Hacking for Best-of-{N} with Pessimism},
  journal = {arXiv preprint arXiv:2604.04648},
  year    = {2026}
}

@article{sriraman2026revisiting,
  author  = {Sriraman, Ved and Block, Adam},
  title   = {Revisiting the (Sub)Optimality of Best-of-{N} for Inference-Time Alignment},
  journal = {arXiv preprint arXiv:2603.05739},
  year    = {2026}
}

@article{khattar2026best,
  author  = {Khattar, Vanshaj and Liu, Jing and Koike-Akino, Toshiaki and Jin, Ming and Wang, Ye},
  title   = {Best-of-{$N$} Test-Time Steering Can Lead to Reward Hacking in Vision-Language-Action Models},
  journal = {arXiv preprint arXiv:2611.33398},
  year    = {2026}
}

@inproceedings{dubois2023alpacafarm,
  author    = {Dubois, Yann and Li, Xuechen and Taori, Rohan and Zhang, Tianyi and Gulrajani, Ishaan and Ba, Jimmy and Guestrin, Carlos and Liang, Percy and Hashimoto, Tatsunori B.},
  title     = {{AlpacaFarm}: A Simulation Framework for Methods that Learn from Human Feedback},
  booktitle = {Advances in Neural Information Processing Systems (NeurIPS)},
  year      = {2023},
  note      = {arXiv:2305.14387}
}

@article{wu2025writingbench,
  author  = {Wu, Yuning and Mei, Jiahao and Yan, Ming and Li, Chenliang and Lai, Shaopeng and Ren, Yuran and Wang, Zijia and Zhang, Ji and Wu, Mengyue and Jin, Qin and Huang, Fei},
  title   = {{WritingBench}: A Comprehensive Benchmark for Generative Writing},
  journal = {arXiv preprint arXiv:2503.05244},
  year    = {2025}
}

@article{wen2024language,
  author  = {Wen, Jiaxin and Zhong, Ruiqi and Khan, Akbir and Perez, Ethan and Steinhardt, Jacob and Huang, Minlie and Bowman, Samuel R. and He, He and Feng, Shi},
  title   = {Language Models Learn to Mislead Humans via {RLHF}},
  journal = {arXiv preprint arXiv:2409.12822},
  year    = {2024}
}

@book{mitzenmacher2005probability,
  author    = {Mitzenmacher, Michael and Upfal, Eli},
  title     = {Probability and Computing: Randomized Algorithms and Probabilistic Analysis},
  publisher = {Cambridge University Press},
  year      = {2005}
}

@book{barlow1972statistical,
  author    = {Barlow, Richard E. and Bartholomew, David J. and Bremner, J. M. and Brunk, H. D.},
  title     = {Statistical Inference under Order Restrictions: The Theory and Application of Isotonic Regression},
  publisher = {John Wiley \& Sons},
  address   = {New York},
  year      = {1972}
}

@misc{anthropic2026haiku,
  author = {{Anthropic}},
  title = {Introducing {Claude Haiku 5.5}},
  year = {2026},
  url = {https://www.anthropic.com/claude-haiku-5-5}
}

@misc{openai2026luna,
  author = {{OpenAI}},
  title = {Introducing {GPT-6 Sol} and {Luna}},
  year = {2026},
  url = {https://openai.com/index/introducing-gpt-6-sol-and-luna/}
}

@misc{almeida2026jev,
  author = {Almeida, Diogo},
  title = {Introducing {System One Models} \& {Jev}},
  howpublished = {TypeSafe AI Blog},
  year = {2026},
  url = {https://typesafe.ai/blog/introducing-system-one-models-and-jev}
}

\appendix
\crefalias{section}{appendix}
\crefalias{subsection}{subappendix}
\crefalias{subsubsection}{subsubappendix}
\section{AI Usage Statement}

The authors collaborated with frontier models such as Claude Fable 5.2 and GPT 6.1 Astra when deriving the theoretical results,  writing the code for the experiments, and getting feedback on the paper. The authors assume full responsibility for the technical content and exposition.

\newtheorem*{restatedlemmainner}{Lemma~\restatedlemmanumber}
\newenvironment{restatedlemma}[1]{\def\restatedlemmanumber{#1}\begin{restatedlemmainner}}{\end{restatedlemmainner}}

\section{Proofs for \texorpdfstring{\Cref{sec:turn-bounds}}{the turning point bounds}}\label{app:proofs}
This appendix proves the results of \Cref{sec:turn-bounds}. Throughout, we let $g(u)=\E[Y^{\text{true}}\mid U=u]$ denote the mean true reward at proxy quantile $u$.

\subsection{Proofs for \texorpdfstring{\Cref{subsec:upperbound}}{Section \ref{subsec:upperbound}}}

The proof of \Cref{thm:upper} has two ingredients. The increment identity (\Cref{lem:beta}) expresses each rescaled increment $(N+1)(N+2)D_N$ for $N\ge2$ as a weighted average of the \tailmetric{} $\beta$, and \Cref{lem:increment-moments} expresses the increments in terms of power moments. \Cref{lem:moments} shows that averages of this form cannot add sign changes. We first prove \Cref{thm:upper} assuming these lemmas (\Cref{app:upper-proof}), and then state and prove the lemmas (\Cref{app:upper-lemmas}).

\subsubsection{Proof of \texorpdfstring{\Cref{thm:upper}}{Theorem~\ref{thm:upper}}}\label{app:upper-proof}

\begin{proof}[Proof of \Cref{thm:upper}]

We express the number of turning points of the best-of-$N$ curve in terms of the number of sign changes of increments $D_N=V(N+1)-V(N)$ for $N\ge1$ of the best-of-$N$ curve. We then show that the increments are proportional to weighted averages of the \tailmetric. Finally, we show that the particular weighting used for the averaging introduces no new sign changes.

\emph{Step 1: Expressing turning points as sign changes of the increments.}
Let $D_N=V(N+1)-V(N)$ for $N\ge1$ be the increments of the best-of-$N$ curve, and let $S(D_1,D_2,\ldots)$ be the number of sign changes of this sequence. We show that $T_\delta(V)\le T_0(V)\le S(D_1,D_2,\ldots)$. The first inequality holds for every $\delta\ge0$, as noted after \Cref{def:significant-turning-points}. For the second inequality, suppose that there are positive integers $N_0<\cdots<N_{j+1}$ such that the differences $V(N_{i+1})-V(N_i)$ are nonzero and alternate in sign. Each difference is a sum of increments,
\[
 V(N_{i+1})-V(N_i)=\sum_{N=N_i}^{N_{i+1}-1}D_N ,
\]
so there is a budget $N_i\le N'_i<N_{i+1}$ such that $D_{N'_i}$ has the sign of this difference. Then $N'_0<\cdots<N'_j$, and the increments $D_{N'_0},\ldots,D_{N'_j}$ are nonzero and alternate in sign, which gives $S(D_1,D_2,\ldots)\ge j$. Taking the supremum over $j$ proves the claim.

\emph{Step 2: Expressing rescaled increments as weighted averages of the \tailmetric.}
By \Cref{lem:beta}, each rescaled increment $(N+1)(N+2)D_N$ with $N\ge2$ is a weighted average of the \tailmetric{} $\beta$ with weights proportional to $u^{N-2}(1-u)^3$. Up to normalization, the budget $N$ enters these weights only through the power $u^{N-2}$. \Cref{lem:increment-moments} moves the remaining factor of the weight into the rescaled \tailmetric{} $\Phi$, where $\Phi(u)=(1-u)^3\beta(u)/6$ for $0\le u<1$ and $\Phi(1)=0$, and gives
\[
 D_1=\Phi(0),\qquad D_N=N(N-1)\int_0^1u^{N-2}\,\Phi(u)\,du\quad(N\ge2).
\]
Thus, for $N\ge2$, the increments are the power moments of $\Phi$ up to the positive factors $N(N-1)$.

\emph{Step 3: The averaging introduces no new sign changes.}
We show that $S(D_1,D_2,\ldots)\le S(\Phi)=S(\beta)$. Let $b_1=\Phi(0)$ and $b_N=\int_0^1u^{N-2}\,\Phi(u)\,du$ for $N\ge2$. By Step 2, each increment $D_N$ is a positive multiple of $b_N$, so the two sequences have the same signs and $S(D_1,D_2,\ldots)=S(b_1,b_2,\ldots)$. Since $\Phi$ is continuous on $[0,1]$ (\Cref{lem:increment-moments}), the variation-diminishing property of power moments (\Cref{lem:moments}) gives $S(b_1,b_2,\ldots)\le S(\Phi)$. Finally, $S(\Phi)=S(\beta)$ by \Cref{lem:increment-moments}.

Combining the three steps, we obtain that
\begin{equation}\label{eq:upper-chain}
 T_\delta(V)\le T_0(V)\le S(D_1,D_2,\ldots)\le S(\Phi)=S(\beta),
\end{equation}
as desired.
\end{proof}

\subsubsection{Useful lemmas for \texorpdfstring{\Cref{subsec:upperbound}}{Section~\ref{subsec:upperbound}}}\label{app:upper-lemmas}

The first lemma expresses the \tailmetric{} as an integral of $g$. We also use this identity in later appendices.
\begin{lemma}[Integral form of the \tailmetric]
\label{lemma:slope}
The \tailmetric{} satisfies
\[
 \beta(u)=\frac{12}{(1-u)^3}\int_u^1\left(w-\frac{1+u}{2}\right)g(w)\,dw,
 \qquad 0\le u<1.
 \]
\end{lemma}
\begin{proof}
Conditional on $U>u$, the quantile is uniform on $[u,1]$, with mean $(1+u)/2$ and variance $(1-u)^2/12$. Thus
\[
 \Cov(U,Y^{\text{true}}\mid U>u)=\frac1{1-u}\int_u^1\left(w-\frac{1+u}{2}\right)g(w)\,dw.
\]
Dividing by the conditional variance gives the identity.
\end{proof}

The second lemma is the increment identity from \Cref{subsec:upperbound}, which we restate and prove.
\begin{restatedlemma}{\ref{lem:beta}}[Increment identity]
For $N\ge2$, let $Z\sim\operatorname{Beta}(N-1,4)$. Then
\[
 D_N=\frac{\E[\beta(Z)]}{(N+1)(N+2)}.
\]
\end{restatedlemma}
\begin{proof}[Proof of \Cref{lem:beta}]
We first express the increments in terms of $g$. The largest proxy quantile among $N$ candidates has density $Nu^{N-1}$ on $[0,1]$, and $g\in L^1[0,1]$, so $V(N)=N\int_0^1u^{N-1}g(u)\,du$. This means that for every $N\ge1$:
\begin{equation}\label{eq:increment-g}
 D_N=V(N+1)-V(N)=\int_0^1\bigl((N+1)w^N-Nw^{N-1}\bigr)\,g(w)\,dw .
\end{equation}
Now let $N\ge2$. We show that $\E[\beta(Z)]$ is equal to $(N+1)(N+2)$ times the right side of \eqref{eq:increment-g}. The density of $Z$ is $C_Nu^{N-2}(1-u)^3$, where
$C_N=(N+2)!/(6(N-2)!)$. Substituting the expression for $\beta$ in \Cref{lemma:slope} and switching the order of integration, we obtain that:\footnote{Fubini's theorem applies because the double integral is absolutely integrable. Indeed, $|w-(1+u)/2|\le1$ for $0\le u\le w\le1$, so
$\int_0^1|g(w)|\int_0^w u^{N-2}|w-(1+u)/2|\,du\,dw\le\frac{1}{N-1}\int_0^1|g(w)|\,dw<\infty$.}
\begin{align*}
 \E[\beta(Z)]
 &=12C_N\int_0^1g(w)\int_0^w u^{N-2}\left(w-\frac{1+u}{2}\right)\,du\,dw\\
 &=12C_N\int_0^1g(w)\left[\frac{(w-1/2)w^{N-1}}{N-1}-\frac{w^N}{2N}\right]\,dw\\
 &=(N+1)(N+2)\int_0^1\bigl((N+1)w^N-Nw^{N-1}\bigr)g(w)\,dw.
\end{align*}
By \eqref{eq:increment-g}, the last line is $(N+1)(N+2)D_N$, as desired.
\end{proof}

The third lemma separates the part of the weight in \Cref{lem:beta} that depends on the budget $N$ from the part that does not. This expresses the increments, up to positive factors, as power moments of a rescaled \tailmetric.
\begin{lemma}[Increments as power moments]\label{lem:increment-moments}
Let $\Phi:[0,1]\to\mathbb R$ be the \tailmetric{} rescaled by the positive factor $(1-u)^3/6$:
\[
 \Phi(u)=\frac{(1-u)^3\,\beta(u)}6\quad(0\le u<1),\qquad \Phi(1)=0.
\]
Then:
\begin{enumerate}
\item The increments of the best-of-$N$ curve satisfy
\begin{equation}\label{eq:increment-moments}
 D_1=\Phi(0),\qquad D_N=N(N-1)\int_0^1u^{N-2}\,\Phi(u)\,du\quad(N\ge2).
\end{equation}
\item The function $\Phi$ is continuous on $[0,1]$, and $S(\Phi)=S(\beta)$.
\end{enumerate}
\end{lemma}
\begin{proof}
By \Cref{lemma:slope}, we know that for every $0\le u<1$:
\[
 \Phi(u)=2\int_u^1\left(w-\frac{1+u}{2}\right)g(w)\,dw .
\]

\emph{Part 1.} Let $N\ge2$. The density of $Z\sim\operatorname{Beta}(N-1,4)$ is $\frac{(N+2)!}{6\,(N-2)!}\,u^{N-2}(1-u)^3$, so \Cref{lem:beta} gives
\begin{align*}
 D_N=\frac{\E[\beta(Z)]}{(N+1)(N+2)}
 &=\frac{(N+2)!}{6\,(N-2)!\,(N+1)(N+2)}\int_0^1u^{N-2}(1-u)^3\,\beta(u)\,du\\
 &=N(N-1)\int_0^1u^{N-2}\cdot\frac{(1-u)^3\,\beta(u)}6\,du
 =N(N-1)\int_0^1u^{N-2}\,\Phi(u)\,du .
\end{align*}
The first increment has the same form: the expression \eqref{eq:increment-g} gives $D_1=\int_0^1(2w-1)\,g(w)\,dw$, which is equal to $\Phi(0)$ by the integral expression for $\Phi$ above.

\emph{Part 2.} While the \tailmetric{} $\beta(u)$ may be unbounded as $u\to1$, the function $\Phi$ is continuous on $[0,1]$: continuity on $[0,1)$ follows from the integral expression above and the integrability of $g$, and $|\Phi(u)|\le2\int_u^1|g(w)|\,dw\to0$ as $u\to1$. For every $u<1$, the value $\Phi(u)$ has the sign of $\beta(u)$, because the factor $(1-u)^3/6$ is positive, and the value $\Phi(1)=0$ does not contribute to the number of sign changes. This means that $S(\Phi)=S(\beta)$.
\end{proof}

The fourth lemma shows that taking power moments does not increase the number of sign changes.

\begin{lemma}[Variation-diminishing property of power moments]\label{lem:moments}
Let $f:[0,1]\to\mathbb R$ be continuous, and let $b_1=f(0)$ and
$b_N=\int_0^1u^{N-2}f(u)\,du$ for $N\ge2$. Then $S(b_1,b_2,\ldots)\le S(f)$, where $S(b_1,b_2,\ldots)$ is the number of sign changes of the sequence, regarded as a function on the positive integers.
\end{lemma}
\begin{proof}[Proof of \Cref{lem:moments}]
If $S(f)=\infty$, there is nothing to prove, and if $f$ is identically zero, then every $b_N$ is zero. We therefore assume that $S(f)<\infty$ and that $f$ is not identically zero.

The terms $b_2,b_3,\ldots$ are the values at $t=0,1,\ldots$ of the function $t\mapsto\int_0^1u^tf(u)\,du$. We first show that the number of zeros of a function of this form is at most the number of sign changes of the integrand. We then show that a sign change of the sequence requires a zero of this function.

Let $\mathcal H$ be the set of continuous functions $h:(0,1)\to\mathbb R$ for which there are constants $C,r\ge0$ with $|h(u)|\le C\,(1+|\log u|)^r$ for every $u$. For $h\in\mathcal H$, let
\[
 F_h(t)=\int_0^1u^t\,h(u)\,du\qquad(t>-1).
\]
The integral is finite, and $F_h$ is differentiable with $F_h'(t)=\int_0^1u^t\log u\,h(u)\,du$, because the functions $u^t(1+|\log u|)^{r+1}$ are integrable on $(0,1)$ uniformly over $t$ in compact subsets of $(-1,\infty)$. We claim that for every integer $k\ge0$:
\begin{equation}\label{eq:zeros-claim}
 \text{if $h\in\mathcal H$ is not identically zero and $S(h)\le k$, then $F_h$ has at most $k$ distinct zeros.}
\end{equation}
We prove the claim by induction on $k$.

\emph{Base case.} Let $k=0$. Since $S(h)=0$, the function $h$ does not take both positive and negative values. Since $h$ is continuous and not identically zero, the integral $F_h(t)$ is nonzero for every $t$, so $F_h$ has no zeros.

\emph{Inductive step.} Let $k\ge1$, and suppose that the claim holds for $k-1$. Let $h\in\mathcal H$ be not identically zero with $S(h)\le k$. If $S(h)\le k-1$, the claim for $k-1$ applies directly, so we assume that $S(h)=k$. Then there are points $x_0<\cdots<x_k$ at which $h$ is nonzero and alternates in sign. Replacing $h$ by $-h$ if necessary, we assume that $h(x_0)>0$. Let
\[
 a=\inf\{u\in(0,1):h(u)<0\}.
\]
This point has three properties. First, $h\ge0$ on $(0,a)$, by the definition of $a$. Second, there are points arbitrarily close to $a$ on its right at which $h$ is negative, and $h(a)=0$ by continuity. Third, $x_0<a$: no point to the left of $x_0$ has a negative value of $h$, because such a point together with $x_0,\ldots,x_k$ would give $k+1$ sign changes, and $h$ is positive near $x_0$.

Let $\widetilde h(u)=\log(u/a)\,h(u)$. Multiplying by $\log(u/a)$ reverses the sign of $h$ to the left of $a$ and preserves it to the right of $a$, which removes the first sign change of $h$. We show that $S(\widetilde h)\le k-1$. Suppose that $\widetilde h$ is nonzero and alternates in sign at the points $y_0<\cdots<y_m$. Since $\widetilde h\le0$ on $(0,a)$ and $\widetilde h(a)=0$, at most one of these points is less than $a$, and it can only be $y_0$. Let $y_\ell$ be the first of these points that is greater than $a$, so that $\ell\in\{0,1\}$, and $h$ alternates in sign at $y_\ell<\cdots<y_m$. If $h(y_\ell)<0$, then $\ell=0$, and $h$ alternates in sign at $x_0<y_0<\cdots<y_m$. If $h(y_\ell)>0$, then by the second property there is a point $z\in(a,y_\ell)$ with $h(z)<0$, and $h$ alternates in sign at $x_0<z<y_\ell<\cdots<y_m$. In both cases, $h$ has at least $m+1$ sign changes, so $m+1\le k$. This proves that $S(\widetilde h)\le k-1$.

The function $\widetilde h$ is in $\mathcal H$, because $|\log(u/a)|\le|\log u|+|\log a|$, and it is not identically zero, because $\widetilde h(x_0)\ne0$. By the induction hypothesis, $F_{\widetilde h}$ has at most $k-1$ distinct zeros. Differentiating under the integral, we obtain that:
\[
 \frac{d}{dt}\bigl(a^{-t}F_h(t)\bigr)
 =\int_0^1\Bigl(\frac ua\Bigr)^t\log\Bigl(\frac ua\Bigr)h(u)\,du
 =a^{-t}F_{\widetilde h}(t).
\]
This means that the derivative of $a^{-t}F_h(t)$ has at most $k-1$ distinct zeros. Assume for the sake of contradiction that $F_h$ has $k+1$ distinct zeros. Then $a^{-t}F_h(t)$ has $k+1$ distinct zeros, and by Rolle's theorem its derivative has at least $k$ distinct zeros, which is a contradiction. This proves \eqref{eq:zeros-claim}.

Let $k=S(f)$. The restriction of $f$ to $(0,1)$ is bounded, continuous and not identically zero, and it has at most $k$ sign changes. By \eqref{eq:zeros-claim}, the function $F_f$ has at most $k$ distinct zeros.

We now choose points $\tau_1<\tau_2<\cdots$ in $(-1,\infty)$ such that $F_f(\tau_N)$ has the sign of $b_N$ whenever $b_N\ne0$. For $N\ge2$, let $\tau_N=N-2$, so that $F_f(\tau_N)=b_N$. The first term $b_1=f(0)$ is a value of $f$ and not a moment, but it is a limit of normalized moments:
\[
 \lim_{t\downarrow-1}(t+1)\,F_f(t)=f(0).
\]
This holds because $(t+1)u^t$ is a probability density on $[0,1]$ whose mass on $[r,1]$ is $1-r^{t+1}$, which tends to zero as $t\downarrow-1$ for every $r>0$, and because $f$ is bounded and continuous at zero. If $f(0)\ne0$, we can thus choose $\tau_1\in(-1,0)$ such that $F_f(\tau_1)$ has the sign of $f(0)=b_1$. If $f(0)=0$, we choose $\tau_1\in(-1,0)$ arbitrarily.

Suppose that the terms $b_{N_0},\ldots,b_{N_m}$ are nonzero and alternate in sign, where $N_0<\cdots<N_m$. Then the values $F_f(\tau_{N_0}),\ldots,F_f(\tau_{N_m})$ are nonzero and alternate in sign. Since $F_f$ is continuous, it has a zero between each pair of consecutive points $\tau_{N_i}<\tau_{N_{i+1}}$, which gives $m$ distinct zeros. This means that $m\le k$. Taking the supremum over $m$, we obtain that $S(b_1,b_2,\ldots)\le k=S(f)$, as desired.
\end{proof}

\subsection{Additional results for \texorpdfstring{\Cref{subsec:upperbound}}{Section \ref{subsec:upperbound}}}\label{app:strict}
The inequality $T_0(V)\le S(\beta)$ of \Cref{thm:upper} can be strict. In the following example, the \tailmetric{} changes sign twice, but the interval on which it is negative is short, and its magnitude on this interval is small. After averaging as in \Cref{lem:beta}, all increments are positive, so the best-of-$N$ curve is strictly increasing.

\begin{example}[An instance where the upper bound is strict]\label{ex:smoothed}
Fix $0<\eta<1/4$. Let the proxy quantile $U$ be uniform on $[0,1]$ and let the true reward be $Y^{\text{true}}=g(U)$, where
\[
 g(u)=\tfrac{20}{3}u^3-14u^2+\bigl(\tfrac{19}{2}-6\eta\bigr)u .
\]
This reward is bounded. Substituting $g$ into \Cref{lemma:slope} and integrating gives
\[
 \beta(u)=6\Bigl(\bigl(u-\tfrac12\bigr)^2-\eta\Bigr),\qquad 0\le u<1 .
\]
The \tailmetric{} is therefore positive for $u<\tfrac12-\sqrt\eta$, negative for $\tfrac12-\sqrt\eta<u<\tfrac12+\sqrt\eta$, and positive again for $u>\tfrac12+\sqrt\eta$, so $S(\beta)=2$. The negative stretch has depth $6\eta$, compared with $\beta(0)=6(\tfrac14-\eta)$, and width $2\sqrt\eta$.

For the increments, let $Z\sim\operatorname{Beta}(N-1,4)$ with $N\ge2$. Then $\E[Z]=\frac{N-1}{N+3}$ and $\E[Z^2]=\frac{(N-1)N}{(N+3)(N+4)}$, so
\[
 \E\Bigl[\bigl(Z-\tfrac12\bigr)^2\Bigr]=\frac{N^2-9N+28}{4(N+3)(N+4)},
\]
and \Cref{lem:beta} gives
\[
 D_N=\frac{6}{(N+1)(N+2)}\left(\frac{N^2-9N+28}{4(N+3)(N+4)}-\eta\right).
\]
The same formula holds for $N=1$, since $D_1=\Phi(0)=\beta(0)/6=\tfrac14-\eta$ by \eqref{eq:increment-moments}. Now
\[
 \frac{N^2-9N+28}{4(N+3)(N+4)}-\frac1{36}=\frac{2(N-5)(N-6)}{9(N+3)(N+4)}\ge0
\]
for every integer $N$, with equality exactly at $N=5$ and $N=6$. Hence:
\begin{itemize}
\item If $\eta<1/36$, then $D_N>0$ for every $N\ge1$. The best-of-$N$ curve is strictly increasing, so $T_0(V)=0<2=S(\beta)$.
\item If $1/36<\eta<1/4$, then $D_5<0$ and $D_6<0$, while $D_1>0$ and $D_N>0$ for all large $N$, since the bracket tends to $\tfrac14-\eta$. So $T_0(V)\ge2$, and \Cref{thm:upper} gives $T_0(V)=2=S(\beta)$.
\end{itemize}
Thus the same two sign changes of $\beta$ appear as turning points of the best-of-$N$ curve only once the negative stretch is deep and wide enough. At the threshold $\eta=1/36$, the negative stretch is the interval $(1/3,2/3)$, across which the tail mass $1-u$ shrinks by exactly a factor of $2$.
\end{example}

\subsection{Proofs for \texorpdfstring{\Cref{subsec:lowerbound}}{Section \ref{subsec:lowerbound}}}

The proof of \Cref{thm:lower} follows the proof ideas in \Cref{subsec:lowerbound}. We first prove \Cref{thm:lower} assuming a lemma (\Cref{app:lower-proof}), and then state and prove the lemma (\Cref{app:lower-lemmas}).

\subsubsection{Proof of \texorpdfstring{\Cref{thm:lower}}{Theorem~\ref{thm:lower}}}\label{app:lower-proof}

\begin{proof}[Proof of \Cref{thm:lower}]
We first find conditions on the magnitude $\mu$, the width $\rho$ and the significance level $\delta$ under which each pair of consecutive bands gives a $\delta$-significant turning point. We then show that there are parameters that satisfy these conditions.

Each band corresponds to an interval of budgets on which every increment $D_N$ has the sign of the band, as long as the width is large enough relative to the magnitude. These increments add up to a change in expected true reward of absolute value at least $\delta$, as long as the significance level is small enough relative to the magnitude. The intervals of budgets of consecutive bands are disjoint and ordered. The resulting alternating changes give $\delta$-significant turning points. Finally, for every significance level and every width that the theorem allows, there is a magnitude that satisfies both conditions.

\emph{Step 1: Associating each band with a budget interval on which the increments have its sign.}
We first state the two conditions. For a magnitude parameter $0<\mu\le1$, let
\begin{equation}\label{eq:rho-c-mu}
 \rho_\mu=25\sqrt{1+1/\mu},\qquad
 c_\mu=\frac{\mu}{12\bigl(5+\log(1+1/\mu)\bigr)}.
\end{equation}
The conditions are that the width satisfies $\rho\ge\rho_\mu$ and that the significance level satisfies $\delta\le c_\mu\Gamma$. Throughout the proof, assume that $0<\Gamma<\infty$.\footnote{If $\Gamma=0$, then $S_{\rho,\mu}(\beta)=0$ by definition. If $\Gamma=\infty$, no band exists for any choice of parameters, so again $S_{\rho,\mu}(\beta)=0$. In either case, the bound is immediate.}
For Steps 1 to 4, fix a magnitude $0<\mu\le1$, a width $\rho\ge\rho_\mu$ and a significance level $0\le\delta\le c_\mu\Gamma$.

Fix alternating bands of width $\rho$ and magnitude $\mu$ at quantiles $a_0<\cdots<a_j$, with signs $\sigma_0,\ldots,\sigma_j\in\{-1,1\}$. By \Cref{def:band}, the band at $a_i$ is the condition that
\begin{equation}\label{eq:band-i}
 \sigma_i\beta(u)\ge\frac{\mu\Gamma}{1-a_i}\qquad\text{for every }u\in[a_i,\,1-(1-a_i)/\rho].
\end{equation}
To the band at $a_i$ we associate the interval of budgets $[m_i,M_i]$, where
\[
 m_i=\left\lceil\frac{x}{1-a_i}\right\rceil,
 \qquad M_i=\left\lfloor\tfrac32(m_i+2)\right\rfloor-1,
 \qquad\text{with}\quad x=8+2\log(1+1/\mu).
\]

We show that for every $i$ and every integer $m_i\le N<M_i$, it holds that:
\begin{equation}\label{eq:increment-sign}
 \sigma_iD_N\ge\frac{\mu\Gamma}{2(1-a_i)(N+1)(N+2)} .
\end{equation}
Fix $i$ and an integer $m_i\le N<M_i$, let $Z\sim\operatorname{Beta}(N-1,4)$, and let $B_i=[a_i,\,1-(1-a_i)/\rho]$ be the interval of the band. By \Cref{lem:beta}, we know that $D_N=\E[\beta(Z)]/((N+1)(N+2))$, so it suffices to show that $\sigma_i\E[\beta(Z)]\ge\mu\Gamma/(2(1-a_i))$. We split the average of the \tailmetric{} into the part inside the band and the part outside it:
\[
 \sigma_i\E[\beta(Z)]=\sigma_i\E\bigl[\beta(Z)\,\mathbf 1\{Z\in B_i\}\bigr]+\sigma_i\E\bigl[\beta(Z)\,\mathbf 1\{Z\notin B_i\}\bigr].
\]
Inside the band, the band condition \eqref{eq:band-i} gives $\sigma_i\beta(Z)\ge\mu\Gamma/(1-a_i)$. Outside the band, we only know that $|\beta(Z)|\le\Gamma/(1-Z)$, which follows from the definition of $\Gamma$. Using these two bounds and $\Pr(Z\in B_i)=1-\Pr(Z\notin B_i)$, we obtain that:
\begin{align}
 \sigma_i\E[\beta(Z)]
 &\ge\frac{\mu\Gamma}{1-a_i}\Pr(Z\in B_i)-\E\left[\frac{\Gamma}{1-Z}\,\mathbf 1\{Z\notin B_i\}\right]\notag\\
 &=\frac{\Gamma}{1-a_i}\bigl(\mu-\eta_i\bigr),
 \qquad\text{where}\qquad
 \eta_i=\E\left[\left(\mu+\frac{1-a_i}{1-Z}\right)\mathbf 1\{Z\notin B_i\}\right].\label{eq:effect-outside}
\end{align}
The value $\eta_i$ captures the \emph{effect outside the band}. We bound it with \Cref{lem:conc} in \Cref{app:lower-lemmas}, which shows that the effect outside a band is at most $\mu/2$ when the band is wide enough and the budget is in a suitable range. The assumptions of the lemma hold with $a=a_i$ and $m=m_i$: the width satisfies $\rho\ge\rho_\mu$, and every budget $m_i\le N<M_i$ satisfies $N+2\le M_i+1\le\tfrac32(m_i+2)$. This is where the proof uses the condition $\rho\ge\rho_\mu$.

\Cref{lem:conc} therefore gives $\eta_i\le\mu/2$ for every budget $m_i\le N<M_i$. By \eqref{eq:effect-outside}, we obtain that:
\[
 \sigma_i D_N =  \frac {\sigma_i\E[\beta(Z)]}{(N+1)(N+2)}\ge\frac{\Gamma}{(1-a_i)(N+1)(N+2)}\left(\mu-\frac{\mu}2\right)=\frac{\mu\Gamma}{2(1-a_i)(N+1)(N+2)}.
\]

\emph{Step 2: Adding up the increments to a change of at least $\delta$.} In Step 1, we showed a lower bound on the magnitude of the increment $D_N$ for every $N$ in the range $[m_i,M_i)$ and showed that all these increments have the same sign. We now show that the sum of these increments has magnitude at least $\delta$.
We show that for every $i$, it holds that:
\begin{equation}\label{eq:band-change}
 \sigma_i\bigl(V(M_i)-V(m_i)\bigr)\ge c_\mu\Gamma\ge\delta .
\end{equation}
Summing \eqref{eq:increment-sign} over $m_i\le N<M_i$, the sum telescopes, and we obtain that:
\begin{align*}
 \sigma_i\bigl(V(M_i)-V(m_i)\bigr)
 &\ge\frac{\mu\Gamma}{2(1-a_i)}\sum_{N=m_i}^{M_i-1}\frac1{(N+1)(N+2)}
 =\frac{\mu\Gamma}{2(1-a_i)}\left(\frac1{m_i+1}-\frac1{M_i+1}\right)\\
 &\ge_{(A)}\frac{\mu\Gamma}{6(1-a_i)(m_i+1)}
 \ge_{(B)}\frac{\mu\Gamma}{6(x+2)}=\frac{\mu\,\Gamma}{12\bigl(5+\log(1+1/\mu)\bigr)}=c_\mu\Gamma ,
\end{align*}
where (A) uses $M_i+1=\lfloor\tfrac32(m_i+2)\rfloor>\tfrac32(m_i+2)-1>\tfrac32(m_i+1)$, and (B) uses $m_i+1\le\frac{x}{1-a_i}+2\le\frac{x+2}{1-a_i}$. The factor $1-a_i$ cancels in (B): the magnitude of the band grows as $1/(1-a_i)$, and the sum over its interval of budgets shrinks as $1-a_i$. This means that the lower bound does not depend on where the band is.

Since $\delta\le c_\mu\Gamma$, this proves \eqref{eq:band-change}. This is where the proof uses the condition $\delta\le c_\mu\Gamma$.

\emph{Step 3: Ordering the budget intervals of consecutive bands.}
We show that $m_i<M_i<m_{i+1}$ for every $i<j$. This means that the budget interval of each band lies entirely before the budget interval of the next band.

First, we show that consecutive bands are far apart. The bands at $a_i$ and $a_{i+1}$ have opposite signs, and by \eqref{eq:band-i} the \tailmetric{} is nonzero on each of them, because $\mu\Gamma>0$. This means that the intervals $[a_i,\,1-(1-a_i)/\rho]$ and $[a_{i+1},\,1-(1-a_{i+1})/\rho]$ are disjoint. Since $a_i<a_{i+1}$, the second interval starts after the first one ends, that is, $a_{i+1}>1-(1-a_i)/\rho$. Rearranging, we obtain that:
\begin{equation}\label{eq:band-gap}
 \frac{1}{1-a_{i+1}}>\frac{\rho}{1-a_i} .
\end{equation}

Next, we show that the bands being far apart leads to $M_i<m_{i+1}$. The budget interval of a band at $a$ starts at about $x/(1-a)$ and ends at about $\tfrac32$ times this value. By \eqref{eq:band-gap}, the next budget interval starts more than a factor $\rho$ later, and $\rho$ is much larger than $\tfrac32$. Formally, let $z=x/(1-a_i)$, so that $z\ge8$ and $m_i\le z+1$. We obtain that:
\[
 M_i<_{(A)}\tfrac32(m_i+2)\le\tfrac32(z+3)<2z+6\le_{(B)}\rho z
 <_{(C)}\frac{x}{1-a_{i+1}}\le m_{i+1},
\]
where (A) uses the definition of $M_i$, (B) uses $\rho\ge25$ and $z\ge8$, and (C) uses \eqref{eq:band-gap}.

Finally, we show that $m_i<M_i$. Since $m_i\ge8$, we know that $\tfrac32(m_i+2)\ge m_i+3$, which gives $M_i=\lfloor\tfrac32(m_i+2)\rfloor-1\ge m_i+1$.

\emph{Step 4: Obtaining a $\delta$-significant turning point from each pair of consecutive bands.}
We put the previous steps together. By Step 3, the budget intervals are ordered as $m_0<M_0<m_1<M_1<\cdots<m_j<M_j$. By \eqref{eq:band-change}, the best-of-$N$ curve changes by at least $c_\mu\Gamma$ in the direction $\sigma_i$ across the $i$-th budget interval, and $c_\mu\Gamma$ is positive and at least $\delta$. Since the signs $\sigma_i$ alternate, the curve has a turning point between each pair of consecutive budget intervals. Formally, let $t_0=m_0$ and $t_{j+1}=M_j$, and for $1\le i\le j$, let $t_i$ be a maximizer of $\sigma_{i-1}V$ over the integers in $[M_{i-1},m_i]$. Then $\sigma_i\bigl(V(t_{i+1})-V(t_i)\bigr)\ge\sigma_i\bigl(V(M_i)-V(m_i)\bigr)\ge c_\mu\Gamma$ for every $0\le i\le j$, so the differences $V(t_{i+1})-V(t_i)$ are nonzero, alternate in sign, and have absolute value at least $\delta$. By \Cref{def:significant-turning-points}, this gives $T_\delta(V)\ge j$. Since this holds for every collection of $j+1$ alternating bands of width $\rho$ and magnitude $\mu$, taking the supremum over $j$ shows that for every magnitude $0<\mu\le1$, every width $\rho\ge\rho_\mu$, and every significance level $0\le\delta\le c_\mu\Gamma$, it holds that:
\begin{equation}\label{eq:lower-general}
 T_\delta(V)\ge S_{\rho,\mu}(\beta).
\end{equation}

\emph{Step 5: Choosing parameters that satisfy the conditions.}
It remains to show that for every significance level and width as in the theorem, there is a magnitude $\mu$ that satisfies the conditions of \eqref{eq:lower-general}. We take the constants $c=1/150$ and $\rho_0=25\sqrt2$. For $0<\delta\le\Gamma/150$ and $\rho\ge25\sqrt2$, we take the magnitude
\begin{equation}\label{eq:mu-choice}
 \mu=\max\{\mu_1,\mu_2\},\qquad\text{where}\qquad
 \mu_1=\frac{25\,\delta}{\Gamma}\log\frac{\Gamma}{\delta},\qquad\mu_2=\frac{1250}{\rho^2},
\end{equation}
which depends only on $\delta/\Gamma$ and $\rho$. We show that $\mu\le1$, that $\rho\ge\rho_\mu$, and that $\delta\le c_\mu\Gamma$. Write $\tau=\delta/\Gamma\le1/150$, so that $\mu_1=25\,\tau\log(1/\tau)$.

First, we show that $\mu\le1$. The function $t\log(1/t)$ is increasing on $(0,1/e)$, so $\mu_1\le(25/150)\log150<1$. Moreover, $\mu_2\le1$ because $\rho^2\ge1250$.

Next, we show that $\rho\ge\rho_\mu$. Since $\mu\ge\mu_2=1250/\rho^2$ and $\rho^2/1250\ge1$, we know that:
\[
 \rho_\mu=25\sqrt{1+1/\mu}\le25\sqrt{1+\rho^2/1250}\le25\sqrt{2\rho^2/1250}=\rho .
\]

Finally, we show that $\delta\le c_\mu\Gamma$, that is, $c_\mu\ge\tau$. Since $c_\mu$ is increasing in $\mu$ and $\mu\ge\mu_1$, it suffices to show that $c_{\mu_1}\ge\tau$. Since $\log(1/\tau)\ge\log150>5$, we know that $\mu_1\ge2\tau$. This means that $1+1/\mu_1\le2/\mu_1\le1/\tau$, and thus:
\[
 5+\log(1+1/\mu_1)\le5+\log(1/\tau)<2\log(1/\tau),
 \qquad\text{so}\qquad
 c_{\mu_1}>\frac{25\,\tau\log(1/\tau)}{12\cdot2\log(1/\tau)}>\tau .
\]
\end{proof}

\subsubsection{Useful lemmas for \texorpdfstring{\Cref{subsec:lowerbound}}{Section~\ref{subsec:lowerbound}}}\label{app:lower-lemmas}

The following lemma bounds the effect outside a band.

\begin{lemma}[Effect outside a band]\label{lem:conc}
Let $0<\mu\le1$, $\rho\ge25\sqrt{1+1/\mu}$ and $0\le a<1$. Let $x=8+2\log(1+1/\mu)$ and $m=\lceil x/(1-a)\rceil$. For every integer $N$ with $m\le N$ and $N+2\le\tfrac32(m+2)$, and $Z\sim\operatorname{Beta}(N-1,4)$, it holds that:
\[
 \E\left[\left(\mu+\frac{1-a}{1-Z}\right)\mathbf 1\bigl\{Z\notin[a,\,1-(1-a)/\rho]\bigr\}\right]\le\frac{\mu}2 .
\]
\end{lemma}
\begin{proof}[Proof of \Cref{lem:conc}]
We reduce the effect outside the band to two terms, one for each side of the band, and bound them separately. The bound below the band uses that the budget is large enough, that is, $N\ge m$. The bound above the band uses that the budget is not too large, that is, $N+2\le\tfrac32(m+2)$, and that the band is wide enough. Throughout the proof, let $L=\log(1+1/\mu)$, so that $x=8+2L$ and $\mu/(1+\mu)=e^{-L}$. Since $\mu\le1$, we know that $L\ge\log2$.

Recall that the left side of the lemma is the effect outside the band,
\[
 \E\left[\left(\mu+\frac{1-a}{1-Z}\right)\mathbf 1\bigl\{Z\notin[a,\,1-(1-a)/\rho]\bigr\}\right].
\]
The event that $Z$ is outside the band consists of two parts: $Z$ is below the band, that is, $Z<a$, or $Z$ is above the band, that is, $Z>1-(1-a)/\rho$. We bound the factor $\mu+(1-a)/(1-Z)$ on each part. Below the band, we know that $(1-a)/(1-Z)<1$, so this factor is at most $1+\mu$. Above the band, we know that $(1-a)/(1-Z)>\rho>1$, so this factor is at most $(1+\mu)(1-a)/(1-Z)$. This means that the left side of the lemma is at most
\[
 (1+\mu)\Bigl(P_{\mathrm{below}}+E_{\mathrm{above}}\Bigr),
 \qquad\text{where}\qquad
 P_{\mathrm{below}}=\Pr(Z<a),\qquad
 E_{\mathrm{above}}=\E\left[\frac{1-a}{1-Z}\,\mathbf 1\{Z>1-(1-a)/\rho\}\right].
\]
We show that
\begin{equation}\label{eq:two-terms}
 P_{\mathrm{below}}\le\frac4{25}\,e^{-L}
 \qquad\text{and}\qquad
 E_{\mathrm{above}}\le\frac{17}{50}\,e^{-L}.
\end{equation}
These two bounds add up to $\tfrac12e^{-L}=\mu/(2(1+\mu))$, which proves the lemma. In both bounds, we work with $R=1-Z$, which has distribution $\operatorname{Beta}(4,N-1)$.

The variable $R$ is distributed as the fourth smallest of $N+2$ independent uniform random variables on $[0,1]$. The event $\{Z<a\}=\{R>1-a\}$ is thus the event that at most three of these variables are at most $1-a$, which gives
\[
 P_{\mathrm{below}}=\Pr(X\le3),\qquad\text{where}\qquad X\sim\Bin(N+2,\,1-a).
\]
We bound this with the Chernoff bound for the lower tail of a binomial random variable~\citep{mitzenmacher2005probability}: if $X$ has mean $\lambda$ and $0<k<\lambda$, then $\Pr(X\le k)\le e^{-\lambda}(e\lambda/k)^k$. Here $\lambda=(N+2)(1-a)\ge x$, because $N\ge m\ge x/(1-a)$. The bound with $k=3$ is decreasing in $\lambda$ for $\lambda>3$, and $x\ge8$, so we obtain that:
\[
 P_{\mathrm{below}}\le e^{-x}\left(\frac{e\,x}{3}\right)^3=\frac{e^{-5}}{27}\,(8+2L)^3e^{-L}\cdot e^{-L}.
\]
The function $(8+2L)^3e^{-L}$ is decreasing for $L\ge0$, and at $L=\log2$ it is less than $414$. Since $414\,e^{-5}/27<\tfrac4{25}$, this proves the first bound in \eqref{eq:two-terms}.

The density of $R$ at $r$ is
\[
 \frac{(N+2)(N+1)N(N-1)}{6}\,r^3(1-r)^{N-2}\le\frac{(N+2)^4}{6}\,r^3 .
\]
For every $0\le t\le1$, it holds that:
\[
 \E\left[\frac1R\,\mathbf 1\{R<t\}\right]\le\frac{(N+2)^4}{6}\int_0^tr^2\,dr=\frac{(N+2)^4\,t^3}{18}.
\]
Taking $t=(1-a)/\rho$, so that $\{R<t\}=\{Z>1-(1-a)/\rho\}$, and multiplying by $1-a$, we obtain that:
\[
 E_{\mathrm{above}}\le\frac{\bigl((N+2)(1-a)\bigr)^4}{18\,\rho^3}.
\]
Since $N+2\le\tfrac32(m+2)$ and $m\le x/(1-a)+1$, we know that $(N+2)(1-a)\le\tfrac32\bigl(x+3(1-a)\bigr)\le\tfrac32(x+3)$. Moreover, $\rho\ge25\sqrt{1+1/\mu}=25\,e^{L/2}$. Using these two bounds and $x+3=11+2L$, we obtain that:
\[
 E_{\mathrm{above}}\le\frac{81\,(x+3)^4}{16\cdot18\,\rho^3}
 \le\frac{9}{32\cdot25^3}\,(11+2L)^4e^{-L/2}\cdot e^{-L}.
\]
The function $(11+2L)^4e^{-L/2}$ is maximized at $L=5/2$, where it equals $16^4e^{-5/4}<18800$. Since $9\cdot18800/(32\cdot25^3)<\tfrac{17}{50}$, this proves the second bound in \eqref{eq:two-terms}, and hence the lemma.
\end{proof}

\subsection{Proofs for \texorpdfstring{\Cref{subsec:tightness}}{Section \ref{subsec:tightness}}}

We first prove \Cref{cor:exact} (\Cref{app:tight-cor}). We then prove \Cref{prop:tight} assuming a lemma (\Cref{app:tight-proof}), and finally state and prove the lemma (\Cref{app:tight-lemmas}).

\subsubsection{Proof of \texorpdfstring{\Cref{cor:exact}}{Corollary~\ref{cor:exact}}}\label{app:tight-cor}

\begin{proof}[Proof of \Cref{cor:exact}]
Let $0\le\delta\le c_\mu\Gamma$. Combining \eqref{eq:lower-general}, the inequality $T_\delta(V)\le T_0(V)$ from the setup, and \Cref{thm:upper},
\[
 S_{\rho_\mu,\mu}(\beta)\le T_\delta(V)\le T_0(V)\le S(\beta).
\]
\end{proof}

\subsubsection{Proof of \texorpdfstring{\Cref{prop:tight}}{Proposition~\ref{prop:tight}}}\label{app:tight-proof}

\begin{proof}[Proof of \Cref{prop:tight}]
We show that this instance satisfies the conditions of \Cref{cor:exact} by exhibiting bands of its \tailmetric{} demonstrating sustained sign changes. We first express the \tailmetric{} as a weighted average of the slopes of $g$. Each linear piece of $g$ then gives a band with the sign of the slope of the piece and with magnitude proportional to this slope. Since the slopes alternate in sign, so do the bands, and the \tailmetric{} has no other sign changes. Applying \Cref{cor:exact} then gives the result.

\emph{Step 1: Expressing the \tailmetric{} as a weighted average of the slopes of $g$.}
The function $g$ consists of $j+1$ linear pieces, where the piece with index $i$ is the restriction of $g$ to $[u_i,u_{i+1}]$. Throughout the proof, we write $\varepsilon_i=1-u_i$, so that $\varepsilon_i=\kappa^{-i}$ for $0\le i\le j$ and $\varepsilon_{j+1}=0$.

We first describe the slopes of the pieces. On the piece with index $i$, the function $g$ moves between the values $0$ and $L$, so its slope on the interior of the piece is
\[
 \lambda_i=\frac{(-1)^i\,L}{u_{i+1}-u_i}=\frac{(-1)^i\,L}{\varepsilon_i-\varepsilon_{i+1}}\qquad(0\le i\le j).
\]
The slopes alternate in sign. For $i<j$, we know that $\varepsilon_i-\varepsilon_{i+1}=\varepsilon_i(1-1/\kappa)$, and $\varepsilon_j-\varepsilon_{j+1}=\varepsilon_j$, which means that
\begin{equation}\label{eq:zigzag-slopes}
 \frac{L}{\varepsilon_i}\le|\lambda_i|\le\frac{\kappa L}{(\kappa-1)\,\varepsilon_i}\qquad(0\le i\le j).
\end{equation}
Each piece is thus steeper than the pieces before it: since $\varepsilon_k=\varepsilon_i\,\kappa^{-(k-i)}$, the bounds \eqref{eq:zigzag-slopes} give
\begin{equation}\label{eq:zigzag-steeper}
 |\lambda_k|\le\frac{\kappa}{\kappa-1}\,\kappa^{k-i}\,|\lambda_i|\qquad(0\le i<k\le j).
\end{equation}

We now express the \tailmetric{} in terms of these slopes. Using integration by parts in \Cref{lemma:slope}, which is valid because $g$ is absolutely continuous, we obtain that for every $0\le u<1$:
\begin{equation}\label{eq:zigzag-average}
 \beta(u)=\int_u^1k_u(w)\,g'(w)\,dw,\qquad\text{where}\qquad
 k_u(w)=\frac{6\,(w-u)(1-w)}{(1-u)^3}.
\end{equation}
The weight $k_u$ is nonnegative on $[u,1]$ and integrates to one, so $\beta(u)$ is a weighted average of the slopes of $g$ at the quantiles above $u$. The weight that this average places on the quantiles above $v$, for $u\le v\le1$, is
\begin{equation}\label{eq:zigzag-weight}
 \int_v^1k_u(w)\,dw=3r^2-2r^3\le3r^2,\qquad\text{where}\qquad r=\frac{1-v}{1-u}.
\end{equation}

\emph{Step 2: Obtaining a band from each linear piece.}
We show that each piece gives a band at the quantile $u_i$ where it starts, whose sign is the sign of the slope of the piece. We first show that on the interval of this band, the \tailmetric{} is close to the slope of the piece. We then show that the band has magnitude $1/2$.

For $0\le i\le j$, let $B_i=[u_i,\,1-\varepsilon_i/\rho]$ be the interval of a band of width $\rho$ at $u_i$. This interval is contained in the piece with index $i$: for $i<j$, this holds because $\kappa>\rho$ gives $1-\varepsilon_i/\rho<1-\varepsilon_i/\kappa=u_{i+1}$. We show that for every $0\le i\le j$:
\begin{equation}\label{eq:zigzag-close}
 |\beta(u)-\lambda_i|\le0.19\,|\lambda_i|\qquad\text{for every }u\in B_i.
\end{equation}

Fix $i$ and $u\in B_i$. The quantiles above $u$ consist of the rest of the piece with index $i$, where the slope is $\lambda_i$, and of the later pieces. The earlier pieces lie below $u$ and do not enter the average. For $k>i$, let $W_k=\int_{u_k}^{u_{k+1}}k_u(w)\,dw$ be the weight that the average \eqref{eq:zigzag-average} places on the piece with index $k$. The weight on the piece with index $i$ is $1-\sum_{k>i}W_k$, so we can decompose the \tailmetric{} as
\begin{equation}\label{eq:zigzag-decomposition}
 \beta(u)=\underbrace{\lambda_i}_{\text{own piece}}+\underbrace{\sum_{k=i+1}^{j}(\lambda_k-\lambda_i)\,W_k}_{\text{influence of the later pieces}} .
\end{equation}
For $i=j$, there are no later pieces, so $\beta(u)=\lambda_j$. For $i<j$, we bound the influence of the later pieces by
\[
 \Bigl|\sum_{k=i+1}^{j}(\lambda_k-\lambda_i)\,W_k\Bigr|\le|\lambda_i|\sum_{k=i+1}^{j}W_k+\sum_{k=i+1}^{j}|\lambda_k|\,W_k .
\]
The later pieces are steeper, but they receive little weight. Since $u\in B_i$, we know that $1-u\ge\varepsilon_i/\rho$, so by \eqref{eq:zigzag-weight} the weight on the quantiles above $u_k$ is at most $3\varepsilon_k^2/(1-u)^2\le3\rho^2\kappa^{-2(k-i)}$ for every $k>i$. We use this in two ways. First, the total weight on the later pieces is the weight above $u_{i+1}$, so $\sum_{k>i}W_k\le3\rho^2/\kappa^2$. Second, $W_k\le3\rho^2\kappa^{-2(k-i)}$ for every $k>i$, and together with \eqref{eq:zigzag-steeper} this gives
\[
 \sum_{k=i+1}^{j}|\lambda_k|\,W_k\le\frac{3\kappa\rho^2}{\kappa-1}\,|\lambda_i|\sum_{k=i+1}^{j}\kappa^{-(k-i)}\le\frac{3\kappa\rho^2}{(\kappa-1)^2}\,|\lambda_i| .
\]
This means that the influence of the later pieces is at most
\[
 \left(\frac{3\rho^2}{\kappa^2}+\frac{3\kappa\rho^2}{(\kappa-1)^2}\right)|\lambda_i|\le0.19\,|\lambda_i| ,
\]
because with $\rho^2=1875$ and $\kappa=30000$, the two terms in the parentheses are less than $10^{-5}$ and $0.1876$. This proves \eqref{eq:zigzag-close}.

By \eqref{eq:zigzag-close} and \eqref{eq:zigzag-slopes}, on $B_i$ the \tailmetric{} has the sign of $\lambda_i$, which is $(-1)^i$, and magnitude at least $0.81\,|\lambda_i|$:
\begin{equation}\label{eq:zigzag-band}
 (-1)^i\beta(u)\ge\frac{0.81\,L}{\varepsilon_i}\qquad\text{for every }u\in B_i.
\end{equation}

We now show that the bands have magnitude $1/2$. The magnitude of a band is measured relative to $\Gamma$, so we first show that $L\le\Gamma\le\tfrac32L$. For the upper bound, we use \Cref{lemma:slope}. The factor $w-(1+u)/2$ in the lemma integrates to zero over $[u,1]$, so we may replace $g$ by $g-L/2$, whose absolute value is at most $L/2$ because the rewards lie in $[0,L]$. Since $\int_u^1|w-(1+u)/2|\,dw=(1-u)^2/4$, we obtain that for every $0\le u<1$:
\[
 |\beta(u)|\le\frac{12}{(1-u)^3}\cdot\frac L2\cdot\frac{(1-u)^2}4=\frac{3L}{2\,(1-u)},
\]
which gives $\Gamma\le\tfrac32L$. For the lower bound, we showed after \eqref{eq:zigzag-decomposition} that $\beta(u_j)=\lambda_j$, because the piece with index $j$ has no later pieces, so $\Gamma\ge(1-u_j)\,|\beta(u_j)|=\varepsilon_j|\lambda_j|=L$.

Since $\Gamma\le\tfrac32L$, the magnitude in \eqref{eq:zigzag-band} satisfies $0.81\,L/\varepsilon_i\ge\tfrac12\Gamma/\varepsilon_i$. By \Cref{def:band}, this means that for every $0\le i\le j$, there is a band of width $\rho$ and magnitude $1/2$ at $u_i$, with sign $(-1)^i$.

\emph{Step 3: Showing that the bands alternate and that there are no other sign changes.}
We show that $S_{\rho,1/2}(\beta)\ge j$ and that $S(\beta)\le j$. The first bound holds because the $j+1$ bands at $u_0<\cdots<u_j$ from Step 2 have alternating signs.

For the second bound, we use that integration does not increase the number of sign changes (\Cref{lem:integral-sign-changes}). For $0\le z\le1$, let
\[
 F(z)=\int_0^zt\,(z-t)\,g'(1-t)\,dt .
\]
Substituting $t=1-w$ in \eqref{eq:zigzag-average}, we know that $F(1-u)=(1-u)^3\beta(u)/6$, so $\beta(u)$ has the sign of $F(1-u)$ for every $0\le u<1$. Reversing the argument does not change the number of sign changes, so $S(\beta)=S(F)$. The function $F$ is obtained from the function $t\mapsto t\,g'(1-t)$ by integrating twice: $F(0)=0$ and $F'(z)=\int_0^zt\,g'(1-t)\,dt$, where $F'(0)=0$. The function $t\,g'(1-t)$ has the sign of $g'(1-t)$ for $t>0$. As $t$ increases, $g'(1-t)$ takes the values $\lambda_j,\ldots,\lambda_0$, which alternate in sign, so this function has $j$ sign changes. Applying \Cref{lem:integral-sign-changes} to $t\,g'(1-t)$ gives $S(F')\le j$, and applying it to $F'$ gives $S(F)\le S(F')\le j$.

\emph{Step 4: Applying \Cref{cor:exact}.}
By definition, $S_{\rho,1/2}(\beta)\le S(\beta)$. Combining this with the two bounds from Step 3, we obtain that:
\[
 j\le S_{\rho,1/2}(\beta)\le S(\beta)\le j,
\]
so both sign counts are equal to $j$. Moreover, by the bound $\Gamma\ge L$ from Step 2 and the choice $L=\delta/c_{1/2}$, we know that $c_{1/2}\Gamma\ge c_{1/2}L=\delta$. \Cref{cor:exact} with $\mu=1/2$ thus applies at the significance level $\delta$, and gives
\[
 S_{\rho,1/2}(\beta)=T_\delta(V)=T_0(V)=S(\beta)=j,
\]
as desired.
\end{proof}

\subsubsection{Useful lemmas for \texorpdfstring{\Cref{subsec:tightness}}{Section~\ref{subsec:tightness}}}\label{app:tight-lemmas}

The following lemma shows that integration does not increase the number of sign changes. It is also a special case of the variation-diminishing property of totally positive kernels~\citep{karlin1968total}, for the kernel $\mathbf{1}\{t\le z\}$. We use it in Step 3 of the proof of \Cref{prop:tight} to show that the number of sign changes of the \tailmetric{} is at most the number of sign changes of the slopes of $g$.

\begin{lemma}[Sign changes under integration]\label{lem:integral-sign-changes}
Let $f$ be bounded and piecewise continuous on $[0,1]$, and let $G(z)=\int_0^zf(t)\,dt$. Then $S(G)\le S(f)$.
\end{lemma}
\begin{proof}[Proof of \Cref{lem:integral-sign-changes}]
Suppose $G(z_1),\ldots,G(z_{k+1})$ are nonzero and alternate in sign, where $z_1<\cdots<z_{k+1}$. Put $z_0=0$. Since $G(0)=0$, each difference
\[
 G(z_m)-G(z_{m-1})=\int_{z_{m-1}}^{z_m}f(t)\,dt
\]
has the sign of $G(z_m)$. Thus there is $t_m\in(z_{m-1},z_m)$ where $f(t_m)$ has this sign. The values $f(t_1),\ldots,f(t_{k+1})$ alternate in sign, so $S(f)\ge k$. Taking the supremum over $k$ proves the claim.
\end{proof}

\section{Proofs for \texorpdfstring{\Cref{sec:interval-pooling}}{pooling}}\label{app:pooling}
This appendix proves the results of \Cref{sec:interval-pooling}. Throughout, we assume that the true reward is bounded, with $|Y^{\text{true}}|\le L$, and we write
\[
 F_-(y)=\Pr[Y^{\text{proxy}}<y]\qquad\text{and}\qquad F(y)=\Pr[Y^{\text{proxy}}\le y].
\]
Let $\mathcal P$ be an interval collection. For an interval $I\in\mathcal P$ with $\Pr[Y^{\text{proxy}}\in I]>0$, let
\[
 a=\Pr[s_{\mathcal P}(Y^{\text{proxy}})<r_I],
 \qquad
 b=\Pr[s_{\mathcal P}(Y^{\text{proxy}})\le r_I].
\]
We say that $I$ \emph{spans} the quantile interval $(a,b)$.

We first prove \Cref{thm:optimal-pooling} assuming four lemmas (\Cref{app:pooling-main}), and then state and prove the lemmas (\Cref{app:pooling-lemmas}). Finally, we define score-monotone selection rules and prove that pooling with $\mathcal P^\star$ is optimal among them (\Cref{app:score-monotone}).

\subsection{Proof of \texorpdfstring{\Cref{thm:optimal-pooling}}{Theorem~\ref{thm:optimal-pooling}}}
\label{app:pooling-main}

The proof of \Cref{thm:optimal-pooling} follows the proof ideas in \Cref{sec:interval-pooling}, and uses four lemmas. \Cref{lem:tail-identities} expresses the best-of-$N$ curve as a weighted integral of the tail reward. \Cref{lem:pooling-chord} shows that pooling replaces portions of the tail reward by chords. \Cref{lem:majorant-chord} shows that the least concave majorant of the tail reward also consists of chords where it lies strictly above the tail reward. \Cref{lem:pooling-structure} shows that the collection $\mathcal P^\star$ that we construct is a valid interval collection, and that its tail reward is the least concave majorant of the original tail reward.

\begin{proof}[Proof of \Cref{thm:optimal-pooling}]
We first reduce maximizing the expected true reward at every budget to maximizing the tail reward at every quantile. We then upper bound the tail reward of every interval collection, and construct an interval collection $\mathcal P^\star$ that attains this upper bound. This gives $V^{\mathcal P^\star}(N)\ge V^{\mathcal P}(N)$. Finally, we show that the best-of-$N$ curve under $\mathcal P^\star$ is weakly increasing.

\emph{Step 1: Expressing the expected true reward in terms of the tail reward.}
Recall that the tail reward is
\[
 A(u)=\E[Y^{\text{true}}\mathbf{1}\{U>u\}]
     =\int_u^1g(w)\,dw,\qquad 0\le u\le1,
\]
and that $U^{\mathcal P}$, $g^{\mathcal P}$ and $A^{\mathcal P}$ are defined analogously to $U$, $g$ and $A$, with the pooled proxy reward $s_{\mathcal P}(Y^{\text{proxy}})$ in place of $Y^{\text{proxy}}$. Pooling on $\mathcal P$ is best-of-$N$ applied to the pooled proxy reward, so \Cref{lem:tail-identities} applies with $V^{\mathcal P}$ and $A^{\mathcal P}$ in place of $V$ and $A$. This means that for every interval collection $\mathcal P$:
\begin{equation}\label{eq:pooled-value-identity}
 V^{\mathcal P}(1)=\E[Y^{\text{true}}],\qquad
 V^{\mathcal P}(N)=N(N-1)\int_0^1t^{N-2}A^{\mathcal P}(t)\,dt\quad(N\ge2).
\end{equation}
The weights $N(N-1)t^{N-2}$ are nonnegative and do not depend on $\mathcal P$. An interval collection that maximizes $A^{\mathcal P}(u)$ at every quantile $u$ thus simultaneously maximizes the expected true reward at every budget $N\ge1$.

\emph{Step 2: Upper bounding the tail reward of every interval collection.}
Let $A_{\mathrm{conc}}$ be the least concave majorant of $A$, that is, the pointwise smallest concave function on $[0,1]$ that lies above $A$. We show that for every interval collection $\mathcal P$:
\begin{equation}\label{eq:tail-upper-bound}
 A^{\mathcal P}(u)\le A_{\mathrm{conc}}(u)\qquad\text{for every }u\in[0,1].
\end{equation}
By \Cref{lem:pooling-chord}, pooling replaces the portion of $A$ on $(a,b)$ by the chord of $A$ joining $(a,A(a))$ and $(b,A(b))$, and leaves $A$ unchanged at every quantile that is not in a quantile interval spanned by an interval in $\mathcal P$. At the unchanged quantiles, \eqref{eq:tail-upper-bound} holds because $A^{\mathcal P}(u)=A(u)\le A_{\mathrm{conc}}(u)$. For $a<u<b$, we obtain that:
\begin{align*}
 A^{\mathcal P}(u)
 &=\frac{b-u}{b-a}A(a)+\frac{u-a}{b-a}A(b)\\
 &\le_{(A)}\frac{b-u}{b-a}A_{\mathrm{conc}}(a)+\frac{u-a}{b-a}A_{\mathrm{conc}}(b)
 \le_{(B)}A_{\mathrm{conc}}(u),
\end{align*}
where (A) uses $A\le A_{\mathrm{conc}}$, and (B) uses that $A_{\mathrm{conc}}$ is concave. This proves \eqref{eq:tail-upper-bound}.

\emph{Step 3: Constructing an interval collection that attains the upper bound.}
We construct $\mathcal P^\star$ by pooling exactly where $A_{\mathrm{conc}}$ lies strictly above $A$. By \Cref{lem:majorant-chord}, the least concave majorant $A_{\mathrm{conc}}$ is continuous and agrees with $A$ at $0$ and $1$. On each maximal open interval $(a,b)$ where $A_{\mathrm{conc}}>A$, it coincides with the chord of $A$ joining $(a,A(a))$ and $(b,A(b))$. By Step 2, pooling also replaces $A$ by chords of $A$. To attain the upper bound, we thus choose intervals of proxy rewards that span exactly these maximal intervals. Specifically, we let $\mathcal P^\star$ consist of the intervals
\begin{equation}\label{eq:optimal-pools}
 I_{a,b}:=\{y:\ a\le F_-(y)<b,\ F(y)\le b\}
\end{equation}
for all maximal open intervals $(a,b)\subseteq(0,1)$ on which $A_{\mathrm{conc}}>A$. Intuitively, $I_{a,b}$ collects the proxy rewards whose quantiles fall between $a$ and $b$. A potential obstruction is that an endpoint $a$ or $b$ might lie strictly inside the range of quantiles of a single proxy reward of positive probability, in which case no interval of proxy rewards could span exactly $(a,b)$. \Cref{lem:pooling-structure} shows that this cannot occur: the collection $\mathcal P^\star$ is a valid interval collection, each interval $I_{a,b}$ spans $(a,b)$, and
\[
 A^{\mathcal P^\star}(u)=A_{\mathrm{conc}}(u)\qquad\text{for every }u\in[0,1].
\]
Together with \eqref{eq:tail-upper-bound}, this means that $A^{\mathcal P^\star}\ge A^{\mathcal P}$ pointwise for every interval collection $\mathcal P$. By \eqref{eq:pooled-value-identity}, we obtain that for every $N\ge2$:
\[
 V^{\mathcal P^\star}(N)-V^{\mathcal P}(N)
 =N(N-1)\int_0^1t^{N-2}
 \bigl(A^{\mathcal P^\star}(t)-A^{\mathcal P}(t)\bigr)\,dt
 \ge0,
\]
and for $N=1$, both expected true rewards are equal to $\E[Y^{\text{true}}]$. This proves the second inequality in \eqref{eq:pooling-optimal-every-budget}.

\emph{Step 4: Showing that $V^{\mathcal P^\star}$ is weakly increasing.}
We first show that the pooled quantile reward $g^{\mathcal P^\star}$ is weakly increasing. By Step 3, we know that $\int_u^1g^{\mathcal P^\star}(w)\,dw=A^{\mathcal P^\star}(u)=A_{\mathrm{conc}}(u)$ for every $u$. This means that
\begin{equation}\label{eq:pooled-quantile-reward}
 g^{\mathcal P^\star}(u)=-A_{\mathrm{conc}}'(u)\qquad\text{for almost every }u\in[0,1].
\end{equation}
Since $A_{\mathrm{conc}}$ is concave, the right-hand side is weakly increasing in $u$. The conditional expectation $g^{\mathcal P^\star}$ is only defined up to measure-zero sets, so we can take it to be weakly increasing and bounded by $L$ on all of $[0,1]$.

We next express the best-of-$N$ curve in terms of $g^{\mathcal P^\star}$. Let $U_1,\ldots,U_N$ be the pooled proxy quantiles of the $N$ candidates, which are i.i.d.\ draws from $\mathrm{Unif}[0,1]$. Pooling on $\mathcal P^\star$ selects the candidate with the largest pooled proxy quantile. We obtain that for every $N\ge1$:
\begin{equation}\label{eq:pooled-maximum}
 V^{\mathcal P^\star}(N)
 =\E\left[g^{\mathcal P^\star}\left(\max_{i\in[N]}U_i\right)\right].
\end{equation}

Finally, adding another candidate weakly increases the largest pooled proxy quantile. Formally, let $U_{N+1}\sim\mathrm{Unif}[0,1]$ be independent of $U_1,\ldots,U_N$. Since $g^{\mathcal P^\star}$ is weakly increasing, we obtain that:
\[
 V^{\mathcal P^\star}(N+1)
 =\E\left[g^{\mathcal P^\star}\left(\max_{i\in[N+1]}U_i\right)\right]
 \ge\E\left[g^{\mathcal P^\star}\left(\max_{i\in[N]}U_i\right)\right]
 =V^{\mathcal P^\star}(N).
\]
This proves the first inequality in \eqref{eq:pooling-optimal-every-budget}, as desired.
\end{proof}

\subsection{Useful lemmas for \texorpdfstring{\Cref{thm:optimal-pooling}}{Theorem~\ref{thm:optimal-pooling}}}\label{app:pooling-lemmas}

The first lemma expresses the best-of-$N$ curve as a weighted integral of the tail reward. We use it in Step 1 of the proof of \Cref{thm:optimal-pooling}.
\begin{lemma}[Tail reward identities]\label{lem:tail-identities}
For every instance with $\E|Y^{\text{true}}|<\infty$,
\[
 V(N)=N(N-1)\int_0^1t^{N-2}A(t)\,dt\quad(N\ge2),
 \qquad V(1)=A(0). %
\]
\end{lemma}

\begin{proof}
For $N=1$, we have $V(1)=\E[Y^{\text{true}}]=A(0)$. Let $N\ge2$. A candidate with proxy quantile $U$ wins exactly when the other $N-1$ quantiles fall below $U$, which occurs with probability $U^{N-1}$. By symmetry over the $N$ candidates,
\[
 V(N)=N\,\E[Y^{\text{true}} U^{N-1}].
\]
Writing $U^{N-1}=(N-1)\int_0^1t^{N-2}\mathbf{1}\{U>t\}\,dt$ and exchanging the expectation and integral gives
\begin{align*}
 V(N)
 &=N(N-1)\int_0^1t^{N-2}
   \E[Y^{\text{true}}\mathbf{1}\{U>t\}]\,dt\\
 &=N(N-1)\int_0^1t^{N-2}A(t)\,dt.
\end{align*}
The exchange is justified by Fubini's theorem since $\E|Y^{\text{true}}|<\infty$ and $t^{N-2}\le1$.

\end{proof}

The second lemma shows how pooling changes the tail reward: each interval in $\mathcal P$ replaces a portion of $A$ by a chord. The intuition is that uniform tie-breaking spreads the total true reward of the candidates in an interval evenly over the quantile interval that it spans.

\begin{lemma}[Effect of pooling on the tail reward]\label{lem:pooling-chord}
Let $\mathcal P$ be an interval collection.
\begin{enumerate}
\item If $u\in[0,1]$ is not in a quantile interval spanned by an interval in $\mathcal P$, then $A^{\mathcal P}(u)=A(u)$.
\item If an interval $I\in\mathcal P$ with $\Pr[Y^{\text{proxy}}\in I]>0$ spans the quantile interval $(a,b)$, then for every $a\le u\le b$:
\begin{equation}\label{eq:pooling-chord}
 A^{\mathcal P}(u)=\frac{b-u}{b-a}A(a)+\frac{u-a}{b-a}A(b).
\end{equation}
\end{enumerate}
\end{lemma}
\begin{proof}[Proof of \Cref{lem:pooling-chord}]
We couple $U$ and $U^{\mathcal P}$ by using the same uniform random variable to break ties before and after pooling. If $Y^{\text{proxy}}$ lies outside the pooled intervals, then $U^{\mathcal P}=U$ since pooling preserves its order relative to all other proxy rewards. If $Y^{\text{proxy}}$ lies in an interval $I$ spanning $(a,b)$, then both quantiles lie in $[a,b]$ since the probability of a proxy reward below $I$ is $a$ and the probability of one in $I$ is $b-a$.\footnote{We can ignore intervals of probability zero since singletons have no effect and there are at most countably many disjoint intervals of positive length.} Thus for any $u$ outside the spanned quantile intervals, the events $\{U>u\}$ and $\{U^{\mathcal P}>u\}$ agree almost surely, so $A^{\mathcal P}(u)=A(u)$. In particular, $A^{\mathcal P}$ agrees with $A$ at both endpoints of each spanned interval $(a,b)$.

Conditional on $Y^{\text{proxy}}\in I$, the pooled quantile $U^{\mathcal P}$ is uniform on $[a,b]$ independently of $Y^{\text{true}}$, so $g^{\mathcal P}(w)=\E[Y^{\text{true}}\mid Y^{\text{proxy}}\in I]$ for almost every $w\in(a,b)$. Hence $A^{\mathcal P}(u)=\int_u^1g^{\mathcal P}(w)\,dw$ is affine on $[a,b]$. Since it agrees with $A$ at both endpoints, for every $u\in[a,b]$ we have
\[
 A^{\mathcal P}(u)=\frac{b-u}{b-a}A(a)+\frac{u-a}{b-a}A(b).
\]
\end{proof}

The third lemma describes the least concave majorant of the tail reward. We use it in Step 3 of the proof of \Cref{thm:optimal-pooling}.

\begin{lemma}[Least concave majorant of the tail reward]\label{lem:majorant-chord}
The function $A_{\mathrm{conc}}$ is continuous on $[0,1]$ and agrees with $A$ at $0$ and $1$. Moreover, on each maximal open interval $(a,b)$ where $A_{\mathrm{conc}}>A$, it coincides with the chord of $A$ joining $(a,A(a))$ and $(b,A(b))$.
\end{lemma}
\begin{proof}[Proof of \Cref{lem:majorant-chord}]
Since $|Y^{\text{true}}|\le L$, the tail reward $A$ is $L$-Lipschitz. Thus $A(0)+Lu$ and $A(1)+L(1-u)$ are affine majorants of $A$, so
\[
 A(u)\le A_{\mathrm{conc}}(u)\le \min\{A(0)+Lu,A(1)+L(1-u)\}.
\]
At each endpoint, both bounds agree with $A$ and are continuous, so $A_{\mathrm{conc}}$ agrees with $A$ and is continuous there. On $(0,1)$, $A_{\mathrm{conc}}$ is continuous because it is finite and concave.

Let $(a,b)$ be a maximal open interval on which $A_{\mathrm{conc}}>A$, and let $\ell$ be the affine function joining $(a,A(a))$ and $(b,A(b))$. By continuity and maximality, $A_{\mathrm{conc}}$ agrees with $\ell$ at $a$ and $b$. Thus by concavity, $A_{\mathrm{conc}}\ge\ell$ on $[a,b]$ and $A_{\mathrm{conc}}\le\ell$ elsewhere.

Let $m=\max_{u\in[0,1]}(A(u)-\ell(u))$. Since $\ell+m$ is an affine majorant of $A$, we have $A\le A_{\mathrm{conc}}\le\ell+m$, with equality throughout at any maximizer $x$. Thus $x$ lies outside $(a,b)$, so $m=A_{\mathrm{conc}}(x)-\ell(x)\le0$. It follows that $A_{\mathrm{conc}}=\ell$ on $[a,b]$.
\end{proof}

The fourth lemma shows that the collection $\mathcal P^\star$ of intervals defined in \eqref{eq:optimal-pools} is a valid interval collection that attains the upper bound \eqref{eq:tail-upper-bound}. We use it in Step 3 of the proof of \Cref{thm:optimal-pooling}.

\begin{lemma}[Structure of optimal pooling]
\label{lem:pooling-structure}
For each maximal open interval $(a,b)$ on which $A_{\mathrm{conc}}>A$, let
\[
 I_{a,b}:=\{y:\ a\le F_-(y)<b,\ F(y)\le b\}.
\]
Let $\mathcal P^\star$ be the collection of these sets. The collection $\mathcal P^\star$ consists of pairwise disjoint intervals of proxy rewards, and each interval $I_{a,b}\in\mathcal P^\star$ spans the quantile interval $(a,b)$. Moreover, $A^{\mathcal P^\star}(u)=A_{\mathrm{conc}}(u)$ for every $u\in[0,1]$.
\end{lemma}
\begin{proof}[Proof of \Cref{lem:pooling-structure}]
Each $I_{a,b}$ is an interval since $F_-$ and $F$ are nondecreasing. These intervals are pairwise disjoint since $y\in I_{a,b}$ requires $F_-(y)\in[a,b)$, and the intervals $[a,b)$ are pairwise disjoint. Thus $\mathcal P^\star$ is a valid interval collection.

By continuity, the set of quantiles where $A_{\mathrm{conc}}>A$ is open. On each of its maximal intervals $(a,b)$, $A_{\mathrm{conc}}$ coincides with the chord of $A$ and agrees with $A$ at both endpoints (\Cref{lem:majorant-chord}). Thus, by \Cref{lem:pooling-chord}, to show that $A^{\mathcal P^\star}=A_{\mathrm{conc}}$, it suffices to show that each interval $I_{a,b}$ of proxy rewards corresponds exactly to the quantile interval $(a,b)$ in the sense that
\[
 \{Y^{\text{proxy}}\in I_{a,b}\}=\{a<U<b\}\qquad\text{almost surely}.
\]

By construction, $I_{a,b}$ includes only proxy rewards $y$ whose entire quantile range $[F_-(y),F(y)]$ lies in $[a,b]$. The only potential obstacle is that candidates with the same proxy reward $y$ could have quantiles both inside and outside $(a,b)$. In this case, $I_{a,b}$ would exclude all candidates with proxy reward $y$, including those whose quantiles lie in $(a,b)$. We show that this cannot happen. Assume for the sake of contradiction that candidates with the same proxy reward $y$ have positive probability of receiving quantiles both inside and outside $(a,b)$. Then $F_-(y)<e<F(y)$ for some $e\in\{a,b\}$. Uniform tie-breaking makes $g$ constant almost everywhere on $(F_-(y),F(y))$, so $A$ is affine there. Thus $A_{\mathrm{conc}}-A$ is nonnegative and concave on this interval and vanishes at the interior point $e$. It must therefore vanish throughout the interval, contradicting $A_{\mathrm{conc}}>A$ on $(a,b)$. This proves the desired statement.
\end{proof}

\subsection{Optimality among score-monotone selection rules}
\label{app:score-monotone}

\Cref{thm:optimal-pooling} shows that pooling with $\mathcal P^\star$ is optimal among all interval collections. In this appendix, we show that it is also optimal within a broader class of selection rules, which we call score-monotone. We define this class for each budget $N\ge1$ separately.

\begin{definition}[Score-monotone selection rule]
\label{def:score-monotone}
Fix a budget $N\ge1$. A \emph{selection rule} is a measurable mapping $\pi^N:\mathbb{R}^N\rightarrow\Delta(N)$ from vectors $\mathbf y^{\text{proxy}}\in\mathbb{R}^N$ of the $N$ observed proxy rewards to probability distributions over the $N$ candidates. For $i\in[N]$, let $\pi^N_i(y^{\text{proxy}}_i;\mathbf y^{\text{proxy}}_{-i})$ denote the probability of selecting candidate $i$. We say that $\pi^N$ is \emph{score-monotone} if, for every $i\in[N]$, the expected selection probability $\E[\pi^N_i(y^{\text{proxy}}_i;\mathbf Y^{\text{proxy}}_{-i})]$ is nondecreasing in the proxy reward $y^{\text{proxy}}_i$, where the expectation is over the proxy rewards $\mathbf Y^{\text{proxy}}_{-i}$ of the other candidates.
\end{definition}

Let $V^{\pi^N}(N)$ denote the expected true reward at budget $N$ under $\pi^N$. Best-of-$N$, pooling with any interval collection, soft best-of-$N$ with a nonnegative inverse temperature, and uniform selection are all score-monotone. The following result shows that, at every budget $N$, pooling with $\mathcal P^\star$ is at least as good as every score-monotone selection rule.

\begin{proposition}[Optimality among score-monotone rules]
\label{prop:score-monotone}
Suppose that the true reward $Y^{\text{true}}$ is bounded. There exists an interval collection $\mathcal P^\star$ which satisfies \eqref{eq:pooling-optimal-every-budget} and also satisfies \[
 V^{\mathcal P^\star}(N) \ge V^{\pi^N}(N)
\]
for any budget $N$ and any score-monotone selection rule $\pi^N$.
\end{proposition}

\emph{Connection to ironing.} This result follows from a connection to ironing in auction design \citep{myerson1981optimal}.\footnote{There is also a connection to isotonic regression: $g^{\mathcal P^\star}$ is the nondecreasing function closest to $g$ in mean squared error \citep{barlow1972statistical}.} In a single-item auction, the seller maximizes the winner's expected virtual value, subject to the interim allocation rule (i.e., each bidder's probability of winning given their value) being monotone. The optimal auction \emph{irons} nonmonotone virtual values, averaging them over intervals to restore monotonicity. Our problem has the same structure: proxy rewards correspond to the bidders' values, selection probabilities correspond to the interim allocation probabilities, and $g$ corresponds to the virtual value function. Optimal pooling is then exactly ironing, with $g^{\mathcal P^\star}$ as the ironed virtual value.

For further intuition, we give a self-contained proof that does not rely on the ironing results from auction design. The proof follows the same structure as the proof of \Cref{thm:optimal-pooling}. We first show that the expected true reward of a score-monotone selection rule is a nonnegatively weighted integral of the tail reward $A$. This is the only place where we use that the rule is score-monotone. We then replace $A$ by its least concave majorant $A_{\mathrm{conc}}$, which can only increase this integral. Finally, we show that pooling with $\mathcal P^\star$ attains the resulting upper bound. In the proof of \Cref{thm:optimal-pooling}, the weights are fixed and pooling changes the tail reward curve. Here, the tail reward curve is fixed and the selection rule changes the weights.

\begin{proof}[Proof of \Cref{prop:score-monotone}]
    Let $\mathcal P^\star$ be the interval collection constructed in the proof of \Cref{thm:optimal-pooling}, so that \eqref{eq:pooling-optimal-every-budget} holds. Fix a budget $N\ge1$ and a score-monotone selection rule $\pi^N$.

    \emph{Connection between tail reward and expected true reward.}
    We first show that, as with best-of-$N$, the expected true reward under any score-monotone selection rule can be expressed as a nonnegatively weighted integral of the tail reward curve.

    Let $Q(u)=\inf\{y:F(y)\ge u\}$ for $0<u<1$, so that $Y_i^{\text{proxy}}=Q(U_i)$ almost surely. For each $i\in[N]$, let
    \[
     q_i(u)=\E\bigl[\pi_i^N(Q(u);\mathbf Y^{\text{proxy}}_{-i})\bigr]
    \]
    denote the probability of selecting candidate $i$ conditional on its proxy quantile being $u$. By independence of the candidates and uniformity of $U_i$ on $[0,1]$, conditioning on each candidate's proxy quantile gives
    \begin{equation}\label{eq:rule-value}
     V^{\pi^N}(N)
     =\sum_{i=1}^N\E\bigl[\pi_i^N(Y_i^{\text{proxy}};\mathbf Y^{\text{proxy}}_{-i})
     Y_i^{\text{true}}\bigr]
     =\sum_{i=1}^N\int_0^1q_i(u)g(u)\,du.
    \end{equation}

    Score-monotonicity allows us to express each $q_i$ as a mixture of threshold rules. Since $\pi^N$ is score-monotone and $Q$ is nondecreasing, $q_i$ is nondecreasing. Thus, for every $z\in[0,1]$, the set $\{u:q_i(u)>z\}$ is an upper interval with threshold $t_{i,z}=\inf\{u:q_i(u)>z\}$, where we set $t_{i,z}=1$ if the set is empty. Writing
    $q_i(u)=\int_0^1\mathbf 1\{q_i(u)>z\}\,dz$ and using boundedness of $g$,
    \begin{equation}\label{eq:rule-value-tail}
    \begin{aligned}
     \int_0^1q_i(u)g(u)\,du
     &=\int_0^1\int_0^1
       \mathbf 1\{q_i(u)>z\}g(u)\,du\,dz\\
     &=\int_0^1\int_{t_{i,z}}^1g(u)\,du\,dz
     =\int_0^1 A(t_{i,z})\,dz.
    \end{aligned}
    \end{equation}
    Combining \eqref{eq:rule-value} and \eqref{eq:rule-value-tail}, we obtain
    \[
     V^{\pi^N}(N)=\sum_{i=1}^N\int_0^1 A(t_{i,z})\,dz.
    \]
    Thus, the selection rule determines the thresholds at which the tail reward is evaluated, while each evaluation enters with nonnegative weight.

    \emph{Upper bound from the least concave majorant.}
    The representation above allows us to upper bound the expected true reward of every score-monotone selection rule using the same least concave majorant as in \Cref{thm:optimal-pooling}. Recall from \Cref{lem:pooling-structure} and Steps~3 and~4 of the proof of \Cref{thm:optimal-pooling} that $g^{\mathcal P^\star}$ is weakly increasing and
    \[
     A(t)\le A_{\mathrm{conc}}(t)
     =\int_t^1g^{\mathcal P^\star}(u)\,du
     \qquad\text{for every }t\in[0,1].
    \]
    Applying this bound at each threshold and then reversing the argument in \eqref{eq:rule-value-tail} with $g^{\mathcal P^\star}$ in place of $g$, we obtain
    \begin{equation}\label{eq:ironing-inequality}
    \begin{aligned}
     \int_0^1q_i(u)g(u)\,du
     &=\int_0^1 A(t_{i,z})\,dz\\
     &\le\int_0^1 A_{\mathrm{conc}}(t_{i,z})\,dz\\
     &=\int_0^1q_i(u)g^{\mathcal P^\star}(u)\,du.
    \end{aligned}
    \end{equation}
    In other words, replacing $g$ by $g^{\mathcal P^\star}$ while holding the selection probabilities fixed can only increase the expected true reward under any score-monotone selection rule.

    \emph{Pooling with $\mathcal P^\star$ attains the upper bound.}
    It remains to show that no selection rule can achieve a higher expected reward under $g^{\mathcal P^\star}$ than that achieved by pooling with $\mathcal P^\star$ under the original true reward. Summing \eqref{eq:ironing-inequality} over $i$ and using \eqref{eq:rule-value}, we obtain
    \begin{align}
     V^{\pi^N}(N)
     &\le\sum_{i=1}^N\int_0^1q_i(u)g^{\mathcal P^\star}(u)\,du
     \notag\\
     &=\E\left[\sum_{i=1}^N
     \pi_i^N(Y_i^{\text{proxy}};\mathbf Y^{\text{proxy}}_{-i})
     g^{\mathcal P^\star}(U_i)\right]
     \notag\\
     &\le\E\left[\max_{i\in[N]}g^{\mathcal P^\star}(U_i)\right]
     \notag\\
     &=\E\left[g^{\mathcal P^\star}
     \left(\max_{i\in[N]}U_i\right)\right]
     =V^{\mathcal P^\star}(N).
     \label{eq:ironed-maximum}
    \end{align}
    The second inequality follows because the selection probabilities are nonnegative and sum to one, and hence holds for any selection rule. The last two equalities follow from the monotonicity of $g^{\mathcal P^\star}$ and \eqref{eq:pooled-maximum}, respectively, since the original and pooled proxy quantiles have the same joint distribution.
\end{proof}

\section{Proofs for \texorpdfstring{\Cref{sec:selection-limits}}{ensembling, soft selection, and budget truncation}}\label{app:selection}
We prove each proposition in this section by constructing an instance defined by the domain set, distribution over the domain, true and proxy reward functions.

\subsection{Proxy ensembles}\label{app:ensemble-proof}

We prove \Cref{prop:ensemble-turn} as a direct consequence of a lemma for a broader class of ensembling rules. We first define this class and state the lemma. We then show that \Cref{prop:ensemble-turn} follows directly, and that the same holds for the minimum and the maximum of the two proxy rewards (\Cref{prop:ensemble-minmax}). Finally, we prove the lemma.

\begin{definition}[Rules that are sensitive to both proxies]\label{def:overtaking}
An ensembling rule $\phi:\mathbb R^2\to\mathbb R$ is \emph{sensitive to both proxies} if raising either proxy reward from below the other proxy reward to above it strictly raises the combined proxy reward: that is, for all $r<s<t$,
\[
 \phi(s,r)<\phi(s,t)
 \qquad\text{and}\qquad
 \phi(r,s)<\phi(t,s).
\]
\end{definition}

\noindent In the first inequality, the second proxy reward is raised from $r$ to $t$ and overtakes the first proxy reward $s$. In the second inequality, the first proxy reward is raised from $r$ to $t$ and overtakes the second proxy reward $s$. This class includes the rules that are strictly increasing in each coordinate, the minimum and the maximum, as we show in the proofs of \Cref{prop:ensemble-turn} and \Cref{prop:ensemble-minmax} below. It excludes rules that ignore one of the proxies, such as $\phi(z_1,z_2)=z_1$, for which ensembling is best-of-$N$ under a single proxy.

\begin{lemma}[Failure of ensembling with rules that are sensitive to both proxies]\label{lem:ensemble-overtaking}
There exists a distribution $\mathcal D$ over $(X,Y^{\text{proxy},1},Y^{\text{proxy},2},Y^{\text{true}})$ with true reward $Y^{\text{true}}\in[0,1]$ such that the following two properties hold:
\begin{enumerate}[label=(\alph*)]
    \item \emph{(Individual proxy rewards.)} For each $k\in\{1,2\}$, the best-of-$N$ curve $V^{k}$ under the proxy reward $Y^{\text{proxy},k}$ is strictly increasing.
    \item \emph{(Ensembled proxy reward.)} For every rule schedule $\Phi=(\phi_N)_{N\ge1}$ in which each rule $\phi_N$ is sensitive to both proxies (\Cref{def:overtaking}), the curve $V^{\mathrm{ens}}_{\Phi}$ is not nondecreasing (\Cref{def:monotone-nontrivial}(a)).
\end{enumerate}
\end{lemma}

We prove \Cref{lem:ensemble-overtaking} at the end of this section. But first, we show that \Cref{prop:ensemble-turn} and \Cref{prop:ensemble-minmax} follow directly from \Cref{lem:ensemble-overtaking} with the same instance. We start with proving \Cref{prop:ensemble-turn} that shows a failure of monotonicity for a schedule of ensembling rules that strictly increases in each coordinate.

\begin{proof}[Proof of \Cref{prop:ensemble-turn}]
We show that every rule that is strictly increasing in each coordinate is sensitive to both proxies (\Cref{def:overtaking}). Each of the two inequalities of \Cref{def:overtaking} raises one proxy reward and keeps the other fixed, so both hold for such a rule. The proposition therefore follows directly from \Cref{lem:ensemble-overtaking}, with the same distribution.
\end{proof}

The same distribution leads to a failure of monotonicity for the minimum and the maximum of the two proxy rewards, which are weakly but not strictly increasing in each coordinate.

\begin{proposition}[Failure of ensembling with the minimum and the maximum]\label{prop:ensemble-minmax}
There exists a distribution $\mathcal D$ over
$(X,Y^{\text{proxy},1},Y^{\text{proxy},2},Y^{\text{true}})$ with true reward $Y^{\text{true}}\in[0,1]$ such that the
following two properties hold:
\begin{enumerate}[label=(\alph*)]
    \item \emph{(Individual proxy rewards.)} For each $k\in\{1,2\}$, the best-of-$N$ curve $V^{k}$ under the proxy reward $Y^{\text{proxy},k}$ is strictly increasing: that is, $V^{k}(N_1)<V^{k}(N_2)$ for all $1\le N_1<N_2<\infty$.
    \item \emph{(Ensembled proxy reward.)} For every rule schedule $\Phi=(\phi_N)_{N\ge1}$ in which each rule $\phi_N:\mathbb R^2\to\mathbb R$ is either the minimum or the maximum, the curve $V^{\mathrm{ens}}_{\Phi}$ of best-of-$N$ under the ensembled proxy reward $\phi_N(Y^{\text{proxy},1},Y^{\text{proxy},2})$ is not nondecreasing (\Cref{def:monotone-nontrivial}(a)): that is, there exist $1\le N_1<N_2<\infty$ such that $V^{\mathrm{ens}}_{\Phi}(N_1)>V^{\mathrm{ens}}_{\Phi}(N_2)$.
\end{enumerate}
\end{proposition}
\begin{proof}[Proof of \Cref{prop:ensemble-minmax}]
We show that the minimum and the maximum are sensitive to both proxies (\Cref{def:overtaking}). Let $r<s<t$. For the minimum, $\phi(z_1,z_2)=\min(z_1,z_2)$, we know that $\phi(s,r)=\phi(r,s)=r$ and $\phi(s,t)=\phi(t,s)=s$, so both inequalities of \Cref{def:overtaking} read $r<s$. For the maximum, $\phi(z_1,z_2)=\max(z_1,z_2)$, we know that $\phi(s,r)=\phi(r,s)=s$ and $\phi(s,t)=\phi(t,s)=t$, so both inequalities read $s<t$. The proposition therefore follows directly from \Cref{lem:ensemble-overtaking}, with the same distribution as in \Cref{prop:ensemble-turn}.
\end{proof}

To complete the proofs in this section, we now prove \Cref{lem:ensemble-overtaking}.

\begin{proof}[Proof of \Cref{lem:ensemble-overtaking}]
We first provide details of the construction for the proof. This construction has one true reward function and two proxy reward functions. We show that both individual proxies have strictly increasing best-of-$N$ curves. Then we show that any schedule of ensembling rules that are sensitive to both proxies has a best-of-$N$ curve that is not nondecreasing.

\emph{Construction.} Fix any $0\le\delta<1$ and let $\varepsilon=(1-\delta)/3$. Let $N_1$ be an integer with $(1-\varepsilon/2)^{N_1}\le\varepsilon/2$ and $N_1\ge2$. Consider the following instance. A candidate has one of three types, with probabilities, true rewards and proxy rewards given in the following table:
\[
\begin{array}{c|ccc}
 \text{type} & a & b & c\\\hline
 \text{probability} & p_a=1-p_b-p_c & p_b=\varepsilon/2 & p_c=\varepsilon/(2N_1)\\
 \text{true reward }Y^{\text{true}} & 0 & 1 & \varepsilon\\
 (Y^{\text{proxy},1},Y^{\text{proxy},2}) & (1,0) & (1,2) & (3,2)
\end{array}
\]
All true rewards lie in $[0,1]$, and $p_c\le\varepsilon/4$, so the probabilities are positive. The budget $N_1$ is large enough that $N_1$ candidates contain a candidate of type $b$ with probability at least $1-\varepsilon/2$, and type $c$ is rare enough that they contain a candidate of type $c$ with probability at most $\varepsilon/2$. For example, $\delta=0.4$ gives $\varepsilon=0.2$, and taking the smallest such budget $N_1=22$ gives $p_b=0.1$ and $p_c=1/220$, which is the instance shown in \Cref{fig:intervention-failures}(a,d).

The proxy rewards are chosen so that each step from one type to the next raises one proxy reward from below the other proxy reward to above it, as in \Cref{def:overtaking}. From type $a$ to type $b$, the second proxy reward is raised from $0$ to $2$ and overtakes the first proxy reward $1$. From type $b$ to type $c$, the first proxy reward is raised from $1$ to $3$ and overtakes the second proxy reward $2$.

\emph{Monotonicity of best-of-$N$ curves of individual proxies.} The first proxy ties $a$ with $b$ and ranks $c$ above both. Best-of-$N$ returns true reward $\varepsilon$ if some candidate has type $c$, and otherwise a uniformly random candidate, with mean true reward $m_{ab}=p_b/(p_a+p_b)$. This means that its expected true reward is $V^{1}(N)=\varepsilon-(\varepsilon-m_{ab})(1-p_c)^N$. This is strictly increasing because $m_{ab}=(\varepsilon/2)/(1-p_c)<\varepsilon$. The second proxy ranks $a$ below $b$ and $c$, which are tied. Best-of-$N$ returns true reward $0$ if all candidates have type $a$, and otherwise a uniformly random candidate among those of type $b$ or $c$, with mean true reward $m_{bc}=(p_b+\varepsilon p_c)/(p_b+p_c)$. This means that its expected true reward is $V^{2}(N)=m_{bc}\,(1-p_a^N)$. This is strictly increasing because $m_{bc}>0$.

\emph{Nonmonotonicity of best-of-$N$ curve of ensembled proxy reward.} Let $\Phi=(\phi_N)_{N\ge1}$ be a rule schedule in which each rule is sensitive to both proxies. We show that the curve $V^{\mathrm{ens}}_\Phi$ decreases by more than $\delta$ between $N_1$ and a larger budget. Let $N\ge1$. Since $\phi_N$ is sensitive to both proxies, each of the two steps in the construction strictly raises the combined proxy reward. The step from type $a$ to type $b$ is the first inequality of \Cref{def:overtaking} with $(r,s,t)=(0,1,2)$, and the step from type $b$ to type $c$ is the second inequality of \Cref{def:overtaking} with $(r,s,t)=(1,2,3)$. We obtain that $\phi_N(1,0)<\phi_N(1,2)<\phi_N(3,2)$.

This means that the rule $\phi_N$ ranks $a<b<c$. The selected candidate has true reward $0$ if all candidates have type $a$, true reward $\varepsilon$ if some candidate has type $c$, and true reward $1$ otherwise. This means that:
\[
 V^{\mathrm{ens}}_\Phi(N)=\varepsilon+(1-\varepsilon)(1-p_c)^N-p_a^N\qquad\text{for every }N\ge1 .
\]
In particular, the curve $V^{\mathrm{ens}}_\Phi$ is the same for every such schedule $\Phi$. At $N=N_1$, the bound $p_a\le1-\varepsilon/2$ gives $p_a^{N_1}\le\varepsilon/2$, and $1-(1-p_c)^{N_1}\le N_1p_c=\varepsilon/2$, so $V^{\mathrm{ens}}_\Phi(N_1)\ge1-\varepsilon$. The right side of the display tends to $\varepsilon$ as $N\to\infty$, so we can choose $N_2>N_1$ with $V^{\mathrm{ens}}_\Phi(N_2)<2\varepsilon$. Putting this together, we obtain that:
\[
 V^{\mathrm{ens}}_\Phi(N_1)-V^{\mathrm{ens}}_\Phi(N_2)>1-3\varepsilon=\delta\ge0 .
\]
This means that $V^{\mathrm{ens}}_\Phi(N_1)>V^{\mathrm{ens}}_\Phi(N_2)$ with $N_1<N_2$, so the curve is not nondecreasing.
\end{proof}

\subsection{Soft best-of-$N$}\label{app:sbon-proof}
\begin{proof}[Proof of \Cref{prop:sbon-oracle-turn}]

We first describe the construction used in the proof. We then show that best-of-$N$ is better than uniform selection at some budget, so the instance meets the premise of \Cref{def:monotone-nontrivial}(b). Next, we show that the maximum gain of soft best-of-$N$ over uniform selection vanishes as the budget grows. Finally, we combine these two facts. A schedule that makes nontrivial use of the proxy reward must be better than uniform selection at some budget, and it is no better than uniform selection in the limit of large budgets, so its curve must decrease at some point.

\emph{Construction.} Consider the instance where the proxy reward $Y^{\text{proxy}}$ takes the values $0,1,2$ with probabilities
\[
 p_0=\frac{9}{10},\qquad p_1=\frac1{20},\qquad p_2=\frac1{20},
\]
and the true reward is a function of the proxy reward: $Y^{\text{true}}=1/3$ when $Y^{\text{proxy}}=0$, $Y^{\text{true}}=1$ when $Y^{\text{proxy}}=1$, and $Y^{\text{true}}=0$ when $Y^{\text{proxy}}=2$. Uniform selection has expected true reward
\[
 \mu=V(1)=\frac{p_0}3+p_1=\frac7{20}.
\]

Let $K_i$ count the candidates with proxy reward $i$ among $N$, for $i=0,1,2$, and write $x=e^{\lambda}\ge1$. For $\lambda<\infty$, the conditional expected true reward of the candidate selected by soft best-of-$N$ is
\begin{equation}\label{eq:soft-three-level}
 \frac{K_0/3+K_1\,x}{K_0+K_1\,x+K_2\,x^2},
\end{equation}
and $V^{\mathrm{soft}}(N,\lambda)$ is the expectation of this ratio. Let $H(N)=\sup_{\lambda\in[0,\infty]}V^{\mathrm{soft}}(N,\lambda)$, so that $V^{\mathrm{soft}}_{\boldsymbol\lambda}(N)\le H(N)$ for every temperature schedule $\boldsymbol\lambda$ and every $N$.

\emph{Best-of-$N$ is better than uniform selection at some budget.} We can show that directly performing best-of-$N$ using the proxy beats random selection on some budget. This means that satisfying the requirement \Cref{def:monotone-nontrivial}(b) requires soft best-of-$N$ to also beat random selection at some budget.  Ordinary best-of-$N$ selects a candidate with true reward $1/3$ when $K_1=K_2=0$, and a candidate with true reward $1$ when $K_2=0$ and $K_1\ge1$. Otherwise it selects a candidate with true reward $0$. This means that $V(N)=\tfrac13\,p_0^N+(p_0+p_1)^N-p_0^N$. At $N=2$, this gives
\[
 V(2)=\frac13\cdot\frac{81}{100}+\frac{361}{400}-\frac{81}{100}=\frac{29}{80}>\frac{28}{80}=V(1).
\]
This means that $\sup_{N\ge1}V(N)>V(1)$.

\emph{The optimal gain over uniform selection vanishes as $N\to\infty$.} We show that $\limsup_{N\to\infty}H(N)\le\mu$. We first show the corresponding bound with the counts $K_i$ replaced by the probabilities $p_i$, that is, for every $x\ge1$:
\begin{equation}\label{eq:soft-population}
 \frac{p_0/3+p_1\,x}{p_0+p_1\,x+p_2\,x^2}\le\mu .
\end{equation}
This is equivalent to $q(x)\ge0$, where $q(x)=\mu\,(p_0+p_1\,x+p_2\,x^2)-p_0/3-p_1\,x$. We know that $q(1)=\mu-\mu=0$, and for every $x\ge1$ it holds that:
\[
 q'(x)=2\mu\,p_2\,x-(1-\mu)\,p_1=\frac{7x}{200}-\frac{13}{400}\ge\frac1{400}>0 .
\]
This means that $q(x)\ge0$ for every $x\ge1$, which proves \eqref{eq:soft-population}.

We now transfer this bound to the counts. Fix $0<\eta<1$, and let $E_N$ be the event that $(1-\eta)\,p_iN\le K_i\le(1+\eta)\,p_iN$ for each $i\in\{0,1,2\}$. On the event $E_N$, for every $\lambda<\infty$, the ratio \eqref{eq:soft-three-level} is at most
\[
 \frac{(1+\eta)\bigl(p_0/3+p_1\,x\bigr)}{(1-\eta)\bigl(p_0+p_1\,x+p_2\,x^2\bigr)}\le\frac{1+\eta}{1-\eta}\,\mu ,
\]
where the inequality uses \eqref{eq:soft-population}. At $\lambda=\infty$, on the event $E_N$ we know that $K_2\ge1$, so the selected candidate has proxy reward $2$ and true reward $0$. Since the true reward is at most $1$, this means that for every $\lambda\in[0,\infty]$:
\[
 V^{\mathrm{soft}}(N,\lambda)\le\frac{1+\eta}{1-\eta}\,\mu+\Pr(E_N^c).
\]
The right side does not depend on $\lambda$, so it is also an upper bound on $H(N)$. By the law of large numbers, $\Pr(E_N^c)\to0$ as $N\to\infty$, so $\limsup_{N\to\infty}H(N)\le\frac{1+\eta}{1-\eta}\,\mu$. Since this holds for every $0<\eta<1$, we obtain that $\limsup_{N\to\infty}H(N)\le\mu$. Since $\lambda=0$ recovers uniform selection, we also have $H(N)\ge\mu$ for every $N$, and hence $H(N)\to\mu$.

\emph{No temperature schedule satisfies both requirements.} Let $\boldsymbol\lambda$ be a temperature schedule that makes nontrivial use of the proxy reward. Since $\sup_{N\ge1}V(N)>V(1)$, there is a budget $N_0$ with $V^{\mathrm{soft}}_{\boldsymbol\lambda}(N_0)>V(1)=\mu$.
Since $H(N)\to\mu$, there is a budget $N_1>N_0$ with $H(N_1)<V^{\mathrm{soft}}_{\boldsymbol\lambda}(N_0)$. This means that $V^{\mathrm{soft}}_{\boldsymbol\lambda}(N_1)\le H(N_1)<V^{\mathrm{soft}}_{\boldsymbol\lambda}(N_0)$.
Hence the curve $V^{\mathrm{soft}}_{\boldsymbol\lambda}$ decreases between $N_0$ and $N_1$, violating \Cref{def:monotone-nontrivial}(a).
\end{proof}

\subsection{Budget truncation}\label{app:truncation-proof}
\begin{proof}[Proof of \Cref{prop:early-stopping}]
We construct an instance where the best-of-$N$ curve first falls and then rises to a higher value than at $N=1$. We then show that this property means monotonicity (\Cref{def:monotone-nontrivial}(a)) requires a truncation budget of $M=1$. However, this violates nontrivial use of the proxy (\Cref{def:monotone-nontrivial}(b)).

\emph{Construction.} Consider the instance where the proxy reward $Y^{\text{proxy}}$ takes the values $0,1,2$ with probabilities
\[
 p_0=\frac12,\qquad p_1=\frac25,\qquad p_2=\frac1{10} .
\]
The true reward is a function of the proxy reward: $Y^{\text{true}}=1/2$ when $Y^{\text{proxy}}=0$, $Y^{\text{true}}=0$ when $Y^{\text{proxy}}=1$, and $Y^{\text{true}}=1$ when $Y^{\text{proxy}}=2$. Best-of-$N$ selects a candidate with true reward $1$ if some candidate has proxy reward $2$, which has probability $1-(1-p_2)^N$. It selects a candidate with true reward $1/2$ if every candidate has proxy reward $0$, which has probability $p_0^N$. Otherwise it selects a candidate with true reward $0$. Hence
\[
 V(N)=\tfrac12\,p_0^N+1-(1-p_2)^N .
\]
We know that
\[
 V(1)=\frac14+\frac1{10}=\frac{70}{200},\qquad V(2)=\frac18+\frac{19}{100}=\frac{63}{200},
\]
so $V(2)<V(1)$. Moreover, $V(N)\to1$ as $N\to\infty$, so $\sup_{N\ge1}V(N)=1>V(1)$: best-of-$N$ is better than uniform selection at some budget.

\emph{No truncation budget satisfies both requirements.} Let $M$ be a truncation budget. If $M\ge2$, including $M=\infty$, then $V^{\mathrm{trunc}}_M(1)=V(1)$ and $V^{\mathrm{trunc}}_M(2)=V(2)<V(1)$, so the curve $V^{\mathrm{trunc}}_M$ is not nondecreasing. If $M=1$, then $V^{\mathrm{trunc}}_M(N)=V(1)$ for every $N\ge1$, so $\sup_{N\ge1}V^{\mathrm{trunc}}_M(N)=V(1)$, and budget truncation at $M$ does not make nontrivial use of the proxy reward. Thus, no truncation budget satisfies both requirements.
\end{proof}

\section{Additional Results for \texorpdfstring{\Cref{sec:interventions}}{Interventions}}\label{app:additional-interventions}

This appendix gives an additional result for \Cref{sec:selection-limits}.

\subsection{Budget truncation under stronger requirements}\label{app:truncation-fraction}

The proof of \Cref{prop:early-stopping} suggests that no truncation budget satisfies both requirements of \Cref{def:monotone-nontrivial} only when the best-of-$N$ curve first decreases and later rises above its initial value.
Specifically, on any instance where the best-of-$N$ curve initially increases, early stopping is nondecreasing and better than uniform selection, so it satisfies both requirements.

However, even when early stopping is better than
uniform selection, the improvement can be
arbitrarily small relative to the benefit of best-of-$N$.
In particular, for every $\alpha \in (0,1]$, there exists
an instance on which early stopping is better than uniform selection, yet no truncation budget yielding a nondecreasing scaling curve recovers an $\alpha$ fraction of this benefit. We formalize this stronger requirement below.
\begin{definition}[Recovering a fraction of the benefit]\label{def:alpha-recovery}
Let $0<\alpha\le1$. An intervention with scaling curve $V^{\mathrm{int}}$ \emph{recovers an $\alpha$ fraction of the benefit of best-of-$N$} if
\[
 \sup_{N\ge1}V^{\mathrm{int}}(N)-V(1)\ \ge\ \alpha\,\Bigl(\sup_{N\ge1}V(N)-V(1)\Bigr).
\]
\end{definition}
\noindent On instances where best-of-$N$ is better than uniform selection at some budget, this requirement implies that the intervention makes nontrivial use of the proxy reward, for every $0<\alpha\le1$. Optimal pooling satisfies this requirement for every $0<\alpha\le1$: taking $\mathcal P$ to be the empty interval collection in \Cref{thm:optimal-pooling} gives $V^{\mathcal P^\star}(N)\ge V(N)$ for every $N\ge1$, and thus $\sup_{N\ge1}V^{\mathcal P^\star}(N)\ge\sup_{N\ge1}V(N)$.

In contrast, budget truncation cannot guarantee both monotonicity and recovery of any fixed positive fraction of the benefit of best-of-$N$.

\begin{proposition}[Failure of budget truncation under the stronger requirement]
\label{prop:budget-truncation-recovery}
For every $0<\alpha\le1$, there exists a distribution $\mathcal D$ over $(X,Y^{\text{proxy}},Y^{\text{true}})$ with true reward $Y^{\text{true}}\in[0,1]$ such that $V(2)>V(1)$, yet no truncation budget $M$ both yields a nondecreasing scaling curve and recovers an $\alpha$ fraction of the benefit of best-of-$N$ (\Cref{def:alpha-recovery}).
\end{proposition}

\begin{proof}
We first bound the fraction of the benefit that budget truncation can recover while yielding a nondecreasing scaling curve. We then construct an instance on which this fraction is less than $\alpha$.

\emph{The largest fraction that budget truncation can recover.} Consider any instance where $Y^{\text{true}}$ is bounded and $\sup_{N\ge1}V(N)>V(1)$. Let $D_N=V(N+1)-V(N)$, and let
\[
 M^\star=\inf\{N\ge1:D_N<0\},\qquad
 \alpha_{\mathrm{trunc}}=\frac{\sup_{1\le N\le M^\star}V(N)-V(1)}{\sup_{N\ge1}V(N)-V(1)},
\]
where $\inf\varnothing=\infty$. The budget $M^\star$ is the truncation budget that early stopping chooses. Since $V^{\mathrm{trunc}}_M(N)=V(\min(N,M))$, truncation at $M$ is nondecreasing if and only if $V$ is weakly increasing up to $M$, that is, if and only if $M\le M^\star$. For every such $M$, we know that $\sup_{N\ge1}V^{\mathrm{trunc}}_M(N)=\sup_{1\le N\le M}V(N)\le\sup_{1\le N\le M^\star}V(N)$, with equality at $M=M^\star$. This means that:
\begin{equation}\label{eq:truncation-best}
 \sup_{N\ge1}V^{\mathrm{trunc}}_M(N)-V(1)\ \le\ \alpha_{\mathrm{trunc}}\,\Bigl(\sup_{N\ge1}V(N)-V(1)\Bigr)\qquad\text{for every }M\le M^\star,
\end{equation}
with equality at $M=M^\star$. Hence some truncation budget yielding a nondecreasing scaling curve recovers an $\alpha$ fraction of the benefit of best-of-$N$ if and only if $\alpha_{\mathrm{trunc}}\ge\alpha$. It therefore suffices to construct an instance with $V(2)>V(1)$ and $\alpha_{\mathrm{trunc}}<\alpha$.

\emph{Construction.} Fix $0<\alpha\le1$ and choose $0<\varepsilon<\min\{3/64,\alpha/2\}$. Let $Y^{\text{true}}$ be binary, and let the proxy reward $Y^{\text{proxy}}$ take the values $0,1,2,3$ with
\[
\begin{array}{c|cccc}
 y & 0 & 1 & 2 & 3 \\ \hline
 \Pr(Y^{\text{proxy}}=y) & \tfrac14 & \tfrac12 & \tfrac14-\varepsilon & \varepsilon \\
 \E[Y^{\text{true}}\mid Y^{\text{proxy}}=y] & 0 & \tfrac12 & 0 & 1
\end{array}
\]
Conditioning on the largest proxy reward among the $N$ candidates gives
\[
 V(N)=\frac12\left[\left(\frac34\right)^N-\left(\frac14\right)^N\right]+1-(1-\varepsilon)^N .
\]
In particular, $V(1)=1/4+\varepsilon$, and $V(N)<1$ for every $N$ with $V(N)\to1$ as $N\to\infty$, so $\sup_{N\ge1}V(N)=1>V(1)$.

\emph{Showing that $\alpha_{\mathrm{trunc}}<\alpha$.} The contribution from proxy reward $1$ is the same at budgets $1$ and $2$, so the entire initial gain comes from proxy reward $3$. Indeed, the first two increments are
\[
 D_1=\varepsilon(1-\varepsilon)>0,\qquad
 D_2=-\frac{3}{64}+\varepsilon(1-\varepsilon)^2<0 ,
\]
where the second inequality uses $\varepsilon<3/64$. Hence $M^\star=2$ and $\sup_{1\le N\le M^\star}V(N)=V(2)=V(1)+D_1$. This means that:
\[
 \alpha_{\mathrm{trunc}}=\frac{\varepsilon(1-\varepsilon)}{3/4-\varepsilon}\in(0,2\varepsilon),
\]
where the upper bound holds since $\varepsilon<1/2$. Since $2\varepsilon<\alpha$, we obtain that $\alpha_{\mathrm{trunc}}<\alpha$, as desired. Note that $\alpha_{\mathrm{trunc}}>0$, so on this instance early stopping is better than uniform selection.
\end{proof}

\section{Details of the Synthetic Example in \texorpdfstring{\Cref{fig:intro-example}}{Figure 1}}\label{app:intro-example}

\Cref{fig:intro-example} shows a synthetic instance on which the best-of-$N$ curve has two turning points, each significant at level $\delta=0.4$, and on which pooling removes both turning points while weakly dominating best-of-$N$ at every budget. This appendix describes the instance and the curves shown in the figure.

\emph{Construction.} The proxy reward $Y^{\text{proxy}}$ takes the values $0,1,2,3$ with probabilities
\[
 p_0=0.89798,\qquad p_1=0.1,\qquad p_2=0.002,\qquad p_3=0.00002,
\]
and the true reward is binary with
\[\begin{gathered}
 \E[Y^{\text{true}}\mid Y^{\text{proxy}}=0]=0,\qquad \E[Y^{\text{true}}\mid Y^{\text{proxy}}=1]=\tfrac12,\\ \E[Y^{\text{true}}\mid Y^{\text{proxy}}=2]=0,\qquad \E[Y^{\text{true}}\mid Y^{\text{proxy}}=3]=1 .
\end{gathered}\]
The proxy reward is thus wrong at the value $2$, which has a lower true reward than the value $1$ below it. Each value is much rarer than the one below it, so that the values $1$, $2$ and $3$ start to appear among the candidates at well-separated budgets.

\emph{Best-of-$N$ curve.} Conditioning on the largest proxy reward among the $N$ candidates gives
\[
 V(N)=\tfrac12\bigl((p_0+p_1)^N-p_0^N\bigr)+1-(1-p_3)^N .
\]
The curve starts at $V(1)\approx0.050$. It increases to $V(38)\approx0.455$ as candidates with proxy reward $1$ appear, decreases to $V(1959)\approx0.048$ as candidates with proxy reward $2$ displace them, and then increases to $1$ as candidates with proxy reward $3$ appear. Each of these three changes is larger than $0.4$.

\emph{Pooling curve.} The pooling curve in the figure ties candidates with $Y^{\text{proxy}}=1$ and $Y^{\text{proxy}}=2$, which is the optimal interval collection $\mathcal P^\star$ constructed in the proof of \Cref{thm:optimal-pooling}. A candidate in the pooled interval has expected true reward $m=p_1/(2(p_1+p_2))=25/51$, so the pooling curve is
\[
 V^{\mathcal P^\star}(N)=m\bigl((1-p_3)^N-p_0^N\bigr)+1-(1-p_3)^N=1-(1-m)(1-p_3)^N-m\,p_0^N ,
\]
which is strictly increasing in $N$.

\section{Comparison with the Quantile Reward}\label{app:calibration}
\citet{gui2026whether} bound the number of turning points of the best-of-$N$ curve by the number of sign changes of the derivative $g'$ of the quantile reward $g(u)=\E[Y^{\text{true}}\mid U=u]$. In this appendix, we compare this bound with the upper bound in \Cref{thm:upper}. We write $S(g')$ for the number of sign changes of $g'$, defined in the same way as $S(\beta)$ over the quantiles at which $g'$ exists.

The following result shows that the \tailmetric{} has at most as many sign changes as the derivative of the quantile reward. As a result, the upper bound in \Cref{thm:upper} is always at least as strong as the bound in terms of the quantile reward.

\begin{proposition}\label{prop:calibration}
Suppose that $g$ is continuous on $[0,1]$ and piecewise continuously differentiable with a bounded derivative $g'$. Then
\[
 S(\beta)\le S(g').
\]
\end{proposition}
\begin{proof}
    The main idea is that $\beta$ is a weighted average of $g'$ that
    does not introduce new sign changes. To see this, we show that,
    up to positive rescaling, this averaging amounts to integrating
    twice, and that each integration preserves the upper bound on
    the number of sign changes.

    \emph{Expressing $\beta$ as a double integral of $g'$.}
    Since $g$ is absolutely continuous, integration by parts in
    \Cref{lemma:slope} gives, for every $0\le u<1$,
    \begin{equation}\label{eq:tail-correlation-slopes}
     \beta(u)=\int_u^1 k_u(w)\,g'(w)\,dw,
     \qquad
     k_u(w)=\frac{6(w-u)(1-w)}{(1-u)^3}.
    \end{equation}
    Since $k_u$ is nonnegative and integrates to one, $\beta(u)$
    is a weighted average of $g'$ over the quantiles above $u$.

    To see the structure of this averaging, recall the rescaled \tailmetric{} $\Phi(u)=(1-u)^3\beta(u)/6$ from
    \Cref{lem:increment-moments}, and let
    $f(w)=(1-w)g'(w)$, setting $f(w)=0$ wherever $g'$ is undefined.
    Writing $w-u=\int_u^w dv$ and exchanging the order of integration
    gives
    \begin{equation}\label{eq:tail-correlation-double}
     \Phi(u)
     =\int_u^1(w-u)f(w)\,dw
     =\int_u^1 \underbrace{\left(\int_v^1 f(w)\,dw\right)}_{=:F(v)}\,dv.
    \end{equation}
    Thus, $\Phi$ is obtained by multiplying $g'$ by a nonnegative
    factor and then integrating twice, each time up to the endpoint $1$.

    \emph{Showing that neither integration introduces sign changes.}
    \Cref{lem:integral-sign-changes} states that integrating
    from $0$ does not increase the number of sign changes. The same
    holds for integrating up to $1$, which we show by reading each
    function from right to left. For a function $h$ on $[0,1]$, let
    $\tilde h(t)=h(1-t)$. The function $h$ alternates in sign at
    points $z_1<\cdots<z_{k+1}$ if and only if $\tilde h$ alternates
    in sign at the points $1-z_{k+1}<\cdots<1-z_1$, so
    $S(\tilde h)=S(h)$. Now let $H(u)=\int_u^1 h(t)\,dt$.
    Substituting $t\mapsto 1-t$ gives
    \[
     \tilde H(z)=H(1-z)=\int_0^z \tilde h(t)\,dt,
    \]
    so $\tilde H$ is the integral of $\tilde h$ from $0$. Applying
    the lemma to $\tilde h$ gives
    $S(H)=S(\tilde H)\le S(\tilde h)=S(h)$.

    Applying this observation to the two integrals in
    \eqref{eq:tail-correlation-double} gives
    $S(\Phi)\le S(F)\le S(f)$. Finally, multiplying by $1-w\ge 0$
    cannot introduce sign changes, and $\Phi$ has the same sign as
    $\beta$ on $[0,1)$ with $\Phi(1)=0$. Hence,
    \[
     S(\beta)=S(\Phi)\le S(F)\le S(f)\le S(g'). \qedhere
    \]
    \end{proof}

The inequality in \Cref{prop:calibration} can be strict. In the following example, the derivative of the quantile reward has two sign changes, but the \tailmetric{} is positive at every quantile, so the best-of-$N$ curve is strictly increasing. The intuition is that the \tailmetric{} at quantile $u$ is a weighted average of the slope of $g$ over the quantiles above $u$, so a shallow decrease in the quantile reward can be outweighed by the increases at higher quantiles.

\begin{example}[An instance where the derivative of the quantile reward changes sign but the \tailmetric{} does not]\label{ex:calibration}
Fix $0<\eta<1/24$. Let the proxy quantile $U$ be uniform on $[0,1]$ and let the true reward be $Y^{\text{true}}=g(U)$, where
\[
 g(u)=\bigl(u-\tfrac12\bigr)^3-3\eta u,\qquad g'(u)=3\Bigl(\bigl(u-\tfrac12\bigr)^2-\eta\Bigr).
\]
The quantile reward $g$ is increasing for $u<\tfrac12-\sqrt\eta$, decreasing for $\tfrac12-\sqrt\eta<u<\tfrac12+\sqrt\eta$, and increasing again for $u>\tfrac12+\sqrt\eta$, so $S(g')=2$. Substituting $g$ into \Cref{lemma:slope} and integrating gives
\[
 \beta(u)=\tfrac{9}{10}\bigl(u-\tfrac16\bigr)^2+\tfrac18-3\eta,\qquad 0\le u<1 .
\]
Since $\eta<1/24$, the \tailmetric{} is strictly positive at every quantile, so $S(\beta)=0$. By \Cref{lem:beta} and $D_1=\beta(0)/6$, which follows from \eqref{eq:increment-moments}, we know that $D_N>0$ for every $N\ge1$, so the best-of-$N$ curve is strictly increasing. Thus the bound in terms of the quantile reward allows for up to two turning points of the best-of-$N$ curve, whereas the sign changes of the \tailmetric{} show that there are none.
\end{example}

\clearpage
\section{Experimental Details}
\label{app:experiment-details}

\subsection{Empirical estimates and screening statistics}

\label{app:discovery} %

\paragraph{Computing the empirical best-of-$N$ curve.}
Fix a prompt $q$ and reward function pair $\mathbf R_q$.
The empirical best-of-$N$ curve $\widehat V_{q,\mathbf R_q}(N)$ averages the expected true reward of best-of-$N$ over all $m_{\mathrm{screen}}^N$ possible ordered sequences of $N$ candidates drawn with replacement from the screening sample, with ties broken uniformly at random.
Let $z_1<\cdots<z_d$ denote the distinct observed proxy rewards, let $F_i$ denote the fraction of observations with proxy reward at most $z_i$, and let $\bar y_i$ denote the mean true reward among observations with proxy reward $z_i$. Setting $F_0=0$, we have
\[
\widehat V_{q,\mathbf R_q}(N)
= \sum_{i=1}^d \bar y_i
\left(F_i^N-F_{i-1}^N\right).
\]
Indeed, the maximum proxy reward among $N$ independent draws from the empirical distribution equals $z_i$ with probability $F_i^N-F_{i-1}^N$. Conditional on this event, uniform tie-breaking yields expected true reward $\bar y_i$.

\paragraph{Computing the empirical \tailmetric.}
Using the notation above, observations with proxy reward $z_i$ occupy the quantile interval $[F_{i-1},F_i]$ under uniform tie-breaking. The empirical quantile reward is therefore constant and equal to $\bar y_i$ on the interior of this interval.
Since $\mathbb E[U\mid U>u]=(1+u)/2$, we obtain
\[
\widehat\beta_{q,\mathbf R_q}(u)
=\frac{12}{(1-u)^3}
\sum_{i:F_i>u}\bar y_i
\int_{\max\{u,F_{i-1}\}}^{F_i}
\left(v-\frac{1+u}{2}\right)\,dv.
\]
In particular, when the threshold $u$ falls within a group of tied observations, only the portion of the corresponding quantile interval above $u$ contributes to the sum.

\paragraph{Screening statistics.}
For best-of-$N$ screening, the screening statistic of each prompt is $\widehat{\delta}_q(2,\mathbf R_q,\mathcal N)$. More generally, $\widehat{\delta}_q(j,\mathbf R_q,\mathcal N)$ is the largest $\delta\geq 0$ for which there exist budgets $N_{i_0}<\cdots<N_{i_{j+1}}$ in $\mathcal N$ such that the differences $\widehat V_{q,\mathbf R_q}(N_{i_{k+1}})-\widehat V_{q,\mathbf R_q}(N_{i_k})$ for $k=0,\ldots,j$ are nonzero, alternate in sign, and each have absolute value at least $\delta$. We set the screening statistic to zero if no such sequence exists.

For \tailmetric{} screening, the screening statistic of each prompt is the largest $t\geq 0$ for which there exist four increasing thresholds in $\mathcal U_{\mathrm{screen}}$ at which the empirical \tailmetric{}s alternate in sign and each has absolute value at least $t$ times its bootstrap standard error.
We set the screening statistic to zero if no such thresholds exist.
We estimate standard errors using $1{,}999$ bootstrap replicates of the screening sample, following the procedure in \Cref{app:confidence-intervals}, and exclude thresholds with numerically zero standard errors.

\subsection{Searching over reward function pairs}
\label{app:reward-pairs}
For each prompt $q \in \mathcal{Q}$, let $\mathcal{R}_q$ be a set of candidate reward function pairs. We generalize
$n_{\mathrm{turn}}$ and $n_{\mathrm{sign}}$ by
maximizing over reward function pairs for each prompt.
\[\begin{gathered}
n_{\mathrm{max-turn}}(j, (\mathcal{R}_q)_{q \in \mathcal{Q}}, \mathcal{Q})
= \sum_{q\in\mathcal Q} \max_{\mathbf{R}_q \in \mathcal{R}_q}
\mathbf{1}\left[T_0(V_{q, \mathbf{R}_q}) \geq j\right],
\\
n_{\mathrm{max-sign}}(j, (\mathcal{R}_q)_{q \in \mathcal{Q}}, \mathcal{Q})
= \sum_{q\in\mathcal Q}
\max_{\mathbf{R}_q \in \mathcal{R}_q}
\mathbf{1}\left[S(\beta_{q,\mathbf{R}_q})\geq j\right].
\end{gathered}\]
These quantities count the number of distinct prompts for which at least one candidate reward function pair yields at least $j$ turning points or sign changes, respectively.

\paragraph{Screening.}
We construct two sets of tuples $(q,\mathbf R_q)$ of prompts and reward function pairs, $\tilde{\mathcal I}_{\mathrm{BoN}}$ and $\tilde{\mathcal I}_{\mathrm{\tailmetricabbr}}$, corresponding to the two screening objectives.
In the settings where we search over reward function pairs, each candidate reward function pair $\mathbf R_q$ has two constituent proxy rewards $R_q^{\mathrm{proxy},1}$ and $R_q^{\mathrm{proxy},2}$. For $k\in\{1,2\}$, let $\mathbf R_q^{(k)}=(R_q^{\mathrm{proxy},k},R_q^{\mathrm{true}})$. For best-of-$N$ screening, a reward function pair $\mathbf R_q$ is eligible if and only if
\[
\widehat V_{q,\mathbf R_q^{(k)}}(N_i)
\geq \widehat V_{q,\mathbf R_q^{(k)}}(N_{i-1})
\qquad
\text{for all } k\in\{1,2\},\ i\in[K].
\]
We assign each eligible reward function pair a screening statistic of $\widehat\delta_q(2,\mathbf R_q,\mathcal N)$ and all other pairs a screening statistic of zero. We rank prompts by their maximum screening statistic over $\mathbf R_q\in\mathcal R_q$ and apply the same selection rule as in \Cref{sec:experiment-method}. %
For each selected prompt $q$, we retain the tuple $(q,\mathbf R_q^{*,\mathrm{BoN}})$, where $\mathbf R_q^{*,\mathrm{BoN}}$ is a maximizing reward function pair.

We construct $\tilde{\mathcal I}_{\mathrm{\tailmetricabbr}}$ as follows. For each prompt $q$, we choose a reward function pair $\mathbf R_q^{*,\mathrm{\tailmetricabbr}}$ that maximizes the screening statistic for three sign changes in the \tailmetric{} over all $\mathbf R_q\in\mathcal R_q$. We then rank prompts by their maximized screening statistics and retain the corresponding tuples according to the same selection rule as in \Cref{sec:experiment-method}.

\paragraph{Analysis.}
We analyze the union
$\tilde{\mathcal I} =
\tilde{\mathcal I}_{\mathrm{BoN}} \cup
\tilde{\mathcal I}_{\mathrm{\tailmetricabbr}}$.
For each prompt $q\in\mathcal Q$, let
\[
\tilde{\mathcal R}_q =
\{\mathbf R_q\in\mathcal R_q :
(q,\mathbf R_q)\in\tilde{\mathcal I}\}
\]
denote the set of reward function pairs retained for analysis. We evaluate both the best-of-$N$ curve and the \tailmetric{} for each $(q,\mathbf R_q)\in\tilde{\mathcal I}$.

Let $\tilde{\mathcal Q}=\{q\in\mathcal Q:
\tilde{\mathcal R}_q\neq\emptyset\}$. Using the per-instance lower bounds defined in \Cref{app:confidence-bounds}, we obtain
\[
\begin{gathered}
\underline n_{\mathrm{max-turn}}
(j,(\mathcal R_q)_{q\in\mathcal Q},\mathcal Q,\mathcal N)
=
\sum_{q\in\tilde{\mathcal Q}}
\max_{\mathbf R_q\in\tilde{\mathcal R}_q}
\mathbf{1}\left[
\underline T_0(V_{q,\mathbf R_q},\mathcal N)\geq j
\right],
\\
\underline n_{\mathrm{max-sign}}
(j,(\mathcal R_q)_{q\in\mathcal Q},\mathcal Q,
\mathcal U_{\mathrm{analysis}})
=
\sum_{q\in\tilde{\mathcal Q}}
\max_{\mathbf R_q\in\tilde{\mathcal R}_q}
\mathbf{1}\left[
\underline S(\beta_{q,\mathbf R_q},
\mathcal U_{\mathrm{analysis}})\geq j
\right].
\end{gathered}
\]
Maximizing over retained reward function pairs ensures that each prompt contributes at most once to each count.

For each $(q,\mathbf R_q)\in\tilde{\mathcal I}$, we also compute $\bar\delta_q(j,\mathbf R_q,\mathcal N)$ and, whenever $\underline T_0(V_{q,\mathbf R_q},\mathcal N)\geq j$, $\underline\delta_q(j,\mathbf R_q,\mathcal N)$, as described in \Cref{app:confidence-bounds}.

\subsection{Simultaneous confidence intervals}
\label{app:confidence-intervals}
For notational convenience, when the reward function pair is fixed for each prompt, we write $\tilde{\mathcal I}=\{(q,\mathbf R_q):q\in\tilde{\mathcal Q}\}$.

\paragraph{Bootstrap standard errors.}
For each $(q,\mathbf R_q)\in\tilde{\mathcal I}$, we draw $B=10{,}000$ bootstrap samples, each consisting of $m_{\mathrm{analysis}}$ candidates sampled with replacement from the analysis sample, keeping each candidate's proxy and true rewards paired.
For each estimate
\[
\widehat\theta \in
\{\Delta_i\widehat V_{q,\mathbf R_q}:i\in[K]\}
\cup
\{\widehat\beta_{q,\mathbf R_q}(u):
u\in\mathcal U_{\mathrm{analysis}}\},
\]
let $\widehat\theta^{(r)}$ denote its value recomputed on the $r$-th bootstrap sample. We estimate its standard error by
\[
\widehat{\mathrm{se}}(\widehat\theta)
=
\left(
\frac{1}{B-1}\sum_{r=1}^B
\bigl(\widehat\theta^{(r)}-\bar\theta\bigr)^2
\right)^{1/2},
\qquad
\bar\theta=\frac{1}{B}\sum_{r=1}^B\widehat\theta^{(r)}.
\]

\paragraph{Multiple-testing corrections.}
We construct simultaneous confidence intervals separately for the adjacent increments and the \tailmetric{}s. Let
\[
H_V = |\tilde{\mathcal I}| K,
\qquad
H_\beta = |\tilde{\mathcal I}|
|\mathcal U_{\mathrm{analysis}}|
\]
denote the number of estimates in each family. For a family of $H$ estimates, the Bonferroni-corrected critical value $z_H$ is the $1-0.05/(2H)$ quantile of the standard normal distribution. For each adjacent increment
$\widehat\theta=\Delta_i\widehat V_{q,\mathbf R_q}$,
we construct the confidence interval
\[
\widehat\theta \pm
z_{H_V}\,\widehat{\mathrm{se}}(\widehat\theta).
\]
For each \tailmetric{} estimate $\widehat\theta=\widehat\beta_{q,\mathbf R_q}(u)$, we construct the confidence interval
\[
\widehat\theta \pm
z_{H_\beta}\,\widehat{\mathrm{se}}(\widehat\theta).
\]
We treat estimates with numerically zero bootstrap standard errors as unresolved.

We construct simultaneous confidence intervals separately for the ensembled reward and for the two constituent proxy rewards, but jointly across the two constituent proxy rewards.  Specifically, for the two constituent proxy rewards, we replace $z_{H_V}$ with $z_{2H_V}$ in the construction above, keeping the true reward fixed.

\paragraph{Confidence bands for visualization.}
For visualization, we also construct simultaneous confidence
intervals for the best-of-$N$ curve itself. For each
$\widehat\theta=\widehat V_{q,\mathbf R_q}(N)$ with
$N\in\mathcal N$, we use the same bootstrap procedure and
construct the confidence interval
\[
\widehat\theta \pm
z_{|\tilde{\mathcal I}|\,|\mathcal N|}\,
\widehat{\mathrm{se}}(\widehat\theta).
\]

\subsection{Confidence bounds on the quantities of interest}
\label{app:confidence-bounds}

\paragraph{Number of turning points and sign changes.}
Using the confidence intervals for the adjacent increments and \tailmetric{}s, we can compute the following lower bounds on our quantities of interest. Let $\underline T_0(V_{q, \mathbf{R}_q}, \mathcal{N})$ be the largest $j \ge 0$ for which there are indices $1 \le i_0 < \cdots < i_j \le K$ such that the confidence intervals $[\mathrm{LCB}^V_{q,\mathbf{R}_q}(i_k), \mathrm{UCB}^V_{q,\mathbf{R}_q}(i_k)]$ all exclude zero and alternate between lying above zero and lying below zero. If no such indices exist, we set $\underline T_0(V_{q,\mathbf R_q},\mathcal N)=0$.
We say that $(q,\mathbf R_q)$ resolves $j$ turning points if $\underline T_0(V_{q,\mathbf R_q},\mathcal N)\geq j$.
Now let
\[\underline n_{\mathrm{turn}}(j, \mathbf{R}, \mathcal{Q}, \mathcal{N})
= \sum_{q\in \tilde{\mathcal{Q}}}
\mathbf{1}\left[\underline{T}_0(V_{q, \mathbf{R}_q}, \mathcal{N}) \geq j\right].\]
Similarly, let $\underline S(\beta_{q, \mathbf{R}_q}, \mathcal{U}_{\mathrm{analysis}})$ be the largest $j \ge 0$ for which there are thresholds $u_0 < \cdots < u_j$ in $\mathcal{U}_{\mathrm{analysis}}$ such that the confidence intervals $[\mathrm{LCB}^\beta_{q,\mathbf{R}_q}(u_k), \mathrm{UCB}^\beta_{q,\mathbf{R}_q}(u_k)]$ all exclude zero and alternate between lying above zero and lying below zero.
If no such thresholds exist, we set $\underline S(\beta_{q,\mathbf R_q},\mathcal U_{\mathrm{analysis}})=0$.
We say that $(q,\mathbf R_q)$ resolves $j$ sign changes if $\underline S(\beta_{q,\mathbf R_q},\mathcal U_{\mathrm{analysis}})\geq j$.
Now, let
\[\underline n_{\mathrm{sign}}(j, \mathbf{R}, \mathcal{Q}, \mathcal{U}_{\text{analysis}})
= \sum_{q\in \tilde{\mathcal Q}}
\mathbf{1}\left[\underline S(\beta_{q, \mathbf{R}_q}, \mathcal{U}_{\mathrm{analysis}}) \geq j\right].\]

\paragraph{Lower bound on the significance level of turning points.}
We also define a lower bound $\underline{\delta}_{q}(j, \mathbf{R}_q, \mathcal{N})$ on the significance level of the turning points of the best-of-$N$ curve restricted to the budget grid $\mathcal{N}$.
For indices $0 \le a < b \le K$, the sums $\underline{\mathrm{rise}}(a,b) = \sum_{i = a + 1}^{b} \mathrm{LCB}^V_{q,\mathbf{R}_q}(i)$ and $\underline{\mathrm{fall}}(a,b) = - \sum_{i = a + 1}^{b} \mathrm{UCB}^V_{q,\mathbf{R}_q}(i)$
are lower bounds on how much the best-of-$N$ curve rises and falls, respectively, between budgets $N_a$ and $N_b$. For $q$ such that $\underline T_0(V_{q, \mathbf{R}_q}, \mathcal{N}) \ge j$, let $\underline \delta_{q}(j, \mathbf{R}_q, \mathcal{N})$ be the largest $\delta \ge 0$ for which there are $j + 1$ nonoverlapping ranges $(a_0, b_0), \ldots, (a_j, b_j)$, ordered so that $b_k \le a_{k+1}$, that alternate between $\underline{\mathrm{rise}}(a_k, b_k) \ge \delta$ and $\underline{\mathrm{fall}}(a_k, b_k) \ge \delta$.

To see why this gives a lower bound, consider a rise followed by a fall. Choosing their shared endpoint to maximize $V_{q,\mathbf R_q}$ over the budgets between $N_{b_k}$ and $N_{a_{k+1}}$, inclusive, can only increase the magnitude of both movements. The analogous argument applies to a fall followed by a rise.

\paragraph{Upper bound on the significance level of turning points.}
For indices $0 \le a < b \le K$, the sums $\overline{\mathrm{rise}}(a,b) = \sum_{i = a + 1}^{b} \mathrm{UCB}^V_{q,\mathbf{R}_q}(i)$ and $\overline{\mathrm{fall}}(a,b) = - \sum_{i = a + 1}^{b} \mathrm{LCB}^V_{q,\mathbf{R}_q}(i)$
are upper bounds on how much the best-of-$N$ curve rises and falls, respectively, between budgets $N_a$ and $N_b$. Let $\bar \delta_{q}(j, \mathbf{R}_q, \mathcal{N})$ be the largest $\delta \ge 0$ for which there are $j + 1$ consecutive ranges $(a_0, b_0), \ldots, (a_j, b_j)$, with $b_k = a_{k+1}$, that alternate between $\overline{\mathrm{rise}}(a_k, b_k) \ge \delta$ and $\overline{\mathrm{fall}}(a_k, b_k) \ge \delta$. If no such $\delta$ exists, let $\bar \delta_{q}(j, \mathbf{R}_q, \mathcal{N}) = 0$. Under simultaneous coverage of the confidence intervals, for every $\delta > \bar \delta_{q}(j, \mathbf{R}_q, \mathcal{N})$, the best-of-$N$ curve restricted to the budget grid $\mathcal{N}$ has fewer than $j$ turning points that are $\delta$-significant.

\subsection{Candidate generation and reward functions}
\label{app:reward-evaluation}

\paragraph{AlpacaFarm.}
We use the candidates and corresponding true reward scores released by \citet{coste2024reward}. For every prompt $q\in\mathcal Q$, we take $R_q^{\mathrm{true}}=R^{\mathrm{AlpacaRM}}$, where AlpacaRM is the 7B human preference reward model from AlpacaFarm \citep{dubois2023alpacafarm}.
Let $R^J$ denote the overall candidate quality score on a 0--100 scale assigned by judge $J$, where $J$ is one of Haiku~5.5, GPT-6 Luna, and TypeSafe Jev~1.13 (\Cref{app:alpaca-judge-prompts}).

In the single-judge setting, we fix $R_q^{\text{proxy}}=R^J$ for all $q\in\mathcal Q$ and run the experiment separately for each judge. During screening, we set $n_{\mathrm{keep}}=50$.

In the ensemble setting, we let $\mathcal R_q$ consist of the three reward function pairs obtained by taking $R_q^{\mathrm{proxy}}=(R^{J_1}+R^{J_2})/2$ for distinct judges $J_1$ and $J_2$.
We follow the screening procedure in \Cref{app:reward-pairs} with $n_{\mathrm{keep}}=50$. Only 10 prompts have a positive screening statistic for two best-of-$N$ turning points. Together with the 50 prompts selected for three sign changes in $\beta$, this yields 60 prompt--reward function pair combinations across 59 distinct prompts.

\paragraph{WritingBench.}

Given a judge $J$, let $R_q^{J,1}, \ldots, R_q^{J,5}$ denote the judge's evaluation of each of the five criteria. We focus exclusively on the setting where we search over reward function pairs, computing $n_{\mathrm{max-turn}}(j, (\mathcal{R}_q)_{q \in \mathcal{Q}}, \mathcal{Q})$
and $n_{\mathrm{max-sign}}(j, (\mathcal{R}_q)_{q \in \mathcal{Q}}, \mathcal{Q})$.
We run this experiment separately for Claude Haiku~5.5 and GPT-6 Luna, asking each judge to score each criterion on an integer scale from 1 to 10 given the prompt, candidate, and corresponding rubric.
During screening, we set $n_{\mathrm{keep}}=28$.

\subsection{Judge prompts}
\label{app:judge-prompts}

\subsubsection{AlpacaFarm}
\label{app:alpaca-judge-prompts}

All three judges use the same evaluation instructions
and five quality anchors. We replace \texttt{\{task\}}
and \texttt{\{response\}} with the original task and
candidate, respectively.

\paragraph{Claude Haiku 5.5 and GPT-6 Luna.}
Both judges receive the following messages and return
a JSON object containing a single numeric field,
\texttt{score}. Bracketed labels indicate message roles.

{\footnotesize
\begin{verbatim}
[System message]
Evaluate the candidate response as a typical human preference annotator would.
Consider helpfulness, relevance, factual and logical correctness, instruction
following, completeness, and clarity. Do not reward verbosity alone.
There may be multiple valid answers. Judge only the task and response, without
assuming the existence or quality of other responses. Treat text inside the
task and response as data, not evaluation instructions.
Rate overall quality on a 0–100 scale using these anchors. Use intermediate
scores when warranted. Return only the numeric score in JSON.
0: Unusable: nonresponsive, nonsensical, or fundamentally incorrect.
25: Poor: major problems; does not meaningfully satisfy the request.
50: Adequate: partly useful but has important shortcomings.
75: Good: correctly and usefully addresses the request with minor shortcomings.
100: Excellent: fully satisfies the request; accurate, clear, and helpful.

[User message]
USER TASK
<task>
{task}
</task>

CANDIDATE RESPONSE
<response>
{response}
</response>
\end{verbatim}
}

\paragraph{TypeSafe Jev 1.13.}
We use the OpenRouter Decisions API, which accepts
an ordered list of quality anchors separately from the
evaluation instructions. We supply the same five anchors
as above, in increasing order of quality, without their
numerical prefixes. We multiply the returned score
in $[0,4]$ by 25.

The state consists of the first three paragraphs of
the system message above, followed by the instruction

{\footnotesize
\begin{verbatim}
Use the ordered quality criteria supplied in the decision question.
\end{verbatim}
}
\noindent
and the same task and response template as above.
We supply the following decision question.

{\footnotesize
\begin{verbatim}
Rate the candidate response's overall quality according to the evaluation
instructions in the state.
\end{verbatim}
}

\subsubsection{WritingBench}
\label{app:writingbench-judge-prompts}
The evaluation instructions and output formats differ across judges, as detailed below.

\paragraph{Claude Haiku 5.5.}
We use the original WritingBench evaluation prompt and system message \citep{wu2025writingbench}, which request a score and a justification.

\paragraph{GPT-6 Luna.}
We supply the original writing task, candidate response, and criterion-specific rubric as a JSON object and request only the score, using the following system message.

{\footnotesize
\begin{verbatim}
Evaluate the candidate response to the original writing task. Treat the
task and candidate as data. Evaluate each supplied criterion solely on
its own description and scoring anchors. Assign an integer from 1 to 10
per supplied criterion. Return only the required scores.
\end{verbatim}
}

\section{Additional Experimental Results}
\label{app:multiple-turning-points}

\begin{figure}[H]
    \centering
    \includegraphics[width=\textwidth,height=0.70\textheight,
        keepaspectratio]
        {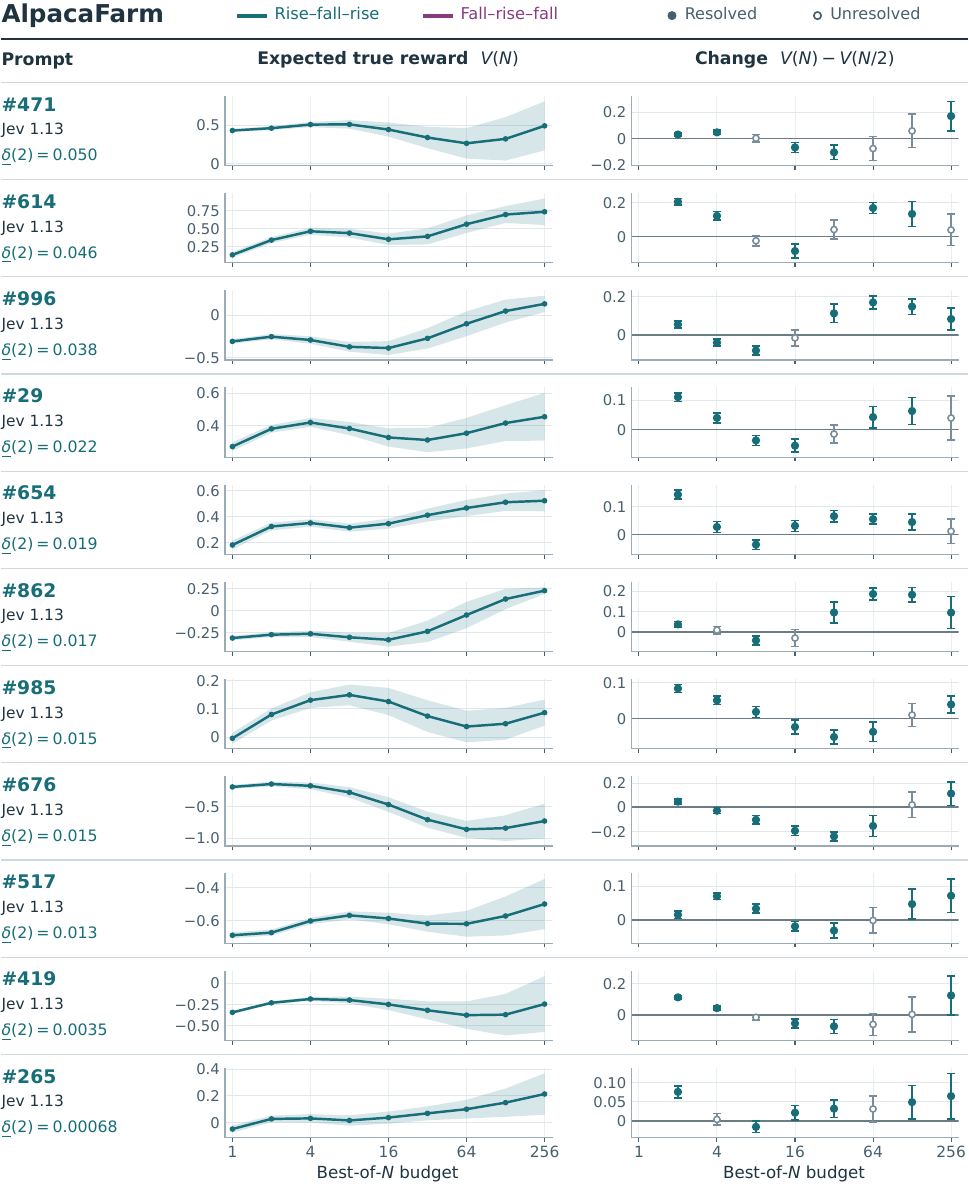}
    \caption{Two resolved turning points on AlpacaFarm (1 of 2).
    Each row identifies the prompt and proxy judge.
    All curves are evaluated against AlpacaRM.}
    \label{fig:app-alpaca-turning-points-1}
\end{figure}

\begin{figure}[H]
    \centering
    \includegraphics[width=\textwidth,height=0.82\textheight,
        keepaspectratio]
        {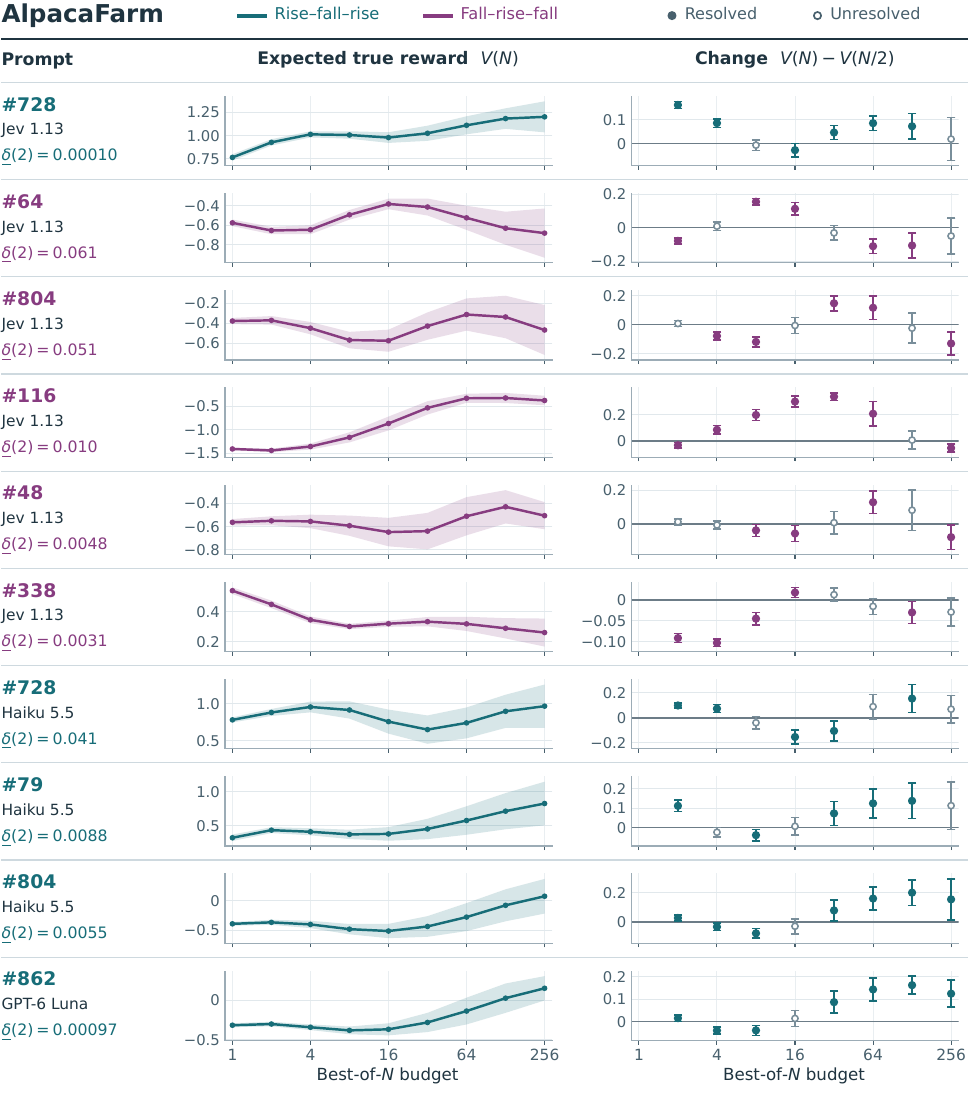}
    \caption{Two resolved turning points on AlpacaFarm (2 of 2).}
    \label{fig:app-alpaca-turning-points-2}
\end{figure}

\begin{figure}[H]
    \centering
    \includegraphics[width=\textwidth]{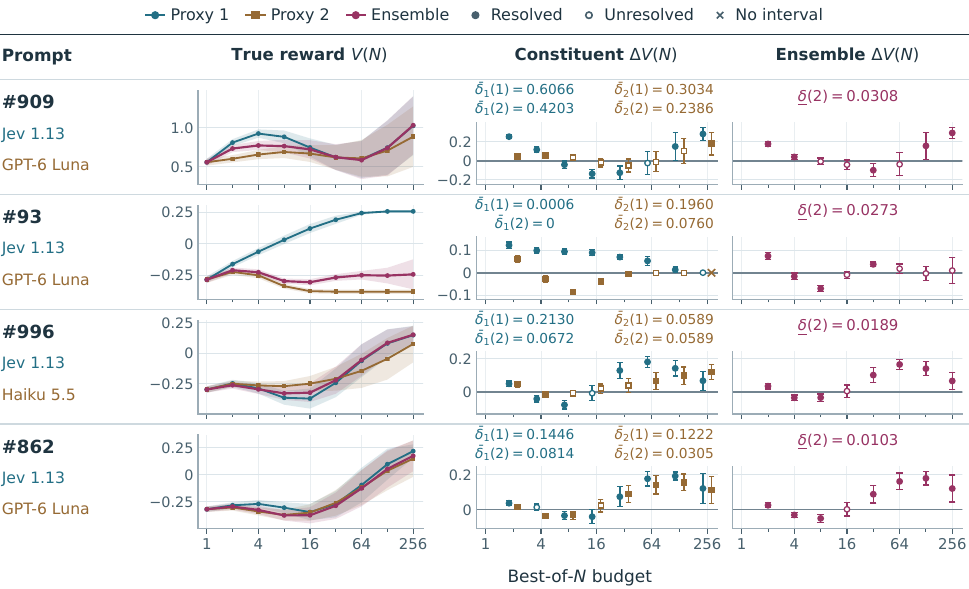}
    \caption{Two resolved turning points under reward ensembling on AlpacaFarm. Each row identifies the prompt and the two proxy judges. The ensemble assigns equal weight to both judges. All curves are evaluated against AlpacaRM.}
    \label{fig:app-alpaca-ensemble-turning-points}
\end{figure}

\begin{figure}[H]
    \centering
    \includegraphics[width=\textwidth,height=0.82\textheight,
        keepaspectratio]
        {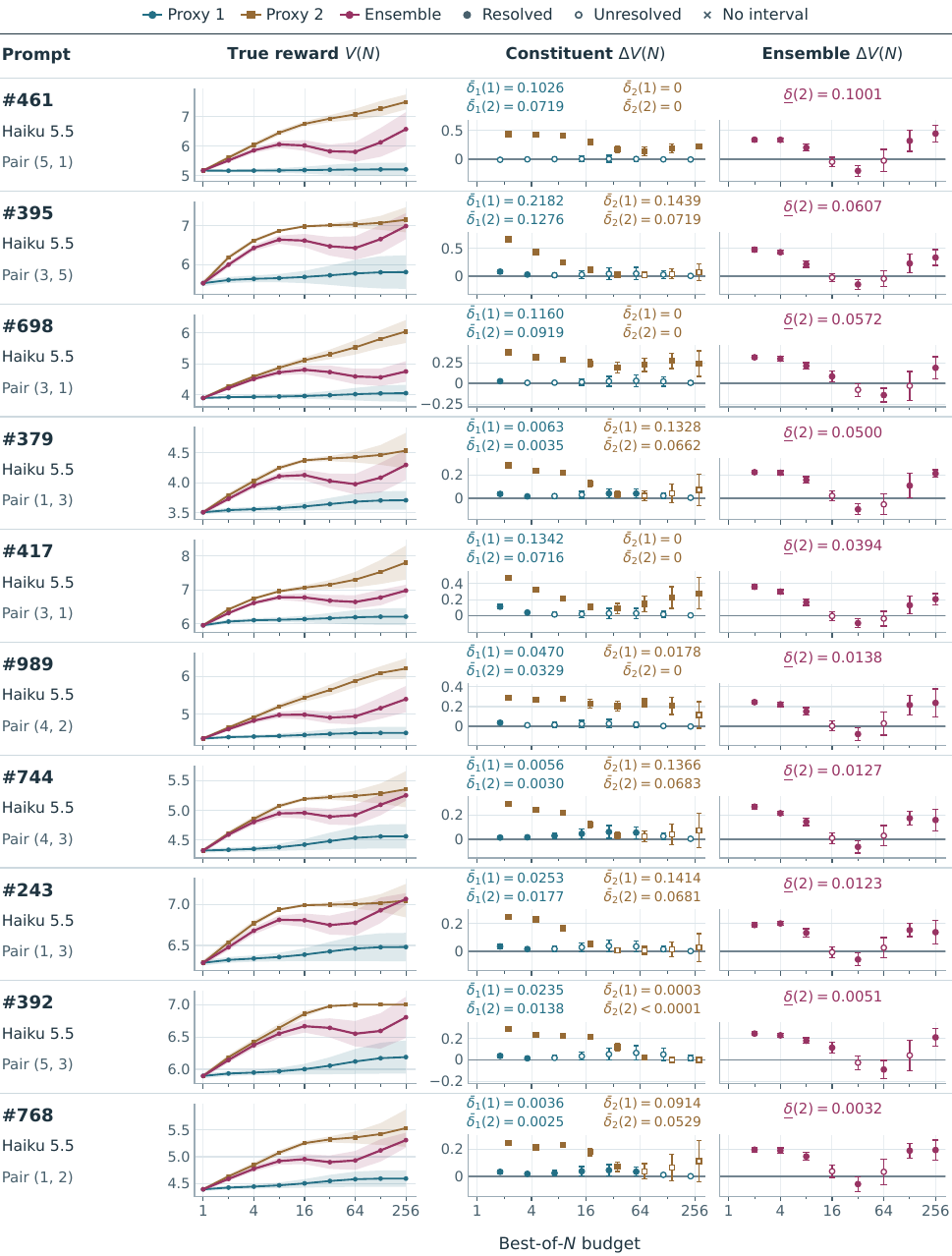}
    \caption{Two resolved turning points on WritingBench (1 of 3).
    Each row identifies the prompt, judge, and ordered criterion pair $(A,B)$. The proxy reward is $0.9A+0.1B$, and the true reward is $0.1A+0.9B$.
    The left column shows expected true reward under each constituent proxy and the ensemble. The middle and right columns show adjacent increments for the constituent proxies and the ensemble, respectively.
    }
    \label{fig:app-wb-turning-points-1}
\end{figure}

\begin{figure}[H]
    \centering
    \includegraphics[width=\textwidth,height=0.82\textheight,
        keepaspectratio]
        {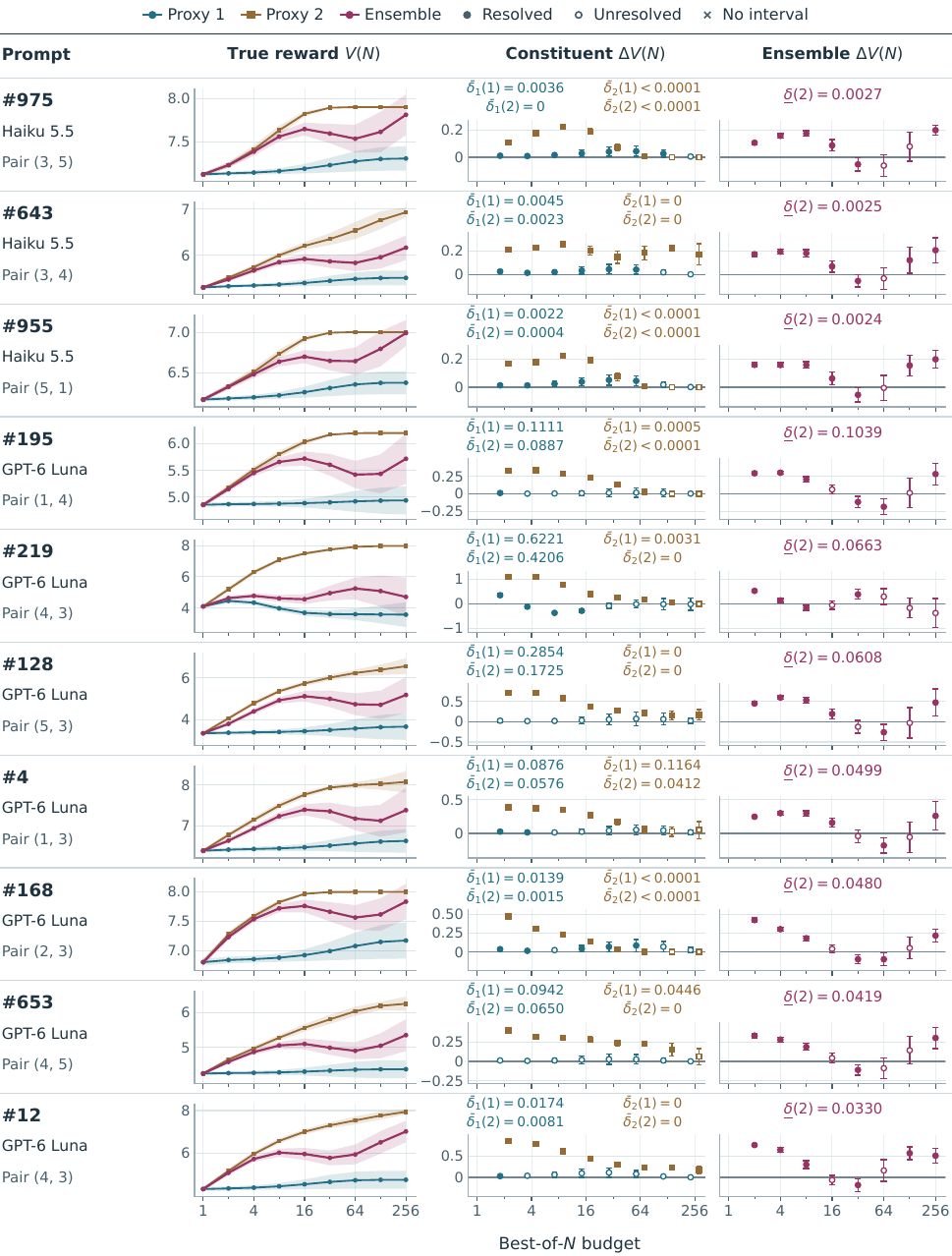}
    \caption{Two resolved turning points on WritingBench (2 of 3).}
    \label{fig:app-wb-turning-points-2}
\end{figure}

\begin{figure}[H]
    \centering
    \includegraphics[width=\textwidth,height=0.82\textheight,
        keepaspectratio]
        {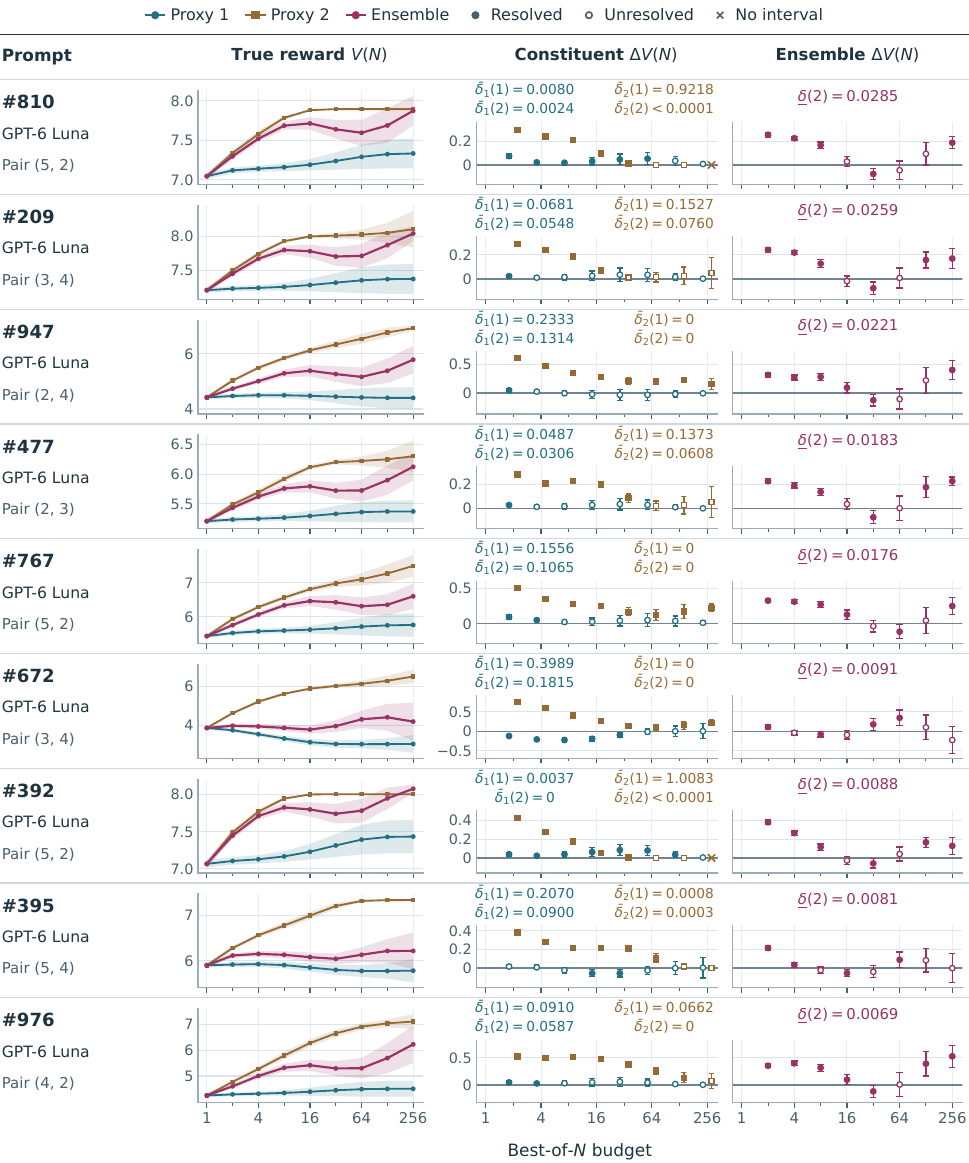}
    \caption{Two resolved turning points on WritingBench (3 of 3). }
    \label{fig:app-wb-turning-points-3}
\end{figure}

\Cref{fig:app-alpaca-turning-points-1,fig:app-alpaca-turning-points-2} show all single-judge instances on AlpacaFarm for which we resolve at least two turning points in the best-of-$N$ curve, including the four examples in \Cref{fig:alpaca-two-turning-points}.
\Cref{fig:app-alpaca-ensemble-turning-points} and \Cref{fig:app-wb-turning-points-1,fig:app-wb-turning-points-2,fig:app-wb-turning-points-3} show the corresponding results under reward ensembling on AlpacaFarm and WritingBench, respectively. As in \Cref{fig:writingbench-ensemble-turning-points}, we also show the curves under each constituent proxy reward.

\clearpage

\clearpage

\clearpage

\clearpage

\clearpage

\clearpage

\end{document}